\documentclass[11pt,a4paper]{article}
\usepackage[T1]{fontenc}
\usepackage{lmodern}
\normalfont\DeclareFontShape{T1}{lmr}{m}{scit}{<->ssub*lmr/m/scsl}{}
\usepackage{microtype}
\usepackage[margin=1in,headheight=14pt]{geometry}
\usepackage{graphicx,xcolor}
\usepackage{amsmath,amssymb,amsthm,mathtools,mathrsfs}
\usepackage{booktabs,multirow}
\usepackage[font=small,labelfont=bf]{caption}
\usepackage{algorithm,algorithmicx}
\usepackage[noend]{algpseudocode}
\usepackage{enumitem}
\usepackage{tikz}
\usetikzlibrary{arrows.meta,positioning,calc}
\usepackage{authblk,etoolbox}
\usepackage{fancyhdr}
\usepackage[round,authoryear]{natbib}
\usepackage{hyperref}
\definecolor{links}{rgb}{0,0.2,0.55}
\hypersetup{colorlinks=true,allcolors=links,pdftitle={Enumerating the Maximal Reasons of Tree Ensembles: Complexity and an Anytime Tableau},pdfauthor={Daniel Amadori, Matteo Baldi, Pietro Sala, Emma Maria Sole Tosato, Nicolò Zerman},pdfkeywords={Explainable AI, Tree ensembles, Prime-implicant explanations, Enumeration complexity, Tableau calculus, Anytime algorithms}}
\newcommand{\drawingfont}{\fontsize{7}{8}\selectfont}
\newcommand{\doi}[1]{\href{https://doi.org/#1}{\nolinkurl{https://doi.org/#1}}}

\makeatletter
\renewcommand*{\l@section}[2]{\addvspace{3pt plus 1pt}{\bfseries\@dottedtocline{1}{0em}{1.6em}{#1}{#2}}}
\renewcommand*{\l@subsection}{\@dottedtocline{2}{1.6em}{2.5em}}
\patchcmd{\@maketitle}{\null}{\null\vspace*{-3.5em}}{}{}
\makeatother
\newcommand{\botrule}{\bottomrule}
\newcommand{\tablenote}[2]{\par\vspace{5pt}\begin{minipage}{0.97\linewidth}\footnotesize\if\relax\detokenize{#1}\relax\else$^{#1}$\fi#2\end{minipage}}

\theoremstyle{plain}
\newtheorem{theorem}{Theorem}
\newtheorem{lemma}[theorem]{Lemma}
\newtheorem{proposition}[theorem]{Proposition}
\newtheorem{corollary}[theorem]{Corollary}
\theoremstyle{remark}
\newtheorem{example}{Example}
\newtheorem{remark}{Remark}
\theoremstyle{definition}
\newtheorem{definition}{Definition}
\newtheorem{problem}{Problem}

\newcommand{\NP}{\textsf{NP}}
\newcommand{\coNP}{\textsf{coNP}}
\newcommand{\DP}{\mathrm{D}^{\mathrm{P}}}
\newcommand{\FPNP}{\mathrm{FP}^{\mathsf{NP}}}
\newcommand{\PiTwo}{\Pi_2^{\mathrm{P}}}
\newcommand{\SigmaTwo}{\Sigma_2^{\mathrm{P}}}
\newcommand{\sharpP}{\#\textsf{P}}

\newcommand{\runin}[1]{\par\smallskip\noindent\emph{#1}\enspace\ignorespaces}

\begin{document}

\title{\bfseries Enumerating the Maximal Reasons of Tree Ensembles:\\ Complexity and an Anytime Tableau}
\author[1]{\mbox{Daniel Amadori}}
\author[1]{\mbox{Matteo Baldi}}
\author[1]{\mbox{Pietro Sala}\thanks{Corresponding author: \href{mailto:pietro.sala@univr.it}{pietro.sala@univr.it}}}
\author[2]{\mbox{Emma Maria Sole Tosato}}
\author[1]{\mbox{Nicolò Zerman}}
\affil[1]{Department of Computer Science, University of Verona, Italy}
\affil[2]{Padova Neuroscience Center, University of Padova, Italy}
\date{December 2026}

\maketitle
\thispagestyle{plain}

\begin{abstract}
Why does a tree ensemble give this class to this input? Logic answers with a condition that the input satisfies and that suffices for the class. Random forests and boosted trees compare numerical features with thresholds, and the natural condition is a box: an interval for each feature. We call a sufficient box a reason, and a maximal reason if no interval of it can be widened: the coverage-based prime-implicant explanation of the literature, for the theory that orders the thresholds. A decision can have many maximal reasons, none containing another. Together they are the whole answer: they decide by containment whether any box around the input is sufficient, and every measure that widening never worsens has an optimum among them. Enumerating them is an open problem in the literature. We study its complexity: a lemma puts the completeness of a list of maximal reasons in coNP, although recognising one of them is {\unboldmath$\DP$}-complete, and gives an enumeration in incremental polynomial time with an NP oracle. We give a sound, complete and terminating tableau that asks an oracle whether a box is a reason and receives a counterexample if not. It is anytime: at every moment a test with no oracle call shows that certain reasons found are maximal, and where every missing one lies.
On random forests and boosted trees trained on public datasets, every run certifies its first maximal reason within a thousand steps, and almost all the others at the step that finds them.

\medskip\noindent
\textbf{Keywords:} Explainable AI, Tree ensembles, Prime-implicant explanations, Enumeration complexity, Tableau calculus, Anytime algorithms
\end{abstract}

{\small\tableofcontents}

\section{Introduction}\label{sec:intro}

Explainable AI asks of a decision of a classifier: why this class for this input? Logic has an
answer that can be exact: a condition that the input satisfies and that is sufficient for the
decision, so that every input satisfying it gets the same class. \citet{darwicheHirth2023}
study these conditions for classifiers over Boolean features, where the
weakest conjunctions of literals among them are prime implicants of the decision. We ask the
question of a tree ensemble: a random forest \citep{breiman2001} or boosted trees
\citep{friedman2001}. Each tree compares one numerical feature of the input at a time with a
threshold, down to a leaf, and the class is the winner of a vote among the leaves reached. So the
decision is a Boolean combination of finitely many tests $x_f \le \theta$, and tree ensembles are
a natural place to ask. An explanation can be exact there: a statement about the ensemble itself,
true of every input, not only of those tried. Exactness has a price: verifying that a condition is
sufficient is \coNP-complete, for random forests over Boolean features \citep{audemardEtAl2022aaai} and for
the ensembles and the conditions of this paper.

For numerical features the natural condition is an interval for each feature; it is a \emph{box}
when its ends are thresholds of the ensemble. A \emph{reason} for the decision on the
\emph{sample}, the input to explain, is a box that contains it and is sufficient for its class:
inside it the class does not change, whatever values the features take together. A wider reason
settles the class of more points, and a reason is \emph{maximal} if no larger box is one: no
interval of it can be widened, as just beyond each bound, within the others, lies a point of
another class.
Defined in this way, a maximal reason is an object already known in the literature: it is the
coverage-based prime-implicant explanation of \citet{cooperAmgoud2023}, for the theory that orders
the thresholds (for instance, $x_1 > 4$ implies $x_1 > 2.5$). Their axiomatic study states
seven properties of a function that maps every point to its explanations; of the methods that it compares,
only the one that returns the preferred explanations of this kind has all seven.
Two other notions start from sets of features: an abductive
explanation \citep{ignatievEtAl2019} is a minimal set of features whose values in the sample
force the class, and an inflated explanation
\citep{izzaEtAl2024} widens each of them to a range. As boxes, the former are reasons that need
not be maximal; the latter, with intervals as ranges, are the maximal reasons whose constrained
features form an abductive explanation.

Why all the maximal reasons? A decision can have many, and they cannot be compared: none
contains another. One explanation is then one answer among several, and which one a procedure
returns depends on the order in which it visits the features or on a measure fixed in advance.
The set of all the maximal reasons is the whole answer, in two senses. Every measure that never
gets worse when a box is widened has an optimum in it. And
it decides by containment, without the ensemble, whether any given box around the sample is
sufficient for the decision.

How to produce this set is left open in the literature. \citet{cooperAmgoud2023} say so in their
conclusion: ``A challenging open problem is the enumeration of pCPI-Xp's, which corresponds to
enumerating abductive explanations whose coverages are all pairwise incomparable for subset
inclusion.'' A pCPI-Xp is a preferred coverage-based prime-implicant explanation, one for each maximal coverage.
So, for a tree ensemble with the theory of its thresholds, the problem is to enumerate the maximal
reasons.
In this setting, explanations that are sets of features can already be enumerated
\citep{izzaEtAl2026}, but to our knowledge, the published procedures for boxes return one explanation,
not all of them. \citet{audemardEtAl2026} compute one for decision trees, random forests and boosted
trees with two classes, with polynomially many calls to an \NP{} oracle. And the complexity of a
single explanation is classified for the abductive explanations of tree ensembles
\citep{izzaMarquesSilva2021,audemardEtAl2022aaai,ordyniakEtAl2024}.
This paper studies the enumeration for forests and boosted trees with any number of classes, with
all the proofs. The contributions are the following.
\begin{itemize}[leftmargin=*,topsep=4pt,itemsep=3pt,parsep=0pt]
\item \emph{The object (Section~\ref{sec:reasons}).} We prove the correspondences above between the
  maximal reasons and the published notions (Proposition~\ref{prop:dic}), and that every measure that
  widening never worsens has an optimum among the maximal reasons
  (Proposition~\ref{prop:rea-monotone}). Two families of forests with at most one test per tree show how far
  apart the notions are: over $m$ features a decision has one abductive explanation, or $m$
  abductive and $m$ inflated ones, and at least $2^{m-1}$ maximal reasons
  (Propositions~\ref{prop:dic-families} and~\ref{prop:en-many}).
\item \emph{The complexity of enumerating (Section~\ref{sec:complexity}).} The centre is a lemma on
  critical boxes (Lemma~\ref{lem:en-critical}). Among the boxes around the sample, a minimal one
  that lies in no reason of a given list is a reason exactly when a point at its far corner has the
  class of the sample: one evaluation of the ensemble decides a question that is \coNP-complete in
  general. That such boxes are the ones to test is the border theory of
  \citet{mannilaToivonen1997}; the test by one evaluation is ours, to our knowledge. So it is
  \coNP-complete to decide whether a list is the complete list of the maximal reasons
  (Theorem~\ref{thm:en-complete}), although recognising one maximal reason is $\DP$-complete, a
  bound known for abductive explanations; and it is \NP-complete to decide whether a list of maximal reasons lacks one
  (Theorem~\ref{thm:en-another}). The hardness of both is by a classical construction
  \citep{lawlerEtAl1980}. With an \NP{} oracle, the maximal reasons are enumerated in incremental
  polynomial time, with at most $2M + 1$ calls for each and one more at the end, where $M$ is the
  number of thresholds (Theorem~\ref{thm:en-incp}); the scheme is classical, and the lemma makes it
  apply. On one reason, one bound is ours, to our knowledge: recognition is $\DP$-hard already with
  at most two internal nodes per tree (Theorem~\ref{thm:cx-depth}).
\item \emph{A tableau (Section~\ref{sec:tableau}).} It asks an oracle only whether a box is a
  reason, and the oracle returns a counterexample when it is not. A node holds two boxes, one inside
  the other, and stands for the reasons that lie between them; the one branching rule splits the
  node on one threshold into two children, one for the reasons that cross it and one for those that
  do not. Over an oracle that is exact and whose calls return, the calculus is sound, terminating
  and complete: every run ends, and the maximal reasons are then the maximal boxes among those it
  found (Theorems~\ref{thm:tab-sound}, \ref{thm:tab-term} and~\ref{thm:tab-complete}).
\item \emph{Certificates at every moment (Section~\ref{sec:anytime}).} The certification is
  \emph{anytime}. A \emph{found} box is a reason. A found box that is \emph{certified maximal} is a
  maximal reason, and stays certified (Theorem~\ref{thm:any-certificate} and Corollary~\ref{cor:any-stable}). When the enumeration is
  \emph{complete}, the certified boxes are exactly the maximal reasons; before that, every maximal
  reason not yet found lies between the two boxes of exactly one open leaf
  (Theorem~\ref{thm:any-sofar}). The certificate is a test of containment on the boxes of the run:
  it costs no call to the oracle, and assumes only that its answers were exact. A depth-first run
  that at each split decides first the child of the reasons that cross the threshold has certified a
  maximal reason within $2M$ nodes, and certifies each of them at most $2M - 2$ nodes after finding
  it (Propositions~\ref{prop:any-first} and~\ref{prop:any-delay}). The search is of a known kind
  \citep{bayardo1998}; the calculus, its certificate and the proofs are ours, to our knowledge. One
  thing is not claimed: a bound on the total number of oracle calls of a run in the size of its
  output. Our bound counts the reasons on which the run closes its leaves, which include the maximal
  ones and can be more.
\item \emph{Experiments (Section~\ref{sec:experiment}).} We measure the anytime behaviour of the
  tableau, with the time counted in nodes, on random forests and boosted trees with up to 100 trees
  or rounds, trained on 33 public datasets. Every run certifies its first maximal reason within
  732 nodes, and from then on it certifies nearly all of them at the very node that
  finds them. Within ten million nodes 37\% of the runs end, with the complete
  list; the others are stopped, and have certified all the maximal reasons that they have found.
  The program that makes the runs is public, with its instances.
\end{itemize}

For explainable AI the paper makes three points. An explanation is here a statement about the
classifier: one point refutes it, and only a proof verifies it. The explanations of a decision
form a mathematical object with a complexity of its own, not that of its members. And correctness
stays verifiable when a search is stopped: the run says exactly what it has and has not settled,
by a test anyone can repeat.
\providecommand{\reapts}[1]{[\![#1]\!]}
\providecommand{\reahull}{\mathrm{hull}}
\providecommand{\TE}{\mathit{TE}}%
\section{Tree ensembles and reasons}\label{sec:reasons}\label{sec:ensembles}

What is an explanation of a decision, and which ones does this paper enumerate? An
\emph{explanation} of the class that an ensemble gives a sample $x_0$ is here a condition on the
features that the sample satisfies and that suffices for the decision: every point that satisfies
it gets the same class. It is a statement about the ensemble, refuted by one point of another class
that satisfies the condition. A \emph{box} is a condition with one interval per feature, and a
sufficient box is a \emph{reason}. A weaker sufficient condition settles the class of more points;
a \emph{maximal reason} is a reason that cannot be weakened.

\subsection{Tree ensembles}\label{sec:ens-model}

\begin{definition}[Additive ensemble]\label{def:ens-ensemble}
There are $m \ge 1$ \emph{features}, numbered $1, \dots, m$, and a finite ordered set
$Y = \{1, 2, \dots\}$ of at least two \emph{classes}. A \emph{point} is a vector
$x = (x_1, \dots, x_m) \in \mathbb{R}^m$, and $x_f$ is its \emph{value} on the feature $f$. A
\emph{test} is a pair $(f, \theta)$ of a feature and a rational \emph{threshold}; a point $x$ goes
\emph{left} at it if $x_f \le \theta$, and \emph{right} otherwise. A \emph{tree} is a binary tree whose internal
nodes carry a test and whose leaves $\ell$ carry a vector
$\hat p_\ell \in \mathbb{Q}^Y$. An \emph{additive ensemble} is a sequence
$T_1, \dots, T_n$ of $n \ge 1$ trees. In $T_i$ a point $x$ follows the tests from the root and
\emph{reaches} a leaf, $\ell_i(x)$. The \emph{score} of a class $c$ and the \emph{vote} are
\begin{equation}\label{eq:ens-vote}
s_c(x) = \sum_{i=1}^{n} \hat p_{\ell_i(x)}(c), \qquad \TE(x) = \min \operatorname*{arg\,max}_{c \in Y} \, s_c(x) :
\end{equation}
among the classes with the largest score, the one of minimum index wins.
\end{definition}

Three kinds of ensembles have this form; they differ in what their leaves carry. In a \emph{forest
under the hard vote}, with the vote $RF_{\mathrm{hard}}$, every leaf has a rational probability
distribution $p_\ell$ over the classes and \emph{votes} for its most probable class, the first one
in case of a tie. So $\hat p_\ell = e_c$ for this class $c$, where $e_c$ is $1$ at $c$ and $0$
elsewhere, and $s_c(x)$ is the number $N_c(x)$ of the trees that vote for $c$. This is the majority
vote of random forests \citep{breiman2001}. A \emph{forest under the soft vote}, with the vote
$RF_{\mathrm{soft}}$, has the same trees with $\hat p_\ell = p_\ell$. This is the vote of
scikit-learn \citep{pedregosaEtAl2011}, which averages the distributions: the winner is that of
their sum. In \emph{boosted trees} \citep{friedman2001}, with the vote $BT$, every tree is
in the group $\mathcal{T}_c$ of one class $c$ and has $\hat p_\ell = v_\ell\, e_c$, with
$v_\ell \in \mathbb{Q}$, on its leaves; one more tree, a single leaf, may add a constant $b_c$ to
each score $s_c$. These are the models of XGBoost \citep{chenGuestrin2016} and LightGBM
\citep{keEtAl2017}; with two classes they keep only the group of the second class, which wins when
its score is positive.

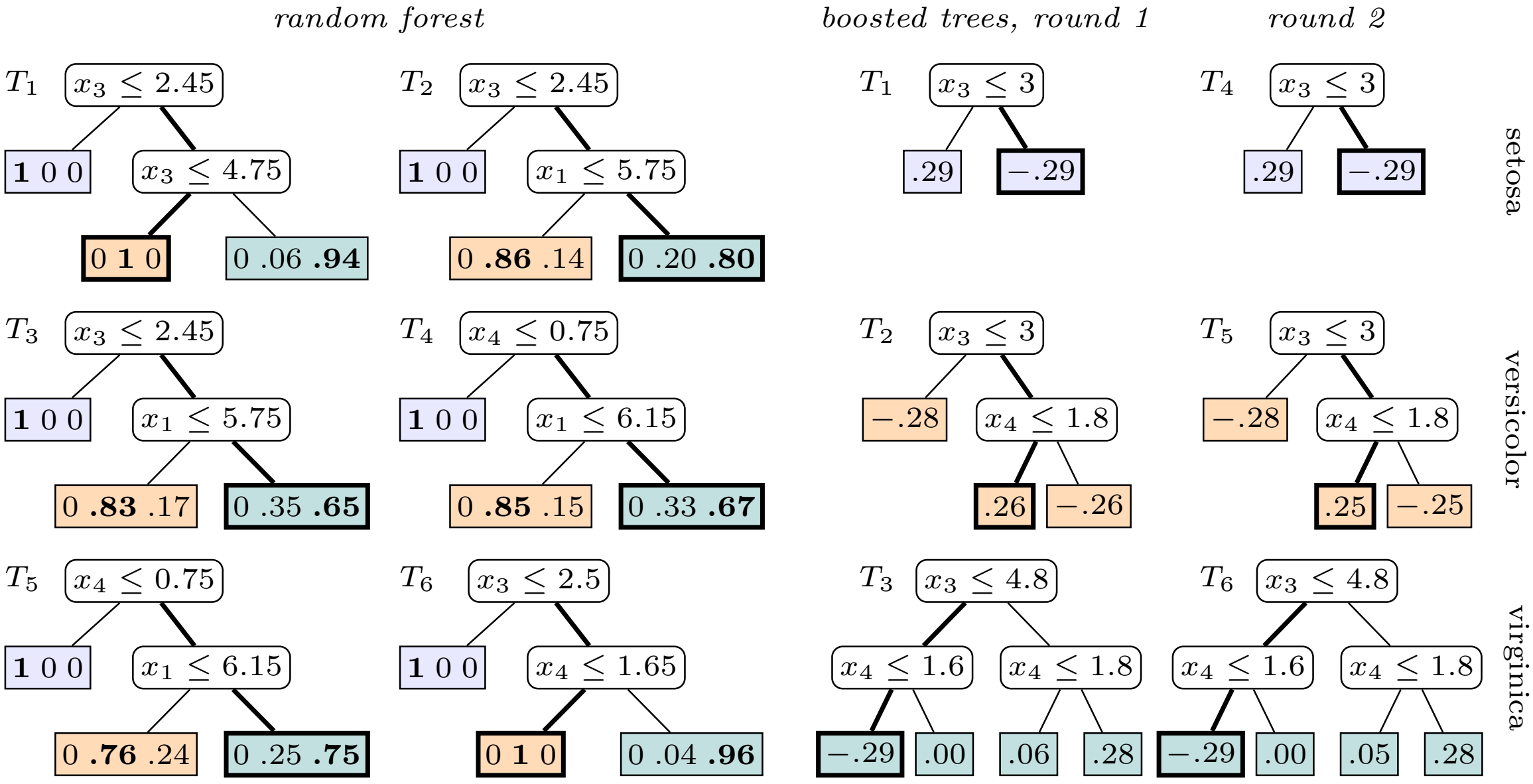
\begin{figure}[t]
\centering
\scalebox{1.2}{\begin{tikzpicture}[x=1cm,y=1cm,font=\drawingfont,
  tst/.style={draw,rounded corners=2.5pt,inner sep=1.8pt,minimum height=3.5mm},
  leaf/.style={draw,inner sep=1.6pt,minimum height=3.5mm},
  lfA/.style={leaf,fill=blue!9},lfB/.style={leaf,fill=orange!28},lfC/.style={leaf,fill=teal!24},
  on/.style={line width=1.1pt},way/.style={line width=1.1pt}]
\begin{scope}[shift={(1.22,0.00)}]
\node[tst] (n0) at (0.00,0.00) {$x_3\le 2.45$};
\node[lfA] (n1) at (-0.80,-0.72) {\textbf{1}\;0\;0};
\node[tst] (n2) at (0.56,-0.72) {$x_3\le 4.75$};
\node[lfB,on] (n3) at (-0.15,-1.44) {0\;\textbf{1}\;0};
\node[lfC] (n4) at (1.27,-1.44) {0\;.06\;\textbf{.94}};
\draw[way] (n2)--(n3); \draw (n2)--(n4);
\draw (n0)--(n1); \draw[way] (n0)--(n2);
\node[anchor=east] at (-.72,.02) {$T_1$};
\end{scope}
\begin{scope}[shift={(4.50,0.00)}]
\node[tst] (n0) at (0.00,0.00) {$x_3\le 2.45$};
\node[lfA] (n1) at (-0.80,-0.72) {\textbf{1}\;0\;0};
\node[tst] (n2) at (0.56,-0.72) {$x_1\le 5.75$};
\node[lfB] (n3) at (-0.15,-1.44) {0\;\textbf{.86}\;.14};
\node[lfC,on] (n4) at (1.27,-1.44) {0\;.20\;\textbf{.80}};
\draw (n2)--(n3); \draw[way] (n2)--(n4);
\draw (n0)--(n1); \draw[way] (n0)--(n2);
\node[anchor=east] at (-.72,.02) {$T_2$};
\end{scope}
\begin{scope}[shift={(1.22,-2.06)}]
\node[tst] (n0) at (0.00,0.00) {$x_3\le 2.45$};
\node[lfA] (n1) at (-0.80,-0.72) {\textbf{1}\;0\;0};
\node[tst] (n2) at (0.56,-0.72) {$x_1\le 5.75$};
\node[lfB] (n3) at (-0.15,-1.44) {0\;\textbf{.83}\;.17};
\node[lfC,on] (n4) at (1.27,-1.44) {0\;.35\;\textbf{.65}};
\draw (n2)--(n3); \draw[way] (n2)--(n4);
\draw (n0)--(n1); \draw[way] (n0)--(n2);
\node[anchor=east] at (-.72,.02) {$T_3$};
\end{scope}
\begin{scope}[shift={(4.50,-2.06)}]
\node[tst] (n0) at (0.00,0.00) {$x_4\le 0.75$};
\node[lfA] (n1) at (-0.80,-0.72) {\textbf{1}\;0\;0};
\node[tst] (n2) at (0.56,-0.72) {$x_1\le 6.15$};
\node[lfB] (n3) at (-0.15,-1.44) {0\;\textbf{.85}\;.15};
\node[lfC,on] (n4) at (1.27,-1.44) {0\;.33\;\textbf{.67}};
\draw (n2)--(n3); \draw[way] (n2)--(n4);
\draw (n0)--(n1); \draw[way] (n0)--(n2);
\node[anchor=east] at (-.72,.02) {$T_4$};
\end{scope}
\begin{scope}[shift={(1.22,-4.12)}]
\node[tst] (n0) at (0.00,0.00) {$x_4\le 0.75$};
\node[lfA] (n1) at (-0.80,-0.72) {\textbf{1}\;0\;0};
\node[tst] (n2) at (0.56,-0.72) {$x_1\le 6.15$};
\node[lfB] (n3) at (-0.15,-1.44) {0\;\textbf{.76}\;.24};
\node[lfC,on] (n4) at (1.27,-1.44) {0\;.25\;\textbf{.75}};
\draw (n2)--(n3); \draw[way] (n2)--(n4);
\draw (n0)--(n1); \draw[way] (n0)--(n2);
\node[anchor=east] at (-.72,.02) {$T_5$};
\end{scope}
\begin{scope}[shift={(4.50,-4.12)}]
\node[tst] (n0) at (0.00,0.00) {$x_3\le 2.5$};
\node[lfA] (n1) at (-0.80,-0.72) {\textbf{1}\;0\;0};
\node[tst] (n2) at (0.56,-0.72) {$x_4\le 1.65$};
\node[lfB,on] (n3) at (-0.15,-1.44) {0\;\textbf{1}\;0};
\node[lfC] (n4) at (1.27,-1.44) {0\;.04\;\textbf{.96}};
\draw[way] (n2)--(n3); \draw (n2)--(n4);
\draw (n0)--(n1); \draw[way] (n0)--(n2);
\node[anchor=east] at (-.72,.02) {$T_6$};
\end{scope}
\begin{scope}[shift={(8.22,0.00)}]
\node[tst] (n0) at (0.00,0.00) {$x_3\le 3$};
\node[lfA] (n1) at (-0.45,-0.72) {$.29$};
\node[lfA,on] (n2) at (0.45,-0.72) {$-.29$};
\draw (n0)--(n1); \draw[way] (n0)--(n2);
\node[anchor=east] at (-.62,.02) {$T_1$};
\end{scope}
\begin{scope}[shift={(8.22,-2.06)}]
\node[tst] (n0) at (0.00,0.00) {$x_3\le 3$};
\node[lfB] (n1) at (-0.68,-0.72) {$-.28$};
\node[tst] (n2) at (0.50,-0.72) {$x_4\le 1.8$};
\node[lfB,on] (n3) at (0.15,-1.44) {$.26$};
\node[lfB] (n4) at (0.85,-1.44) {$-.26$};
\draw[way] (n2)--(n3); \draw (n2)--(n4);
\draw (n0)--(n1); \draw[way] (n0)--(n2);
\node[anchor=east] at (-.62,.02) {$T_2$};
\end{scope}
\begin{scope}[shift={(8.22,-4.12)}]
\node[tst] (n0) at (0.00,0.00) {$x_3\le 4.8$};
\node[tst] (n1) at (-0.70,-0.72) {$x_4\le 1.6$};
\node[lfC,on] (n2) at (-1.05,-1.44) {$-.29$};
\node[lfC] (n3) at (-0.35,-1.44) {$.00$};
\draw[way] (n1)--(n2); \draw (n1)--(n3);
\node[tst] (n4) at (0.70,-0.72) {$x_4\le 1.8$};
\node[lfC] (n5) at (0.35,-1.44) {$.06$};
\node[lfC] (n6) at (1.05,-1.44) {$.28$};
\draw (n4)--(n5); \draw (n4)--(n6);
\draw[way] (n0)--(n1); \draw (n0)--(n4);
\node[anchor=east] at (-.62,.02) {$T_3$};
\end{scope}
\begin{scope}[shift={(11.05,0.00)}]
\node[tst] (n0) at (0.00,0.00) {$x_3\le 3$};
\node[lfA] (n1) at (-0.45,-0.72) {$.29$};
\node[lfA,on] (n2) at (0.45,-0.72) {$-.29$};
\draw (n0)--(n1); \draw[way] (n0)--(n2);
\node[anchor=east] at (-.62,.02) {$T_4$};
\end{scope}
\begin{scope}[shift={(11.05,-2.06)}]
\node[tst] (n0) at (0.00,0.00) {$x_3\le 3$};
\node[lfB] (n1) at (-0.68,-0.72) {$-.28$};
\node[tst] (n2) at (0.50,-0.72) {$x_4\le 1.8$};
\node[lfB,on] (n3) at (0.15,-1.44) {$.25$};
\node[lfB] (n4) at (0.85,-1.44) {$-.25$};
\draw[way] (n2)--(n3); \draw (n2)--(n4);
\draw (n0)--(n1); \draw[way] (n0)--(n2);
\node[anchor=east] at (-.62,.02) {$T_5$};
\end{scope}
\begin{scope}[shift={(11.05,-4.12)}]
\node[tst] (n0) at (0.00,0.00) {$x_3\le 4.8$};
\node[tst] (n1) at (-0.70,-0.72) {$x_4\le 1.6$};
\node[lfC,on] (n2) at (-1.05,-1.44) {$-.29$};
\node[lfC] (n3) at (-0.35,-1.44) {$.00$};
\draw[way] (n1)--(n2); \draw (n1)--(n3);
\node[tst] (n4) at (0.70,-0.72) {$x_4\le 1.8$};
\node[lfC] (n5) at (0.35,-1.44) {$.05$};
\node[lfC] (n6) at (1.05,-1.44) {$.28$};
\draw (n4)--(n5); \draw (n4)--(n6);
\draw[way] (n0)--(n1); \draw (n0)--(n4);
\node[anchor=east] at (-.62,.02) {$T_6$};
\end{scope}
\node[anchor=base] at (3.17,.48) {\emph{random forest}};
\node[anchor=base] at (8.22,.48) {\emph{boosted trees, round 1}};
\node[anchor=base] at (11.05,.48) {\emph{round 2}};
\node[rotate=-90] at (12.62,-0.72) {setosa};
\node[rotate=-90] at (12.62,-2.78) {versicolor};
\node[rotate=-90] at (12.62,-4.84) {virginica};
\end{tikzpicture}}
\caption{Three ensembles on the dataset iris. Left: a random forest. A leaf shows the
probabilities $p_\ell$ of the three classes, which it adds to the scores under the soft vote;
under the hard vote it votes for the class in bold. Right: boosted trees, a column for each
round and a row for each class. A leaf shows the number $v_\ell$ that it adds to the score of the
class of its row. A point goes left when the test holds. The thick lines follow the flower of
Example~\ref{ex:ens-iris}.}
\label{fig:ens-iris}
\end{figure}

\begin{example}[Three ensembles on one dataset]\label{ex:ens-iris}
The dataset iris \citep{fisher1936} has 150 flowers of three classes, setosa, versicolor and
virginica, here $1$, $2$ and $3$, and four features, in centimetres: the length $x_1$ and the width
$x_2$ of the sepals, the length $x_3$ and the width $x_4$ of the petals. Figure~\ref{fig:ens-iris}
shows on the left a forest of six trees that scikit-learn trains on it. It is one forest, and the
two votes make two ensembles of it. Take the flower $x = (7, 3.2, 4.7, 1.4)$, a versicolor. Four trees
vote for virginica and two for versicolor: under the hard vote its scores are $(0, 2, 4)$, and
$RF_{\mathrm{hard}}(x) = 3$. But those four give virginica a probability between $.65$ and $.80$,
and the other two are certain of versicolor: under the soft vote the scores are
$(0, 3.13, 2.87)$, and $RF_{\mathrm{soft}}(x) = 2$. On the right are two rounds of XGBoost, each
with one tree for each class. The two trees of a row make the score of its class: the scores are
$(-.58, .51, -.58)$, and $BT(x) = 2$.
\end{example}

Unless a kind is named, $\TE$ is any of $RF_{\mathrm{hard}}$,
$RF_{\mathrm{soft}}$ and $BT$. We observe that all three are functions of the leaves that the point
reaches, $\TE(x) = g(\ell_1(x), \dots, \ell_n(x))$, and they remain so throughout the paper.

\subsection{Cells, boxes and reasons}\label{sec:rea-reasons}

An ensemble sees a point only through its tests. The thresholds on a feature cut the real line into
finitely many intervals, the cells, and two points with the same cells go the same way in every
tree and get the same class. So nothing is lost if the intervals of a box end at thresholds: it is
then a group of consecutive cells for each feature.

\begin{definition}[Cells]\label{def:rea-cells}
Let $f$ be a feature, and let $EU(f) = \{\theta_{f,1} < \dots < \theta_{f,m_f}\}$, the endpoint
universe of $f$ \citep{amadoriEtAl2026drifts,amadoriEtAl2026sum,amadoriEtAl2026ictcs}, be the set of
the thresholds of the tests on $f$, with $m_f \ge 0$ elements; let $M = \sum_{f=1}^{m} m_f$ be the
number of thresholds of the ensemble. With
$\theta_{f,0} = -\infty$ and $\theta_{f,m_f+1} = +\infty$, the \emph{cells} of $f$ are the
intervals
\[
C_{f,k} = (\theta_{f,k},\, \theta_{f,k+1}] \cap \mathbb{R}, \qquad k = 0, \dots, m_f ,
\]
and $k$ is the \emph{index} of $C_{f,k}$. The cells of $f$ partition the real line, and none is
empty. So the value $x_f$ of a point $x$ lies in exactly one of them, whose index is
$\mathrm{cell}_f(x)$: the only $k$ with $\theta_{f,k} < x_f \le \theta_{f,k+1}$. A \emph{cell
vector} is a vector $b = (b_1, \dots, b_m)$ of indices, with $0 \le b_f \le m_f$ for every $f$.
The cell vector of the point $x$ is $(\mathrm{cell}_1(x), \dots, \mathrm{cell}_m(x))$; every cell
vector is that of some point, because no cell is empty.
\end{definition}

\begin{definition}[Boxes]\label{def:rea-box}
A \emph{box} $I$ gives every feature $f$ an interval of indices of its cells,
$I(f) = [\,l_f, h_f\,] = \{l_f, l_f + 1, \dots, h_f\}$ with $0 \le l_f \le h_f \le m_f$; to name
the box, its ends are written $l_f(I)$ and $h_f(I)$. A cell vector $b$ \emph{lies in} $I$, written
$b \in I$, if $b_f \in I(f)$ for every $f$. A point $x$ is \emph{in} $I$, written $x \in I$, if its
cell vector lies in $I$, that is, if $\theta_{f,l_f} < x_f \le \theta_{f,h_f+1}$ for every $f$. A
box $I$ \emph{lies in} a box $J$, or $J$ \emph{contains} $I$, written $I \sqsubseteq J$, if
$I(f) \subseteq J(f)$ for every $f$, that is, if every point of $I$ is in $J$. A box $I$
\emph{frees} a feature $f$, and $f$ is \emph{free} in $I$, if $I(f) = [\,0, m_f\,]$; the
\emph{support} $\mathrm{supp}(I)$ is the set of the features that are not free in $I$, and the
\emph{free box} $I_{\mathrm{lib}}$ frees every feature.
\end{definition}

\begin{definition}[Reason, maximal reason]\label{def:rea-reason}\label{def:rea-maximal}
Let $x_0$ be a point, the \emph{sample} to explain, and $c^* = \TE(x_0)$ its class. The box of its
cells is $I_0$, with $I_0(f) = [\,\mathrm{cell}_f(x_0), \mathrm{cell}_f(x_0)\,]$ for every $f$; so a
box $I$ contains $x_0$, or is \emph{around} $x_0$, exactly when $I_0 \sqsubseteq I$. A box $I$ is a
\emph{reason} for $x_0$ if $x_0 \in I$ and $\TE(x) = c^*$ for every point $x \in I$. The
\emph{extensions by one cell} of a box $I$ are the boxes $I^{f+}$, with $[\,l_f, h_f + 1\,]$ on $f$,
for every $f$ with $h_f < m_f$, and $I^{f-}$, with $[\,l_f - 1, h_f\,]$ on $f$, for every $f$ with
$l_f > 0$; on the other features they are as $I$, and they are at most $2m$. A reason for $x_0$ is
\emph{maximal} if none of its extensions by one cell is a reason for $x_0$; $\mathrm{Max}(x_0)$, or
$\mathrm{Max}$, is the set of the maximal reasons for $x_0$.
\end{definition}

\begin{lemma}[The vote is a function of the cells]\label{lem:rea-cells}
A point $x$ goes left at a test $(f, \theta_{f,j})$ if and only if $\mathrm{cell}_f(x) < j$. Hence
two points with the same cell vector reach the same leaves and have the same class, the
\emph{class of the cell vector}.
\end{lemma}

\begin{proposition}[Downward closure; maximality]\label{prop:rea-basic}
For every sample $x_0$:
\begin{enumerate}[label=\textup{(\roman*)},ref=\thetheorem(\roman*),leftmargin=*,nosep]
\item\label{prop:rea-down} if $J$ is a reason for $x_0$ and $x_0 \in I \sqsubseteq J$, then $I$ is a
  reason for $x_0$; and $I_0$ is one;
\item\label{prop:rea-inclusion} a reason for $x_0$ is maximal if and only if no other reason for $x_0$
  contains it.
\end{enumerate}
\end{proposition}

\begin{proof}[Proof of Lemma~\ref{lem:rea-cells} and of Proposition~\ref{prop:rea-basic}]
Let $k = \mathrm{cell}_f(x)$: if $k < j$ then $x_f \le \theta_{f,k+1} \le \theta_{f,j}$, and if
$k \ge j$ then $x_f > \theta_{f,k} \ge \theta_{f,j}$. So the cell vector of a point decides every
test and its leaf in every tree. (i) The points of $I$ are points of $J$, and the vote is
constant on $I_0$ by the lemma. (ii) If no other reason contains $I$, none of its extensions by one
cell is a reason, because each of them strictly contains $I$. Conversely, a reason $J \neq I$ with
$I \sqsubseteq J$ is wider than $I$ on one side of some feature $f$: it contains $I^{f+}$ or
$I^{f-}$, which is a reason by (i), and $I$ is not maximal.
\end{proof}

By definition, every bound of a maximal reason is needed: one cell beyond it, within the other bounds,
lies a point of another class. By (ii), the maximal reasons are the reasons that are maximal for
inclusion, and we use either form from now on. The boxes are finitely many, so a box around $x_0$ is a reason exactly
when it lies in a member of $\mathrm{Max}$. So the complete list decides by containment, without the
ensemble, whether a box around $x_0$ suffices for the decision, and no member is redundant, as they
are pairwise incomparable. Both items of Proposition~\ref{prop:rea-basic} are in
\citet{amadoriEtAl2026sum}, without proof and for the hard vote; the extensions by one cell are the
most specific generalisations of \citet[Proposition~3]{audemardEtAl2026}, read on boxes.

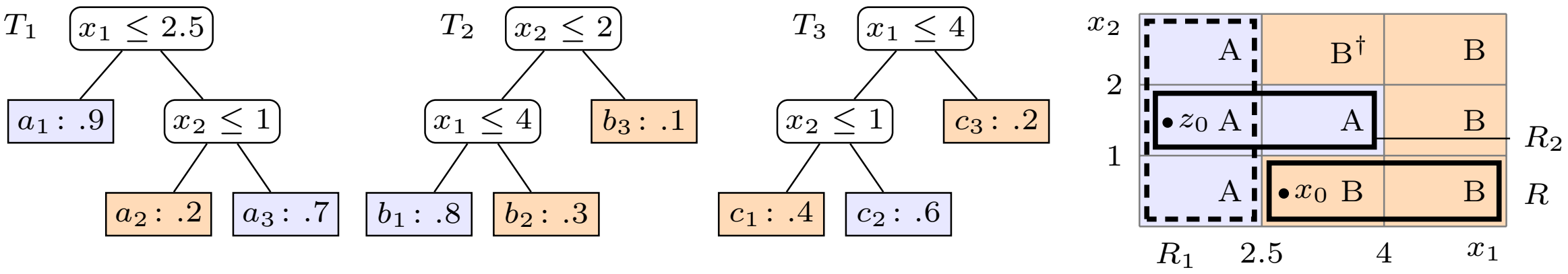
\begin{figure}[t]
\centering
\scalebox{1.2}{\begin{tikzpicture}[x=1cm,y=1cm,font=\drawingfont,
  tst/.style={draw,rounded corners=2.5pt,inner sep=1.8pt,minimum height=3.5mm},
  lfA/.style={draw,inner sep=1.4pt,fill=blue!9,minimum width=8.6mm,minimum height=3.5mm},
  lfB/.style={draw,inner sep=1.4pt,fill=orange!28,minimum width=8.6mm,minimum height=3.5mm}]
\begin{scope}[xshift=1.17cm]
\node[tst] (r) at (0,0) {$x_1\le 2.5$};
\node[lfA] (a) at (-0.66,-0.76) {$a_1\colon .9$};
\node[tst] (n) at (0.66,-0.76) {$x_2\le 1$};
\node[lfB] (b) at (0.14,-1.52) {$a_2\colon .2$};
\node[lfA] (c) at (1.18,-1.52) {$a_3\colon .7$};
\draw (r)--(a) (r)--(n) (n)--(b) (n)--(c);
\node at (-0.98,0.02) {$T_1$};
\end{scope}
\begin{scope}[xshift=4.62cm]
\node[tst] (r) at (0,0) {$x_2\le 2$};
\node[tst] (n) at (-0.66,-0.76) {$x_1\le 4$};
\node[lfB] (c) at (0.66,-0.76) {$b_3\colon .1$};
\node[lfA] (a) at (-1.18,-1.52) {$b_1\colon .8$};
\node[lfB] (b) at (-0.14,-1.52) {$b_2\colon .3$};
\draw (r)--(n) (r)--(c) (n)--(a) (n)--(b);
\node at (-0.86,0.02) {$T_2$};
\end{scope}
\begin{scope}[xshift=7.50cm]
\node[tst] (r) at (0,0) {$x_1\le 4$};
\node[tst] (n) at (-0.66,-0.76) {$x_2\le 1$};
\node[lfB] (c) at (0.66,-0.76) {$c_3\colon .2$};
\node[lfB] (a) at (-1.18,-1.52) {$c_1\colon .4$};
\node[lfA] (b) at (-0.14,-1.52) {$c_2\colon .6$};
\draw (r)--(n) (r)--(c) (n)--(a) (n)--(b);
\node at (-0.86,0.02) {$T_3$};
\end{scope}
\begin{scope}[xshift=9.33cm,yshift=-1.62cm]
\foreach \i/\j in {0/0,0/1,0/2,1/1}
  \fill[blue!9] (\i,0.58*\j) rectangle ++(1,0.58);
\foreach \i/\j in {1/0,2/0,2/1,2/2,1/2}
  \fill[orange!28] (\i,0.58*\j) rectangle ++(1,0.58);
\draw[gray,thin] (0,0) grid[xstep=1,ystep=0.58] (3,1.74);
\foreach \i/\j in {0/0,0/1,0/2,1/1} \node at (\i+0.74,0.58*\j+0.29) {A};
\foreach \i/\j in {1/0,2/0,2/1,2/2} \node at (\i+0.74,0.58*\j+0.29) {B};
\node at (1.72,1.45) {B$^{\dagger}$};
\draw[very thick] (1.06,0.06) rectangle (2.94,0.52);
\draw[very thick,densely dashed] (0.06,0.06) rectangle (0.94,1.68);
\draw[very thick] (0.13,0.65) rectangle (1.92,1.09);
\fill (1.18,0.27) circle (1.2pt) node[right=-1.5pt] {$x_0$};
\fill (0.23,0.85) circle (1.2pt) node[right=-1.5pt] {$z_0$};
\node[right] at (3,0.27) {$R$};
\draw[thin] (1.92,0.72) -- (3.03,0.72);
\node[right] at (3,0.72) {$R_2$};
\node[below] at (0.3,0) {$R_1$};
\node[below] at (1,0) {$2.5$};
\node[below] at (2,0) {$4$};
\node[left] at (0,0.58) {$1$};
\node[left] at (0,1.16) {$2$};
\node[below] at (2.82,0) {$x_1$};
\node[left] at (0,1.64) {$x_2$};
\end{scope}
\end{tikzpicture}}
\caption{The running example: the three trees, in which a point goes left when the test holds and
a leaf shows its name and the probability of the class A; and the classes of the nine cell vectors
under the soft vote ($\dagger$: A under the hard vote), with $x_0$, $z_0$ and their maximal reasons
($R_1$ dashed).}
\label{fig:rea-running}
\end{figure}

\begin{example}[The running example]\label{ex:rea-running}
Figure~\ref{fig:rea-running} shows a forest of three trees over two features, with the classes
$\mathrm{A} = 1$ and $\mathrm{B} = 2$. Here $EU(1) = \{2.5, 4\}$, $EU(2) = \{1, 2\}$ and $M = 4$.
A cell vector has the class A under the soft vote when the probabilities of A in its leaves sum
to at least $1.5$, and under the hard vote when at least two of them exceed $0.5$. The two votes
differ only on the cell vector $(1,2)$, at the top centre, with the leaves $a_3$, $b_3$, $c_2$ and
the sum $1.4$; the soft vote is meant unless the hard vote is named. The sample
$x_0 = (3.1, 0.2)$ has the class B and one maximal reason, $R = [1,2] \times [0,0]$, that is,
$x_1 > 2.5$ and $x_2 \le 1$: its extensions by one cell take in the cell vectors $(0,0)$ and
$(1,1)$, of class A, and every box around $x_0$ that does not lie in $R$ contains one of them. The
sample $z_0 = (1.5, 1.5)$ has the
class A and two maximal reasons: $R_1 = [0,0] \times [0,2]$, that is, $x_1 \le 2.5$ with $x_2$
free, and $R_2 = [0,1] \times [1,1]$, that is, $x_1 \le 4$ and $1 < x_2 \le 2$. Under the hard
vote $R_2$ is $[0,1] \times [1,2]$.
\end{example}

\subsection{From one kind of ensemble to another}\label{sec:app-ens-kinds}

\begin{lemma}[From the hard vote to the soft vote and to boosted trees]\label{lem:app-ens-transfer}\label{lem:app-cx-transfer}\label{lem:cx-transfer}
Let $T_1, \dots, T_n$ be a forest with \emph{one-hot} leaves: for every leaf $\ell$, $p_\ell = e_c$ for
some class $c$, that is, every leaf is labelled with one class.
\begin{enumerate}[label=\textup{(\roman*)},leftmargin=*,nosep]
\item The forest has the same scores under the hard vote and under the soft vote. So
  $RF_{\mathrm{hard}}(x) = RF_{\mathrm{soft}}(x)$ for every point $x$.
\item Take the boosted trees that have, for every class $c$ and every $i$, a copy of $T_i$ in the
  group $\mathcal{T}_c$, with the value $v_\ell = p_\ell(c)$ on the copy of the leaf $\ell$, and no
  constants. They have the scores of the forest. So $BT(x) = RF_{\mathrm{soft}}(x)$ for
  every point $x$.
\item If there are two classes, take the boosted trees that have only the group $\mathcal{T}_2$,
  as the libraries write them, with a copy of every $T_i$ and the value $p_\ell(2) - p_\ell(1)$ on the copy of the leaf $\ell$,
  and no constants. They give every point the class that the forest gives it.
\end{enumerate}
All these ensembles have the same thresholds, hence the same cells and the same boxes, and for
every sample the same reasons and the same maximal reasons. A point is \emph{tied} in one of them,
that is, two classes have the largest score at it, if and only if it is tied in each of the
others. The boosted trees of \textup{(ii)} have one copy of every tree of the forest for each
class, and those of \textup{(iii)} have one copy of every tree; a copy has the internal nodes of
the tree that it copies.
\end{lemma}

\begin{proof}
(i) A leaf with $p_\ell = e_c$ votes for $c$, so $\hat p_\ell = e_c = p_\ell$ under the hard vote
as under the soft vote. The two votes have the same scores: the score of a class $c$ is the
number $N_c(x)$ of the trees in which $x$ reaches a leaf with $e_c$. (ii) A copy of $T_i$ has the
tests of $T_i$, so a point $x$ reaches in it the copy of $\ell_i(x)$. The copies in the group
$\mathcal{T}_c$ add the values $p_{\ell_i(x)}(c)$ to the score of $c$, and nothing to the other
scores. So the score of $c$ is $\sum_{i} p_{\ell_i(x)}(c)$, its score under the soft vote; this
holds for every forest, one-hot or not. Ensembles with the same scores give every point the same
class and tie the same points. (iii) The value on the copy of a leaf is $1$ if the leaf has $e_2$
and $-1$ if it has $e_1$, so the scores are $s_1(x) = 0$ and $s_2(x) = N_2(x) - N_1(x)$. The
class $2$ wins when $s_2(x) > s_1(x)$, that is, when $N_2(x) > N_1(x)$, as in the forest; and the
point is tied when $s_1(x) = s_2(x)$, that is, when $N_1(x) = N_2(x)$, as in the forest, whose
scores are $N_1(x)$ and $N_2(x)$. The trees of all these ensembles have the tests of the forest,
and the definitions of a reason and of a maximal reason mention only the boxes and the classes of
the points: they select the same boxes in all of them.
\end{proof}

\subsection{Reasons and the explanations of the literature}\label{sec:dic}

Three published notions are close to the maximal reason. A set $S$ of features is
\emph{sufficient} for $x_0$, or a weak abductive explanation, if every point with the values of
$x_0$ on $S$ has the class $c^*$, that is, if the box $I_S$ that keeps the features of $S$ in the
cells of $x_0$ and frees the others is a reason for $x_0$. An \emph{abductive explanation} of
$x_0$ is a sufficient set that is minimal for inclusion \citep{shihEtAl2018,ignatievEtAl2019}, a
sufficient reason in \citet{darwicheHirth2023}. An \emph{interval-inflated explanation} of $x_0$ is
a pair $(X, E)$ of an abductive explanation $X$ and a product $E = \prod_f E_f$ of real intervals
that contains $x_0$, has $E_f = \mathbb{R}$ for $f \notin X$, has only points of class $c^*$, and
is maximal for inclusion with these properties: the inflated explanation of
\citet{izzaEtAl2024}, with its ranges restricted to intervals, as
\citet[Section~4]{izzaEtAl2025} take them for tree ensembles.

The third notion is that of \citet[Definitions~3 and~5 to~10]{cooperAmgoud2023}, who explain under
constraints; here the constraints say how the thresholds are ordered. Take as Boolean features an
atom $p_{f,j}$ for every threshold, read ``$x_f > \theta_{f,j}$'', and as constraints the theory
$T$ of the implications $p_{f,j+1} \rightarrow p_{f,j}$. The models of $T$ are one for each cell
vector, and each has the class of its cell vector. A \emph{term for $x_0$} is a set $t$ of literals
over these atoms that are true of $x_0$; the points that satisfy it are those of a box, $I_t$,
which contains $x_0$. A term for $x_0$ is a \emph{weak abductive explanation under the constraints}
if every model of $T$ that satisfies it has the class $c^*$. A weak one is a \emph{coverage-based
prime-implicant explanation} if the models of $T$ that satisfy it are not strictly included in
those that satisfy another weak one. Among these explanations, the \emph{minimal} ones are those of
which no proper subset is one, and the \emph{preferred} ones are representatives of the minimal
ones, one for each set of models.

\begin{proposition}[Correspondence with the published explanations]\label{prop:dic}
For every vote that is a function of the leaves reached, over the feature space $\mathbb{R}^m$, and
for every sample $x_0$:
\begin{enumerate}[label=\textup{(\roman*)},ref=\thetheorem(\roman*),leftmargin=*,nosep]
\item\label{prop:dic-axp} if every feature has at most one threshold, then
  $I \mapsto \mathrm{supp}(I)$ is a bijection from the boxes that contain $x_0$ onto the sets of
  features that have a threshold; it reverses inclusion, and it maps the reasons onto the
  sufficient ones and the maximal reasons onto the abductive explanations. In general, the box
  $I_S$ of an abductive explanation $S$ is a reason for $x_0$, and every maximal reason that
  contains it has support $S$; $I_S$ itself need not be maximal;
\item\label{prop:dic-inflated} the interval-inflated explanations of $x_0$ are exactly the pairs
  $(\mathrm{supp}(R), R)$ where $R$, as a set of points, is a maximal reason whose support is an
  abductive explanation;
\item\label{prop:dic-cpi} a term $t$ for $x_0$ is a weak abductive explanation under the constraints
  if and only if $I_t$ is a reason for $x_0$, and a coverage-based prime-implicant explanation if
  and only if $I_t$ is a maximal reason for $x_0$. For every $R \in \mathrm{Max}$, the terms whose
  box is $R$ have a least one for inclusion, $t_R$; the terms $t_R$ are the minimal coverage-based
  prime-implicant explanations, which are also the preferred ones.
\end{enumerate}
\end{proposition}

Most of the proposition is known. Through~(iii), the first half of~(i) is the case without constraints of \citet[Proposition~4]{cooperAmgoud2023}, and its second
half is where the inflated explanations of \citet{izzaEtAl2024} start. Item~(ii) is not in print
for boxes, to our knowledge; for ranges that are arbitrary sets of values, as the definition is
printed, the corresponding fact is \citet[Proposition~8]{jiDarwiche2023}. For two classes
the explanations of~(iii) are those of \citet[Definition~1]{audemardEtAl2026}, who take $T$ for
tree-based models; we add the reading on boxes, any number of classes and the three kinds of
ensemble. In logical terms, the maximal reasons are the boxes of the prime implicants modulo $T$
of ``the class is $c^*$'' that $x_0$ satisfies, where prime means weakest modulo $T$, as the end of the proof of~(iii) shows. So the problem that \citet{cooperAmgoud2023} leave open, to enumerate the
preferred coverage-based explanations, is here, for the theory of the thresholds, to enumerate
$\mathrm{Max}$.

\runin{What the proofs use.} Sections~\ref{sec:app-dic-sets}, \ref{sec:app-dic-inflated} and~\ref{sec:app-dic-cpi} prove the three items of
Proposition~\ref{prop:dic}. In the rest of Section~\ref{sec:reasons}, except for the forests $G_q$ of
Section~\ref{sec:app-dic-families}, $\TE$ is any vote that is a function of the leaves reached,
and the proofs use the ensemble through two facts only.
\begin{description}[leftmargin=2.6em,labelwidth=2.1em,labelsep=0.5em,font=\normalfont,nosep]
\item[(R0)] Every cell vector is that of some point (Definition~\ref{def:rea-cells}).
\item[(R1)] The class of a point depends only on its cell vector (Lemma~\ref{lem:rea-cells}).
\end{description}
So the statements hold for the three kinds of ensemble, for any number of classes and for any rule
of ties. They do not need every leaf to be reached by some point, and the sample $x_0$ may lie
on a threshold or have features that no tree tests. They do need the feature space to be
$\mathbb{R}^m$: if a feature took its values in a subset of the line, a cell could contain none of
them, and the sufficient sets would change. For a box $I$ we write
$\reapts{I} = \prod_f \bigl( (\theta_{f,l_f}, \theta_{f,h_f+1}] \cap \mathbb{R} \bigr)$ for the set of its points.

\subsubsection{Boxes and sets of features}\label{sec:app-dic-sets}

\begin{lemma}\label{lem:app-dic-boxes}
Let $x_0$ be a sample, $I$ and $J$ boxes, and $S \subseteq S'$ sets of features.
\begin{enumerate}[label=\textup{(\roman*)},leftmargin=*,nosep]
\item $I \sqsubseteq J$ if and only if $\reapts{I} \subseteq \reapts{J}$; hence
  $\reapts{I} = \reapts{J}$ only if $I = J$.
\item $\mathrm{supp}(I_S)$ is the set of the features of $S$ that have a threshold, and
  $I_{S'} \sqsubseteq I_S$; if $x_0 \in I$, then $I_{\mathrm{supp}(I)} \sqsubseteq I$.
\item Every point with the values of $x_0$ on $S$ has the class $c^*$ if and only if $I_S$ is a
  reason for $x_0$: the two readings of ``$S$ is sufficient for $x_0$'' at the
  beginning of Section~\ref{sec:dic} agree.
\item If $S$ is sufficient for $x_0$, then so is $S'$, and $S$ contains an abductive explanation
  of $x_0$. The support of a reason for $x_0$ is sufficient for $x_0$.
\item An abductive explanation of $x_0$ contains no feature without thresholds.
\end{enumerate}
\end{lemma}

\begin{proof}
(i) If $I \sqsubseteq J$, a point of $I$ is in $J$ by the definition. Conversely, let every point
of $I$ be in $J$, and let $k \in I(f)$. By (R0) some point of $I$ has the cell $k$ on $f$; it is
in $J$, so $k \in J(f)$.
(ii) On a feature $f \in S$ the interval $I_S(f)$ is the single cell of $x_0$, which is $[0, m_f]$
exactly when $m_f = 0$; on $f \notin S$ it is $[0, m_f]$. On every feature, $I_{S'}(f)$ is
$I_S(f)$ or the cell of $x_0$, which is in $I_S(f)$. If $x_0 \in I$, the cell of $x_0$ on a
feature of $\mathrm{supp}(I)$ is in $I(f)$, and on the other features $I(f) = [0, m_f]$.
(iii) The box $I_S$ contains $x_0$. Let $I_S$ be a reason. A point with the values of $x_0$ on $S$
has the cells of $x_0$ on $S$, so it is in $I_S$ and has the class $c^*$. Conversely, let every
point with the values of $x_0$ on $S$ have the class $c^*$, and let $x \in I_S$. The point $x'$
with the values of $x_0$ on $S$ and those of $x$ elsewhere has the class $c^*$, and it has the cell
vector of $x$, because $x$ has the cells of $x_0$ on $S$. By (R1), $\TE(x) = c^*$.
(iv) By (ii), $x_0 \in I_{S'} \sqsubseteq I_S$; so if $I_S$ is a reason then $I_{S'}$ is one
(Proposition~\ref{prop:rea-down}), and (iii) applies. The sufficient subsets of $S$ are finitely
many, and one that is minimal among them is minimal among all the sufficient sets. If $I$ is a
reason for $x_0$, then $I_{\mathrm{supp}(I)}$ is one by (ii) and Proposition~\ref{prop:rea-down},
and $\mathrm{supp}(I)$ is sufficient by (iii).
(v) If $m_f = 0$ then $I_{S \setminus \{f\}} = I_S$, so by (iii) the set $S \setminus \{f\}$ is
sufficient whenever $S$ is.
\end{proof}

\begin{proof}[Proof of Proposition~\ref{prop:dic-axp}]
Assume first that every feature has at most one threshold, and let $F_1$ be the set of the
features that have one. A feature outside $F_1$ is free in every box. For $f \in F_1$, the
intervals of cells that contain the cell $a$ of $x_0$ are $[a, a]$ and $[0, 1]$. So a box $I$
around $x_0$ has the cell of $x_0$ on the features of its support, which is a subset of $F_1$, and
is free elsewhere: $I = I_{\mathrm{supp}(I)}$. Conversely $\mathrm{supp}(I_S) = S$ for every
$S \subseteq F_1$, by Lemma~\ref{lem:app-dic-boxes}(ii). Hence $I \mapsto \mathrm{supp}(I)$ and
$S \mapsto I_S$ are inverse bijections between the boxes around $x_0$ and the subsets of $F_1$.
Let $S, S' \subseteq F_1$. If $S \subseteq S'$ then $I_{S'} \sqsubseteq I_S$; and if some $f$ is in
$S$ and not in $S'$, then $I_{S'}(f) = [0, 1]$ is not contained in $I_S(f)$. So the bijection
reverses inclusion. By Lemma~\ref{lem:app-dic-boxes}(iii), the box $I = I_{\mathrm{supp}(I)}$ is a
reason exactly when its support is sufficient: the reasons correspond to the sufficient subsets of
$F_1$. As the order is reversed, the maximal reasons correspond to the sufficient subsets of
$F_1$ that are minimal among them. These are the abductive explanations of $x_0$, because a
sufficient subset of a subset of $F_1$ is a subset of $F_1$, and because every abductive
explanation is a subset of $F_1$, by Lemma~\ref{lem:app-dic-boxes}(v).

With any number of thresholds, let $S$ be an abductive explanation of $x_0$. By
Lemma~\ref{lem:app-dic-boxes}, $I_S$ is a reason by its item (iii), and its support is $S$ by its
items (ii) and (v). Let $R$ be a maximal reason with $I_S \sqsubseteq R$. A feature that is free
in $I_S$ is free in $R$, so $\mathrm{supp}(R) \subseteq S$; by Lemma~\ref{lem:app-dic-boxes}(iv)
the set $\mathrm{supp}(R)$ is sufficient, and $S$ is minimal, so $\mathrm{supp}(R) = S$. The box
$I_S$ need not be maximal. In Example~\ref{ex:rea-running} neither $\{1\}$ nor $\{2\}$ is
sufficient for $x_0$: the box $I_{\{1\}} = [1,1] \times [0,2]$ contains the cell vector $(1,1)$
and the box $I_{\{2\}} = [0,2] \times [0,0]$ contains $(0,0)$, both of class A. So $\{1, 2\}$ is
the only abductive explanation of $x_0$, and its box is $I_0$, which lies strictly in $R$.
\end{proof}

Minimality and maximality say different things. That $S$ is minimal means that no feature of $S$ can be
freed; that a box is maximal means that no interval can be widened by one cell.

\subsubsection{Inflated explanations}\label{sec:app-dic-inflated}

\begin{lemma}[The hull]\label{lem:app-rea-hull}
Let $B = \prod_f J_f$ be a product of non-empty intervals of the real line, with ends of any kind:
open or closed, finite or infinite. Let $\reahull(B)$ give every feature $f$ the set of the
indices $k$ such that the cell $C_{f,k}$ meets $J_f$.
\begin{enumerate}[label=\textup{(\roman*)},leftmargin=*,nosep]
\item $\reahull(B)$ is a box, and $B \subseteq \reapts{\reahull(B)}$.
\item If $\TE$ is constant on $B$, it is constant on $\reapts{\reahull(B)}$, with the same value.
\item $\reahull(\reapts{I}) = I$ for every box $I$, and $B \subseteq B'$ implies
  $\reahull(B) \sqsubseteq \reahull(B')$.
\end{enumerate}
\end{lemma}

\begin{proof}
(i) The cells cover the line, so some cell meets $J_f$. Let $k < k'' < k'$, and let
$y \in C_{f,k} \cap J_f$ and $y' \in C_{f,k'} \cap J_f$. Every $z \in C_{f,k''}$ has
$y \le \theta_{f,k+1} \le \theta_{f,k''} < z \le \theta_{f,k''+1} \le \theta_{f,k'} < y'$, so
$z \in J_f$, because $J_f$ is an interval. Hence the cell $C_{f,k''}$, which is not empty, meets
$J_f$: the indices form an interval. For $x \in B$ the cell of $x_f$ meets $J_f$ at $x_f$, so
$x \in \reapts{\reahull(B)}$.
(ii) Let $c$ be the value of $\TE$ on $B$, and let $x \in \reapts{\reahull(B)}$. For every $f$ the
cell of $x_f$ meets $J_f$; take $y_f$ in both. The point $y = (y_f)_f$ is in $B$, because $B$ is
a product, so $\TE(y) = c$; and $y$ has the cell vector of $x$, so $\TE(x) = c$ by (R1).
(iii) On a feature $f$ the points of $I$ fill the union of the cells of $I(f)$, and the cells are
disjoint and not empty: the cells that meet this union are exactly those of $I(f)$. The second
claim is immediate.
\end{proof}

The lemma needs both that $B$ is a product, for (ii), and that its sides are intervals, for (i).

\begin{proof}[Proof of Proposition~\ref{prop:dic-inflated}]
For a set $X$ of features, call \emph{$X$-candidate} a product $E = \prod_f E_f$ of intervals of
the real line such that $x_0 \in E$, $E_f = \mathbb{R}$ for every $f \notin X$, and $\TE(x) = c^*$
for every $x \in E$. An interval-inflated explanation of $x_0$ is a pair $(X, E)$ of an abductive
explanation $X$ of $x_0$ and an $X$-candidate $E$ that is maximal for inclusion among the
$X$-candidates.

Let $(X, E)$ be one. By Lemma~\ref{lem:app-rea-hull}, the set $E' = \reapts{\reahull(E)}$ contains
$E$, hence $x_0$, and $\TE$ is $c^*$ on it; for $f \notin X$ the side $E_f = \mathbb{R}$ meets every
cell, so $E'_f = \mathbb{R}$. So $E'$ is an $X$-candidate, and $E = E'$ because $E$ is maximal. Put
$R = \reahull(E)$: it is a reason for $x_0$, and $\reapts{R} = E$. The features outside $X$ are
free in $R$, so $\mathrm{supp}(R) \subseteq X$; the support of a reason is sufficient
(Lemma~\ref{lem:app-dic-boxes}(iv)) and $X$ is minimal, so $\mathrm{supp}(R) = X$. Let $J$ be a
reason with $R \sqsubseteq J$. The features outside $X$ are free in $J$, so $\reapts{J}$ is an
$X$-candidate that contains $E$. Hence $\reapts{J} = E = \reapts{R}$, and $J = R$ by
Lemma~\ref{lem:app-dic-boxes}(i). So $R$ is a maximal reason, and its support is $X$.

Conversely, let $R$ be a maximal reason for $x_0$ whose support $X$ is an abductive explanation.
Then $\reapts{R}$ is an $X$-candidate. Let $E''$ be an $X$-candidate that contains it. By
Lemma~\ref{lem:app-rea-hull}, $\reahull(E'')$ is a reason for $x_0$ and
$R = \reahull(\reapts{R}) \sqsubseteq \reahull(E'')$. As $R$ is maximal, $\reahull(E'') = R$, and
$E'' \subseteq \reapts{\reahull(E'')} = \reapts{R}$. So $\reapts{R}$ is a maximal $X$-candidate,
and $(X, \reapts{R})$ is an interval-inflated explanation of $x_0$.
\end{proof}

\begin{remark}[The definition of an inflated explanation]\label{rem:app-dic-inflated}
The two published definitions differ from the one at the beginning of Section~\ref{sec:dic} in three points.
(i)~\citet[Section~2.2]{izzaEtAl2025} also ask that the range of every feature of $X$ be a proper
subset of its domain. This changes nothing. When $X$ is an abductive explanation, no
$X$-candidate $E$ has $E_f = \mathbb{R}$ for some $f \in X$: the support of the reason
$\reahull(E)$ would be a sufficient subset of $X$ that does not contain $f$, against the
minimality of $X$. So the candidates are the same with and without this condition, and so are
the maximal ones.
(ii)~\citet[Section~3.1]{izzaEtAl2024} ask that no single range can be enlarged. This is the same
maximality. If an $X$-candidate $E''$ strictly contains $E$, take $f$ with $E_f \neq E''_f$: the
product that has $E''_f$ on $f$ and the sides of $E$ elsewhere is contained in $E''$ and contains
$x_0$, so it is an $X$-candidate that enlarges $E$ on one feature only.
(iii)~Both definitions are printed for ranges that are arbitrary sets of values.
Proposition~\ref{prop:dic-inflated} is about ranges that are intervals, and it does not extend to
sets. Take one feature with three cells, of the classes $1$, $2$ and $1$, and $x_0$ in the first
cell. The only maximal reason is the box $[0,0]$ of the first cell, while the largest set of values on which the
class is that of $x_0$ is the union of the first and the third cell, which is not a box.

If $X$ is only asked to be sufficient, and the condition of (i) is not imposed, the two halves of
the proof above still hold, the first one without its sentence on the support. So the maximal
$X$-candidates, over all the sufficient sets $X$, are exactly the sets $\reapts{R}$ with
$R \in \mathrm{Max}$, each obtained with $X = \mathrm{supp}(R)$: the interval-inflated explanations
are the maximal reasons that pass one test, the minimality of the support.
\end{remark}

\subsubsection{Coverage-based explanations}\label{sec:app-dic-cpi}

The proof of Proposition~\ref{prop:dic-cpi} rests on one fact: entailment modulo $T$ is inclusion of boxes.

\begin{proof}[Proof of Proposition~\ref{prop:dic-cpi}]
A \emph{world} is a truth assignment of the atoms. The world $w_x$ of a point $x$ makes $p_{f,j}$
true exactly when $x_f > \theta_{f,j}$, that is, when $j \le \mathrm{cell}_f(x)$
(Lemma~\ref{lem:rea-cells}). So $w_x$ is a model of $T$, and it is determined by the cell vector of
$x$ and determines it. Conversely, in a model $w$ of $T$ the true atoms of a feature $f$ are
$p_{f,1}, \dots, p_{f,a_f}$ for some $a_f$ between $0$ and $m_f$, and by (R0) some point has the
cell vector $(a_f)_f$: its world is $w$. So the models of $T$ are the worlds of the points, one
for each cell vector, and by (R1) a model of $T$ has a class: the class of the points whose world
it is.

\runin{Terms and boxes.} Let $t$ be a set of literals, true of $x_0$ or not. For a feature $f$, let
$L_f$ be the largest $j$ with $p_{f,j} \in t$, or $0$ if there is none, and let $U_f$ be the least
$j$ with $\neg p_{f,j} \in t$, or $m_f + 1$ if there is none. A point $x$ satisfies $t$ exactly
when $L_f \le \mathrm{cell}_f(x) < U_f$ for every $f$. So some model of $T$ satisfies $t$ exactly
when $L_f < U_f$ for every $f$; we then call $t$ \emph{consistent}, and $I_t$ is the box with the
interval $[\,L_f, U_f - 1\,]$ on every $f$: its points are the points that satisfy $t$, and the
models of $T$ that satisfy $t$ are their worlds. For consistent $t$ and $t'$, the term $t$ entails
$t'$ modulo $T$ exactly when every point of $I_t$ is in $I_{t'}$, that is, when
$I_t \sqsubseteq I_{t'}$ (Lemma~\ref{lem:app-dic-boxes}(i)). A term for $x_0$ is consistent, and
its box contains $x_0$. For a box $I$, let $t_I$ consist of the literal $p_{f,l_f}$ for every $f$
with $l_f \ge 1$ and of the literal $\neg p_{f,h_f+1}$ for every $f$ with $h_f < m_f$: at most two
literals for each feature. Then $I_{t_I} = I$, and $t_I \subseteq t$ for every $t$ with
$I_t = I$, because $L_f = l_f \ge 1$ needs $p_{f,l_f} \in t$ and $U_f = h_f + 1 \le m_f$ needs
$\neg p_{f,h_f+1} \in t$. If $I$ contains $x_0$, the literals of $t_I$ are true of $x_0$.

\runin{The definitions of Cooper and Amgoud.} Their setting has features with finite domains,
constraints, a classifier, and an \emph{instance}, their word for a point, to explain; the
candidate explanations are the partial assignments that the instance satisfies. Here the features
are the atoms, the constraints are $T$, the feasible instances are the models of $T$ with the
classes given above, the instance is $w_{x_0}$, and the candidates are the terms for $x_0$. The
classes of the truth assignments that are not models of $T$ play no part, because the definitions
used here quantify over the feasible instances only. The coverage of $t$ is the set of the
feasible instances that satisfy it (their Definition~5), so by the paragraph above $t'$ subsumes
$t$ (their Definition~6) exactly when $I_t \sqsubseteq I_{t'}$. A weak abductive explanation
under the constraints is a candidate $t$ such that every feasible instance that satisfies it has
the class of the instance; their Definition~3 also asks that the candidate satisfy the
constraints, as a part of a feasible instance does. This says that every point of $I_t$ has the
class $c^*$, that is, that $I_t$ is a reason for $x_0$. A coverage-based prime-implicant
explanation is a weak one that no weak one strictly subsumes (their Definition~7). The boxes of
the terms for $x_0$ are all the boxes around $x_0$, and every reason for $x_0$ is one of them. So
$t$ is such an explanation exactly when $I_t$ is a reason for $x_0$ and no reason for $x_0$
strictly contains it.

\runin{Minimal and preferred explanations.} Let $t$ be a coverage-based prime-implicant
explanation, with the box $R \in \mathrm{Max}$. Then $t_R \subseteq t$, and $t_R$ is one too,
because it has the same box. A proper subset of $t_R$ lacks the only literal of $t_R$ on one side
of some feature, so its box strictly contains $R$ and is not a reason. Hence the explanations that
are minimal for inclusion (their Definition~8) are exactly the terms $t_R$ with
$R \in \mathrm{Max}$. Two explanations are equivalent when each subsumes the other (their
Definition~9), that is, when they have the same box, and a preferred explanation is a
representative of the minimal ones (their Definition~10). No two of the terms $t_R$ are
equivalent, so each of them is preferred, and there is no choice of representatives to make.

\runin{Two classes.} \citet{audemardEtAl2026} take as atoms the conditions of the form
``attribute $>$ value'' that occur in the model and, for a numerical attribute, the chain of
implications $T$ as the domain theory; a node sends a point to the left when its condition is
false, as in Definition~\ref{def:ens-ensemble}. Their Definition~1 calls $t$ a coverage-based
prime implicant explanation when $t$ is a term for $x_0$, it entails the class of $x_0$ modulo
$T$, and every such term that it entails modulo $T$ is equivalent to it modulo $T$. By the above,
this says that $I_t$ is a maximal reason for $x_0$. Their forest is positive on a strict
majority of the trees and their boosted trees on a positive sum, so that a tie goes to the
negative class: their positive class is the class of larger index here.

\runin{Prime implicants.} For a class $c$, call a consistent term an \emph{implicant of $c$ modulo
$T$} if all the models of $T$ that satisfy it have the class $c$, and call an implicant
\emph{prime} if every implicant of $c$ that it entails modulo $T$ is equivalent to it modulo $T$.
By the paragraph on terms and boxes, $t$ is an implicant of $c$ exactly when $\TE$ is $c$ on
$I_t$, and it is prime exactly when no box on which $\TE$ is $c$ strictly contains $I_t$. A box
that contains a reason for $x_0$ contains $x_0$. So the maximal reasons for
$x_0$ are the boxes of the prime implicants of $c^*$ modulo $T$ that $x_0$ satisfies. A consistent
term $t$ is a prime implicant of $c$ exactly when the clause $\neg t$ is a theory prime implicate
of ``the class is not $c$'' with respect to $T$, in the sense of
\citet[Definition~1]{marquis1995}: the two definitions are dual.
\end{proof}

\begin{remark}[Two cautions]\label{rem:app-dic-prime}
(i)~Prime does not mean that no literal can be removed. An \emph{abductive explanation under the
constraints} is a weak one no proper subset of which is weak
\citep[Definition~3]{cooperAmgoud2023}. Every minimal coverage-based explanation is one
\citep[Proposition~4, item~3]{cooperAmgoud2023}: here, every term $t_R$ with
$R \in \mathrm{Max}$, as the proof above shows. The converse can fail as soon as a feature has two
thresholds. In the forest $G_{k+1}$ that Section~\ref{sec:app-dic-families} builds, with $m = 2$ and $k = 1$ (not the $G_2$ of Figure~\ref{fig:dic-families}, where $k = 2$),
every feature has two thresholds, a point has the class $2$ exactly when its two cell indices sum
to at least $2$, and $x_0$ has the cell vector $(0,0)$. The term
$\{\neg p_{1,1}, \neg p_{2,1}\}$, which reads ``$x_1 \le \frac12$ and $x_2 \le \frac12$'', has the
box $I_0 = [0,0] \times [0,0]$, a reason for $x_0$. Without its first literal the box is
$[0,2] \times [0,0]$, and without its second literal it is $[0,0] \times [0,2]$: they contain the
cell vectors $(2,0)$ and $(0,2)$, of class $2$. So the term is an abductive explanation under the
constraints. Its box is not maximal, because $[0,1] \times [0,0]$ is a reason for $x_0$; the same
happens in \citet[Example~2]{audemardEtAl2026}. When every feature has at most one threshold, $T$
is empty, a consistent term entails exactly its subsets, and the two notions coincide.
(ii)~The encoding matters. Take instead the features of the ensemble that have a threshold as the
features, with their cells as values and no constraint. A partial assignment that $x_0$ satisfies
is then a set $S$ of features fixed to the cells of $x_0$, its coverage is the box $I_S$, and the
minimal coverage-based explanations are the abductive explanations of $x_0$, not its maximal
reasons \citep[Proposition~4, item~5]{cooperAmgoud2023}.
\end{remark}

\subsubsection{Two families of stumps}\label{sec:app-dic-families}

\begin{figure}[t]
\centering
\scalebox{1.2}{\begin{tikzpicture}[x=0.9cm,y=0.52cm,font=\drawingfont]
\foreach \q/\s in {2/0,3/5.4} {
\begin{scope}[xshift=\s cm]
\foreach \i in {0,...,\q} \foreach \j in {0,...,\q} {
  \pgfmathtruncatemacro{\sumij}{\i+\j}
  \ifnum\sumij<3
    \fill[blue!9] (\i,\j) rectangle ++(1,1); \node at (\i+0.5,\j+0.5) {1};
  \else
    \fill[orange!28] (\i,\j) rectangle ++(1,1); \node at (\i+0.5,\j+0.5) {2};
  \fi}
\draw[gray,thin] (0,0) grid[xstep=0.9cm,ystep=0.52cm] (\q+1,\q+1);
\draw[very thick,densely dashed] (0.19,0.20) rectangle (2.93,0.86);
\draw[very thick,densely dashed] (0.12,0.13) rectangle (0.86,2.88);
\draw[very thick] (0.05,0.06) rectangle (1.94,1.93);
\foreach \i in {0,...,\q} {\node[below] at (\i+0.5,0) {$\i$}; \node[left] at (0,\i+0.5) {$\i$};}
\node[below] at (\q+1.3,0) {$x_1$};
\node[left] at (0,\q+1.35) {$x_2$};
\node[right] at (\q+1.05,\q+0.5) {$G_\q$};
\end{scope}}
\end{tikzpicture}}
\caption{The forests $G_2$ and $G_3$ for two features and $k = 2$: the class of each cell vector, by
the levels of $x_1$ and $x_2$, and the three maximal reasons for $x_0 = (0, 0)$, that is,
$[0,2] \times [0,0]$ and $[0,0] \times [0,2]$, dashed, and $[0,1] \times [0,1]$. The dashed ones free
a feature in $G_2$; in $G_3$ no reason does.}
\label{fig:dic-families}
\end{figure}
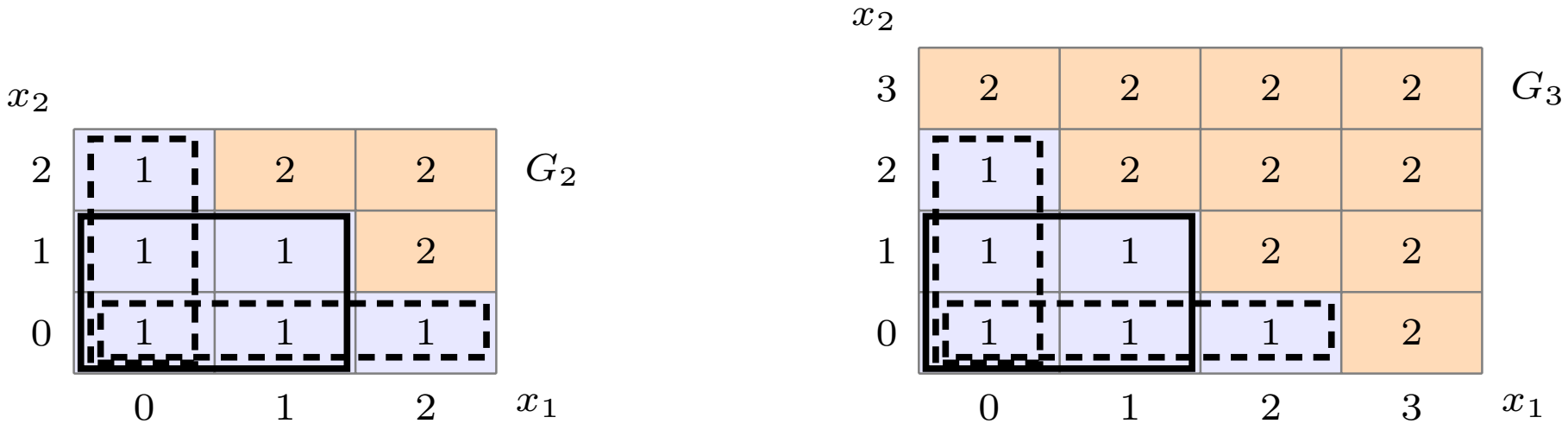

How far apart can these notions be in number? We build two forests that count. Let $m \ge 2$,
$k \ge 1$ and $q \in \{k, k+1\}$. The forest $G_q$ has two classes and $m$ features, each with the
$q$ thresholds $\frac12, \frac32, \dots, q - \frac12$, so that the index of the cell of a feature is a
level, from $0$ to $q$. For every feature $f$ and every $j = 1, \dots, q$ it has a \emph{stump}, a
tree with the single test $(f, j - \frac12)$, with the leaf $e_1$ on the left and $e_2$ on the
right. This stump votes for the class $2$ when the level of $f$ is at least $j$, so the stumps that
vote for the class $2$ at a point are as many as the sum of its levels. The other trees of $G_q$
have no test, and only move the majority: they are $|mq - 2k - 1|$, with the leaf $e_2$ if
$mq > 2k + 1$ and $e_1$ otherwise. Under the hard vote a point then has the class $2$ exactly when
its levels sum to at least $k + 1$.

Let $x_0 = (0, \dots, 0)$, with every level at $0$. Figure~\ref{fig:dic-families} shows the two forests for $m = k = 2$.

\begin{proposition}[Two families of stumps]\label{prop:dic-families}
Let $m \ge 2$ and $k \ge 1$. The forests $G_k$ and $G_{k+1}$ have fewer than $2m(k+1)$ trees, and
under the hard vote:
\begin{enumerate}[label=\textup{(\roman*)},leftmargin=*,nosep]
\item in both forests the maximal reasons for $x_0$ are the $\binom{k+m-1}{m-1}$ boxes
  $\prod_f [0, h_f]$ with $\sum_f h_f = k$;
\item in $G_{k+1}$, $x_0$ has one abductive explanation, the set of all the features, and every
  maximal reason is an interval-inflated explanation;
\item in $G_k$, $x_0$ has $m$ abductive explanations, the sets of $m - 1$ features, and $m$
  interval-inflated explanations, the boxes that free one feature and keep the others in their first
  cell; every other maximal reason constrains all the features.
\end{enumerate}
The same holds under the soft vote, and for the boosted trees with a copy of each tree in the
group of the class~$2$, with $p_\ell(2) - p_\ell(1)$ on its leaves \textup{(}Lemma~\ref{lem:app-ens-transfer}\textup{)}.
\end{proposition}

\begin{proof}
Read $G_q$ under the hard vote, and let $s(x) = \sum_f \mathrm{cell}_f(x)$. The thresholds of a
feature $f$ are $\theta_{f,j} = j - \frac12$ for $j = 1, \dots, q$. The stump of $(f, j)$ votes
for the class $2$ exactly at the points that go right at its test, that is, with
$\mathrm{cell}_f(x) \ge j$ (Lemma~\ref{lem:rea-cells}). So $\mathrm{cell}_f(x)$ of the $q$ stumps
of $f$ vote for the class $2$; of the $mq$ stumps, $s(x)$ vote for the class $2$ and $mq - s(x)$
for the class $1$. Let $d = mq - 2k - 1$. The trees without tests add $d$ votes for the class $2$
if $d > 0$, and $-d$ votes for the class $1$ otherwise. In both cases
\[
N_2(x) - N_1(x) = s(x) - \bigl(mq - s(x)\bigr) + d = 2\,s(x) - 2k - 1 .
\]
This number is odd, so no point is tied, and a point has the class $2$ exactly when
$s(x) \ge k + 1$. The trees are $mq + |d|$, that is, $2mq - 2k - 1$ if $d \ge 0$ and $2k + 1$
otherwise: fewer than $2m(k+1)$ in both cases.

Since $0 < \frac12$, the sample $x_0$ is in the cell $0$ of every feature, and it has the class
$1$. A box around $x_0$ is $B(h) = \prod_f [0, h_f]$ with $0 \le h_f \le q$. By (R0) the largest
value of $s$ on $B(h)$ is $\sum_f h_f$, so $B(h)$ is a reason for $x_0$ exactly when
$\sum_f h_f \le k$. The extensions of $B(h)$ by one cell raise one entry $h_f < q$ by one. If
$\sum_f h_f = k$, none of them is a reason, and $B(h)$ is maximal by
Definition~\ref{def:rea-maximal}. If $\sum_f h_f < k$, some $h_f$ is smaller than $q$, because
$mq \ge 2k > k$, and raising it gives a reason: $B(h)$ is not maximal. The vectors of $m$
non-negative integers with sum $k$ are $\binom{k+m-1}{m-1}$, and their entries are at most
$k \le q$. This is~(i).

The box $I_S$ is $B(h)$ with $h_f = 0$ for $f \in S$ and $h_f = q$ for $f \notin S$. So a set $S$ of
features is sufficient for $x_0$ exactly when $(m - |S|)\, q \le k$
(Lemma~\ref{lem:app-dic-boxes}(iii)), and the support of $B(h)$ is the set of the features $f$ with
$h_f < q$.

(ii)~Let $q = k + 1$. Then $(m - |S|)(k + 1) \le k$ only when $|S| = m$: the set of all the
features is the only sufficient set, hence the only abductive explanation. A maximal reason $B(h)$
has $h_f \le k < q$ for every $f$, so its support is that set, and it is an interval-inflated
explanation by Proposition~\ref{prop:dic-inflated}.

(iii)~Let $q = k$. Then $(m - |S|)\, k \le k$ exactly when $|S| \ge m - 1$; as $m \ge 2$ and
$k \ge 1$, the abductive explanations of $x_0$ are the $m$ sets of $m - 1$ features. Let $B(h)$ be
a maximal reason. If $h_g = k$ for some feature $g$, the other entries are $0$: the box frees $g$
and keeps the other features in their first cell, its support is an abductive explanation, and it
is an interval-inflated explanation by Proposition~\ref{prop:dic-inflated}. Otherwise its support
is the set of all the features, which is not an abductive explanation, and the box is not an
interval-inflated explanation. There are $m$ boxes of the first kind.

Every leaf is one-hot. So by Lemma~\ref{lem:app-ens-transfer} the same holds under the soft vote,
for the boosted trees of its item~(iii), which have one copy of each tree, in one group, and,
but for the number of trees, for those of its item~(ii), which have two.
\end{proof}

For $m = k = 10$, $x_0$ has $92{,}378$ maximal reasons in both forests, against ten abductive
explanations in $G_{10}$ and one in $G_{11}$.

In Example~\ref{ex:rea-running}, the only abductive explanation of $z_0$ is $\{1\}$, so that $R_1$ is an interval-inflated
explanation and $R_2$ is not. The two families are ours, to our knowledge;
\citet{izzaEtAl2025} note that a sample can have many inflated explanations, and
\citet{amadoriEtAl2026sum} give a forest with a maximal reason that is not one.
These statements compare notions, not methods.

\subsection{Why all the maximal reasons}\label{sec:rea-why}

\begin{proposition}[The maximal reasons determine the function]\label{prop:rea-semantic}
For a class $c$, let $\mathrm{Max}_c(\TE)$, the \emph{maximal reasons of $c$}, be the maximal reasons
for all the samples of class $c$, as sets of points.
\begin{enumerate}[label=\textup{(\roman*)},ref=\thetheorem(\roman*),leftmargin=*,nosep]
\item\label{prop:rea-finite} $\mathrm{Max}_c(\TE)$ is finite, and its union is the set of the points
  of class $c$. Its members are exactly the maximal products of non-empty real intervals, with ends
  of any kind, on which $\TE$ is always $c$; those that contain a sample are the maximal reasons for
  it.
\item\label{prop:rea-determine} Let $\TE'$ be the vote of another ensemble with the same features and
  classes, of any kind and with any thresholds. Then $\TE$ and $\TE'$ give the class $c$ to the same
  points if and only if $\mathrm{Max}_c(\TE) = \mathrm{Max}_c(\TE')$, and they are the same function
  if and only if this holds for every class.
\end{enumerate}
\end{proposition}

\begin{proof}
(i) The boxes are finitely many, so $\mathrm{Max}_c(\TE)$ is finite. Let $R$ be a maximal reason for a
sample $z$ of class $c$, and let $x_0 \in R$. Then $x_0$ has the class $c$, and $R$ and its
extensions contain both samples. So $R$ is a reason for $x_0$ and none of its extensions by one cell
is: $R$ is a maximal reason for $x_0$. Hence the maximal reasons for a sample of class $c$ are the
members of $\mathrm{Max}_c(\TE)$ that contain it. Every point of a member has the class $c$, and
every point $x_0$ of class $c$ lies in a member, because its reason $I_0$ lies in a maximal one: the
union is the set of the points of class $c$.

Let $\mathcal{B}$ be the family of the products of non-empty intervals of the real line on which
$\TE$ is constantly $c$. It contains the members of $\mathrm{Max}_c(\TE)$. Let $B \in \mathcal{B}$ and
$x_0 \in B$. By Lemma~\ref{lem:app-rea-hull}, $\reahull(B)$ is a reason for $x_0$ and
$B \subseteq \reapts{\reahull(B)}$; this reason lies in a maximal one, $R$, and
$B \subseteq \reapts{R}$. So a maximal member of $\mathcal{B}$ is in $\mathrm{Max}_c(\TE)$.
Conversely, let $R$ be a maximal reason for a sample $x_0$ of class $c$, and let $B \in \mathcal{B}$
contain $\reapts{R}$. Then $R = \reahull(\reapts{R}) \sqsubseteq \reahull(B)$, which is a reason for
$x_0$, so $\reahull(B) = R$ by Proposition~\ref{prop:rea-inclusion}, and $B \subseteq \reapts{R}$: the
set $\reapts{R}$ is maximal in $\mathcal{B}$.

(ii) The family $\mathcal{B}$ is defined from the set of the points of class $c$ alone. So if $\TE$
and $\TE'$ give the class $c$ to the same points, the family is the same for both, and so are its
maximal members: by (i), $\mathrm{Max}_c(\TE) = \mathrm{Max}_c(\TE')$. Conversely, let these two sets
be equal. By (i), the union of each is the set of the points to which its ensemble gives the class
$c$, so these points are the same. Two votes are the same function when they give every class to the
same points.
\end{proof}

\begin{remark}[The form of the tests]\label{rem:app-rea-tests}
The family $\mathcal{B}$ of the proof does not depend on how the tests are written. The form
$(\alpha, \beta]$ of the sides of a maximal reason does. If every test of an ensemble is
$x_f < \theta$, the map $x \mapsto -x$ turns it into an ensemble of
Definition~\ref{def:ens-ensemble}, with the two children of every node exchanged; so its cells are
the intervals $[\theta_{f,k}, \theta_{f,k+1})$, and the maximal products on which its vote is
constant have sides of the form $[\alpha, \beta)$. An ensemble with tests of both forms is not
covered by Definition~\ref{def:rea-cells}. Its vote is constant on the products of the pieces into
which the thresholds cut every line, the thresholds themselves being pieces, and
Lemma~\ref{lem:app-rea-hull} holds for this partition with the same proof.
\end{remark}

By Proposition~\ref{prop:rea-semantic} the maximal reasons say all that an ensemble does: the samples
are infinitely many, but finitely many maximal reasons give the class of each. So two ensembles,
whatever their trees and their thresholds, behave in the same way on a class exactly when they give
it the same maximal reasons. For Boolean functions and
their prime implicants the counterpart is classical; for tree ensembles the statement is new to our
knowledge.

\begin{proposition}[Measures]\label{prop:rea-monotone}
Let $\rho$ give every box a real number, to be maximised, and assume that widening never makes it
worse: $I \sqsubseteq J$ implies $\rho(I) \le \rho(J)$. Then the largest value of $\rho$ over the
reasons for $x_0$ is attained at a maximal reason for $x_0$.
\end{proposition}

\begin{proof}
The reasons for $x_0$ are finitely many, and $I_0$ is one, so $\rho$ has a largest value over
them, attained at some reason $I$. This reason lies in a maximal one, $J$, and
$\rho(J) \ge \rho(I)$: the largest value is attained at $J$. The argument uses only that ``not
worse than'' is transitive. So it holds for a measure to be minimised, with the inequalities
reversed, and for a measure that gives the boxes a preorder in place of a number: if no maximal
reason is strictly better than the maximal reason $J$, no reason is, because a reason strictly
better than $J$ would lie in a maximal one that is not worse than it, hence strictly better
than $J$.
\end{proof}

Section~\ref{sec:related} cites many
such measures, among them the number of constrained features and the volume of the box. Two such measures can
disagree: for $z_0$, $R_1$
constrains fewer features, and $R_2$ lets the first one range further. Each has an optimum in
$\mathrm{Max}$: this is why we enumerate it. Enumeration is the more general problem: with one measure
fixed, a search can leave out, as in branch and bound, every box whose value does not exceed that of
a reason already found, because no reason inside it does better.
\providecommand{\PTIME}{\textsf{P}}
\providecommand{\MaxTwoSat}{\textsc{Max-2-Sat}}
\providecommand{\ExactMaxTwoSat}{\textsc{Exact-Max-2-Sat}}
\providecommand{\SatUnsat}{\textsc{Sat-Unsat}}
\providecommand{\Widen}{\textsc{Widen}}
\providecommand{\cxproblem}[1]{\par\refstepcounter{problem}\noindent{\bfseries Problem~\theproblem}\ (#1){\bfseries .}\hspace{.5em}\ignorespaces}
\providecommand{\far}{\mathrm{far}}
\providecommand{\Enum}{\textsc{Enum}}
\providecommand{\SeedL}{\textsc{Seed}}
\providecommand{\NonReasonL}{\textsc{NonReason}}
\providecommand{\enspan}[1]{\langle #1 \rangle}
\providecommand{\fal}{\mathrm{fal}}
\providecommand{\hi}{\mathrm{hi}}

\section{Complexity}\label{sec:complexity}

In the sense of Section~\ref{sec:reasons}, a reason explains the decision on $x_0$. How hard is it
to check one, to tell that it is a weakest one, to produce one, or all of them?
Table~\ref{tab:cx-classes} has the answers, with the classes involved. One reason comes
first: its bounds are those known for abductive explanations of tree ensembles, carried to boxes,
and one of ours.

\begin{table}[t]
\caption{The complexity classes of this paper, and the questions placed in them. A question is hard for a
class if all those of the class reduce to it in polynomial time, and complete if it is also in the class.}
\label{tab:cx-classes}
\centering\footnotesize\setlength{\tabcolsep}{5pt}
\providecommand{\cxrow}[4]{\raggedright #1&\raggedright #2&\raggedright #3&\raggedright #4\tabularnewline\addlinespace[2pt]}
\begin{tabular}{@{}p{1.05cm}p{4.35cm}p{3.85cm}p{2.75cm}@{}}
\toprule
Class & Definition & Question about a sample & Bound \\
\midrule
\cxrow{\PTIME}{Decided in polynomial time}{Is a box a reason, if every tree tests at most one
  feature?}{in the class, Proposition~\ref{prop:cx-stumps}}
\cxrow{\NP}{A yes has a witness of polynomial size, checked in polynomial time}{Is there a maximal reason
  outside a list of some of them?}{complete, Theorem~\ref{thm:en-another}}
\cxrow{\coNP}{A no has such a witness}{Is a box a reason?}{complete, Theorem~\ref{thm:cx-verify}}
\cxrow{}{}{Is a list the set of all the maximal reasons?}{complete, Theorem~\ref{thm:en-complete}}
\cxrow{$\DP$}{A yes is a yes to a question of \NP{} and to one of \coNP}{Is a box a maximal
  reason?}{complete, Theorem~\ref{thm:cx-recognise}}
\cxrow{$\SigmaTwo$, $\PiTwo$}{As \NP{} and \coNP, with a check that can ask an oracle for \NP}{The same, for any
  classifier and constraints}{$\PiTwo$-complete, \citet{cooperAmgoud2023}}
\cxrow{$\FPNP$}{Functions computed in polynomial time with an oracle for \NP}{Find a maximal
  reason}{in the class, Theorem~\ref{thm:cx-find}}
\cxrow{$\sharpP$}{Functions that count the witnesses of a question of \NP}{How many maximal reasons are
  there?}{hard, Proposition~\ref{prop:en-count}}
\cxrow{\textsf{IncP}}{Incremental polynomial time: the $i$-th output in a time polynomial in $i$ and in the
  size of the input}{List all the maximal reasons, with an oracle for \NP}{in the class, Theorem~\ref{thm:en-incp}}
\bottomrule
\end{tabular}
\end{table}

\subsection{One reason}\label{sec:cx-one}

\begin{problem}[Verifying a reason]\label{prob:cx-verify}
Is a given box $I$, with $x_0 \in I$, a reason for $x_0$?
\cxproblem{Recognising a maximal reason}\label{prob:cx-recognise}
Is a given box $I$ a maximal reason for $x_0$?
\cxproblem{Finding a maximal reason}\label{prob:cx-find}
Output a maximal reason for $x_0$.
\end{problem}

Every instance contains the ensemble and $x_0$. Problems~\ref{prob:cx-verify}
and~\ref{prob:cx-recognise} are decision problems. Problem~\ref{prob:cx-find} asks for an object,
which exists since $I_0$ is a reason (Proposition~\ref{prop:rea-down}); a class of functions
measures it. Numbers are rationals in binary, a box is $2m$ indices, and votes are computed
exactly. Hardness is under polynomial-time many-one reductions.

\subsubsection{Preliminaries}\label{sec:app-cx-prelim}\label{app:cx-prelim}

\runin{The rule of ties.} By the definition of the vote, for every point $x$ and every class $c$,
\begin{equation}\label{eq:app-cx-win}
\TE(x) = c \iff s_c(x) > s_{c'}(x) \text{ for all } c' < c
\text{ and } s_c(x) \ge s_{c'}(x) \text{ for all } c' > c .
\end{equation}
On the hard instances of
this section no point is tied, so the lower bounds do not depend on the rule of ties; the upper
bounds use it only through~\eqref{eq:app-cx-win}.

\runin{One class in each leaf.} All the reductions below build trees in which every leaf is
labelled with one class: a forest with one-hot leaves, in which $N_c(x)$ is the number of the
trees that take the point $x$ to a leaf labelled~$c$ (Section~\ref{sec:ens-model}).
Lemma~\ref{lem:app-ens-transfer} turns such a forest into an ensemble
of each kind, made of copies of its trees, with the same thresholds, reasons, maximal reasons and tied
points. This is why a lower
bound proved for the hard vote holds for the three kinds.

\begin{lemma}[The vote is computed in polynomial time]\label{lem:app-cx-eval}\label{lem:cx-eval}
Given an ensemble and a point $x \in \mathbb{Q}^m$, the leaves $\ell_i(x)$, the scores $s_c(x)$
and the class $\TE(x)$ are computed in time polynomial in the size of the ensemble and of $x$.
\end{lemma}

\begin{proof}
The leaf $\ell_i(x)$ is found by following the path of $x$ in $T_i$, with one comparison of two
rationals at each node. In a forest under the hard vote the vector $\hat p_\ell$ of a leaf is
first read off its distribution, by comparing the entries. Each score $s_c(x)$ is then a sum of
$n$ rationals of the instance. Written over the product of their denominators, it is a fraction
whose denominator has at most as many bits as the $n$ denominators together, and whose numerator
is a sum of $n$ products of integers of the instance: both have polynomially many bits. The scores are computed and compared exactly,
and $\TE(x)$ is the smallest index at which the score is largest.
\end{proof}

\runin{Witnesses.} A point is a vector of real numbers, and a witness must be a finite object. We let a
cell vector stand for the points that have it, and we choose a rational point for each. For a
feature $f$ and an index $a$ with $0 \le a \le m_f$ let
\[
\xi_{f,a} = \theta_{f,a+1} \ \text{ if } a < m_f, \qquad
\xi_{f,m_f} = \theta_{f,m_f} + 1 \ \text{ if } m_f \ge 1, \qquad
\xi_{f,0} = 0 \ \text{ if } m_f = 0 .
\]
Then $\xi_{f,a} \in C_{f,a}$: the cell $(\theta_{f,a}, \theta_{f,a+1}]$ contains its right end when
$a < m_f$, the last cell contains $\theta_{f,m_f} + 1$, and when $f$ has no threshold its only
cell is the whole line. For a vector $\bar a = (a_1, \dots, a_m)$ of indices with
$0 \le a_f \le m_f$, the point $\xi^{\bar a} = (\xi_{1,a_1}, \dots, \xi_{m,a_m})$ has
$\mathrm{cell}_f(\xi^{\bar a}) = a_f$ for every feature $f$.

\begin{lemma}[Witnesses]\label{lem:app-cx-cert}\label{lem:cx-cert}
Let $I$ be a box with $I(f) = [\,l_f, h_f\,]$, and let $c$ be a class. Some point $x \in I$ has
$\TE(x) \neq c$ if and only if there is a vector $\bar a$ of indices with $l_f \le a_f \le h_f$ for
every feature $f$ and $\TE(\xi^{\bar a}) \neq c$. In particular, for a sample $x_0 \in I$ and
$c = c^*$, such a vector exists if and only if $I$ is not a reason for $x_0$.
\end{lemma}

\begin{proof}
Let $x \in I$ with $\TE(x) \neq c$, and let $a_f = \mathrm{cell}_f(x)$. Then $l_f \le a_f \le h_f$
because $x \in I$, and $\xi^{\bar a}$ has the cell vector of $x$, so
$\TE(\xi^{\bar a}) = \TE(x) \neq c$ by Lemma~\ref{lem:rea-cells}. Conversely $\xi^{\bar a}$ is a
point of $I$, because $\mathrm{cell}_f(\xi^{\bar a}) = a_f \in I(f)$ for every $f$. The last
claim is the definition of a reason.
\end{proof}

\runin{An instance with a negative answer.} The reductions need one fixed instance whose answer is no. Let $T_{\mathrm{no}}$ be the tree whose
root has the test $(1, 0.5)$, whose left leaf is labelled with the class~1 and whose right leaf
with the class~2; it is a stump over one feature. Let $x_{\mathrm{no}} = (0)$, and let
$I_{\mathrm{no}}$ be the box with $I_{\mathrm{no}}(1) = [0, 1]$, the free box of this tree. Under
the hard vote $x_{\mathrm{no}}$ has the class~1 and the point $(1) \in I_{\mathrm{no}}$ has the
class~2. So $I_{\mathrm{no}}$ is not a reason for $x_{\mathrm{no}}$, and in particular not a
maximal one. No point is tied, and both leaves are reached.

\subsubsection{Verifying a reason}\label{sec:app-cx-verify}\label{app:cx-verify}

\begin{theorem}[Verifying a reason]\label{thm:cx-verify}
For the three kinds of ensemble, with any number of classes, Problem~\ref{prob:cx-verify} is
\coNP-complete. It is \coNP-hard already with two classes whose scores are never equal, at most
one threshold per feature, at most two internal nodes per tree, and the box $I_{\mathrm{lib}}$.
\end{theorem}

The theorem is known, up to the uniform treatment of votes and classes
(Remark~\ref{rem:app-cx-kr}); two of our papers announced such bounds without proof
\citep{amadoriEtAl2026drifts,amadoriEtAl2026sum}. The hardness is by a reduction from the following
problem.

\begin{problem}[\MaxTwoSat]\label{prob:app-cx-max2sat}\label{prob:cx-max2sat}
Given a list $A = (\gamma_1, \dots, \gamma_r)$ of clauses, each the disjunction of two literals
over the propositional variables $u_1, \dots, u_s$, and an integer $\beta$ with
$1 \le \beta \le r$, decide whether some assignment satisfies at least $\beta$ clauses of the
list.
\end{problem}

\MaxTwoSat{} is \NP-complete \citep{gareyEtAl1974}. In our form the two literals of a clause need
not be over different variables, so a clause with one literal $\lambda$ is written
$(\lambda \vee \lambda)$, and a clause may occur several times in the list; this only adds
instances. The reduction turns a list and a bound into a forest. We state what the forest does as
a lemma, because Theorem~\ref{thm:cx-depth} uses it again.

\begin{lemma}[The forest of a list of clauses]\label{lem:app-cx-forest}
Let $(A, \beta)$ be an instance of \MaxTwoSat{} with $r$ clauses over $s$ variables. There is a
sequence $F(A, \beta)$ of at most $2r - 1$ trees over $s$ features, computed in polynomial time,
in which every leaf is labelled with a class of $Y = \{1, 2\}$, such that:
\begin{enumerate}[label=\textup{(\roman*)},leftmargin=*]
\item\label{it:app-cx-forest-shape} every test is of the form $(j, 0.5)$, so that every feature
  has at most one threshold; every tree has at most two internal nodes; every leaf is reached by
  some point;
\item\label{it:app-cx-forest-vote} for a point $x$ let $\alpha_x$ be the assignment that makes
  $u_j$ true if and only if $x_j > 0.5$, and let $\mathrm{sat}_A(x)$ be the number of the clauses
  of $A$ that $\alpha_x$ satisfies. Then, with $N_c(x)$ the number of the trees that take $x$ to a
  leaf labelled~$c$,
  \begin{equation}\label{eq:app-cx-max2sat-vote}
  N_1(x) + N_2(x) \ \text{ is odd}, \qquad\text{and}\qquad N_2(x) > N_1(x) \iff \mathrm{sat}_A(x) \ge \beta .
  \end{equation}
\end{enumerate}
So under the hard vote no point is tied, and a point $x$ has the class~2 if and only if
$\alpha_x$ satisfies at least $\beta$ clauses of $A$.
\end{lemma}

\begin{figure}[t]
  \centering
  \includegraphics[width=\textwidth,alt={Four small decision trees, one for each clause over two variables: a leaf of class 2 where the clause is satisfied, a leaf of class 1 where it is falsified.}]{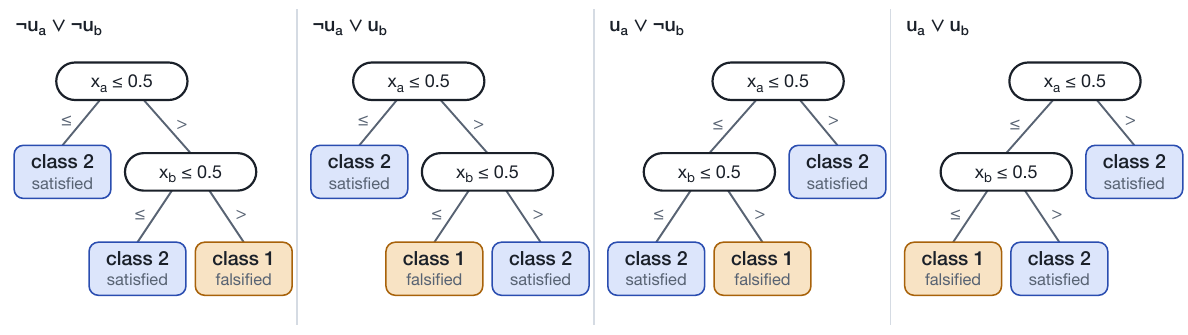}
  \caption{The trees of the four clauses over two different variables $u_a$ and $u_b$ in the
  forest of Lemma~\ref{lem:app-cx-forest}. At a test $x_f \le 0.5$ a point goes left if the
  variable is false and right if it is true. Each tree takes a point to a leaf of the class~2
  exactly when its assignment satisfies the clause.}
  \label{fig:cx-1}\label{fig:app-cx-1}
\end{figure}

\begin{proof}
\runin{Points and assignments.} The feature $j$ stands for the variable $u_j$. Every assignment
is $\alpha_x$ for some point $x$: take $x_j = 1$ on the true variables and $x_j = 0$ on the
others. At a node with the test $(j, 0.5)$, the \emph{true side} of the literal $u_j$ is the
right child and its \emph{false side} is the left child; for the literal $\neg u_j$ the true side
is the left child and the false side is the right child. A point $x$ that arrives at the node
goes to the true side of the literal if and only if $\alpha_x$ makes the literal true.

\runin{The tree of a clause.} Let $\gamma_i = \lambda \vee \lambda'$, with $\lambda$ a literal
over $u_a$ and $\lambda'$ a literal over $u_b$. The tree $T_i$ is defined by cases.
\begin{enumerate}[label=(\alph*),leftmargin=*]
\item\label{it:app-cx-gadget-two} If $a \neq b$, the root has the test $(a, 0.5)$. Its child on
  the true side of $\lambda$ is a leaf labelled~2. Its child on the false side of $\lambda$ is a
  node with the test $(b, 0.5)$, whose child on the true side of $\lambda'$ is a leaf labelled~2
  and whose child on the false side of $\lambda'$ is a leaf labelled~1.
\item\label{it:app-cx-gadget-one} If $\lambda = \lambda'$, the root has the test $(a, 0.5)$; its
  child on the true side of $\lambda$ is a leaf labelled~2, and its child on the false side is a
  leaf labelled~1.
\item\label{it:app-cx-gadget-zero} If $a = b$ and $\lambda \neq \lambda'$, so that one literal is
  $u_a$ and the other is $\neg u_a$, the tree has no test, and its only leaf is labelled~2.
\end{enumerate}
Figure~\ref{fig:cx-1} shows the four trees of case~\ref{it:app-cx-gadget-two}. In the three
cases, for every point $x$,
\begin{equation}\label{eq:app-cx-clause}
T_i \text{ takes } x \text{ to a leaf labelled } 2 \quad\Longleftrightarrow\quad \alpha_x \text{ satisfies } \gamma_i .
\end{equation}
In case~\ref{it:app-cx-gadget-two} the point reaches the first leaf if $\alpha_x$ makes
$\lambda$ true; otherwise it reaches the second node, and from there the leaf labelled~2 if
$\alpha_x$ makes $\lambda'$ true and the leaf labelled~1 if it makes $\lambda'$ false. In
case~\ref{it:app-cx-gadget-one} the clause is equivalent to $\lambda$. In
case~\ref{it:app-cx-gadget-zero} every assignment satisfies the clause. Every leaf of $T_i$ is
reached by some point; in case~\ref{it:app-cx-gadget-two} this holds because $\lambda$ and
$\lambda'$ are over different variables, so that each of the three combinations of truth values
that lead to a leaf is given by some assignment.

\runin{The padding.} Let
\[
h = 2\beta - r - 1 \ \text{ if } 2\beta > r, \qquad\qquad h = r - 2\beta + 1 \ \text{ if } 2\beta \le r .
\]
In both cases $h \ge 0$. We add $h$ trees $T_{r+1}, \dots, T_{r+h}$ without tests: their only leaf
is labelled~1 if $2\beta > r$, and~2 if $2\beta \le r$. The sequence $F(A, \beta)$ is
$(T_1, \dots, T_{r+h})$. Since $1 \le \beta \le r$, in both cases $h \le r - 1$: there are at
most $2r - 1$ trees, each with at most two internal nodes, and~\ref{it:app-cx-forest-shape}
holds.

\runin{The count.} By~\eqref{eq:app-cx-clause}, among the trees of the clauses
$\mathrm{sat}_A(x)$ take $x$ to a leaf labelled~2 and $r - \mathrm{sat}_A(x)$ to a leaf
labelled~1. If $2\beta > r$, then $N_2(x) = \mathrm{sat}_A(x)$ and
$N_1(x) = r - \mathrm{sat}_A(x) + h = 2\beta - 1 - \mathrm{sat}_A(x)$: the sum is $2\beta - 1$,
and $N_2(x) > N_1(x)$ if and only if $2\,\mathrm{sat}_A(x) > 2\beta - 1$, that is,
$\mathrm{sat}_A(x) \ge \beta$. If $2\beta \le r$, then
$N_2(x) = \mathrm{sat}_A(x) + r - 2\beta + 1$ and $N_1(x) = r - \mathrm{sat}_A(x)$: the sum is
$2r - 2\beta + 1$, and again $N_2(x) > N_1(x)$ if and only if
$2\,\mathrm{sat}_A(x) > 2\beta - 1$. The sum is odd in both cases, so $N_1(x) \neq N_2(x)$. This
is~\ref{it:app-cx-forest-vote}, and the last claim follows from~\eqref{eq:app-cx-win}.
\end{proof}

\begin{proof}[Proof of Theorem~\ref{thm:cx-verify}]
\runin{Membership.} Let an ensemble, a sample $x_0$ and a box $I$ with $x_0 \in I$ be given, and
let $c^* = \TE(x_0)$. By Lemma~\ref{lem:app-cx-cert}, $I$ is not a reason for $x_0$ if and only
if some vector $\bar a$ of indices with $l_f \le a_f \le h_f$ for every $f$ has
$\TE(\xi^{\bar a}) \neq c^*$. The vector has $m$ indices, none larger than the number of the
tests; the point $\xi^{\bar a}$ is rational and is written from the thresholds in polynomial
time; and by Lemma~\ref{lem:app-cx-eval} the classes $\TE(\xi^{\bar a})$ and $\TE(x_0)$ are
computed in polynomial time. So the complement of Problem~\ref{prob:cx-verify} is in \NP. The
argument is the same for the three kinds of ensemble and for any number of classes: the kind
enters only in the computation of the vote, which is exact and applies the rule of ties.

\runin{Hardness for the hard vote.} We reduce \MaxTwoSat{} to the complement of
Problem~\ref{prob:cx-verify}. Let $(A, \beta)$ be an instance, let $RF_{\mathrm{hard}}$ be the hard vote of the
forest $F(A, \beta)$ of Lemma~\ref{lem:app-cx-forest}, and let $x_0 = (0, \dots, 0)$, the sample
of the assignment that makes every variable false. Compute $RF_{\mathrm{hard}}(x_0)$.
\begin{itemize}[leftmargin=*]
\item If $RF_{\mathrm{hard}}(x_0) = 2$, the all-false assignment satisfies at least $\beta$ clauses, and the
  answer to $(A, \beta)$ is yes. The reduction outputs the forest of the single tree
  $T_{\mathrm{no}}$ with $x_{\mathrm{no}}$ and $I_{\mathrm{no}}$, in which the box is not a reason
  for the sample.
\item If $RF_{\mathrm{hard}}(x_0) = 1$, the reduction outputs the forest $F(A, \beta)$, the sample $x_0$ and the
  box $I_{\mathrm{lib}}$. Here $c^* = 1$ and every point is in $I_{\mathrm{lib}}$, so
  $I_{\mathrm{lib}}$ is a reason for $x_0$ if and only if every point has the class~1; by
  Lemma~\ref{lem:app-cx-forest}, if and only if $\mathrm{sat}_A(x) < \beta$ for every point $x$;
  and, since every assignment is $\alpha_x$ for some point $x$, if and only if no assignment
  satisfies at least $\beta$ clauses.
\end{itemize}
In both cases the box of the output is \emph{not} a reason for the sample of the output if and
only if the answer to $(A, \beta)$ is yes. The reduction runs in polynomial time. Its outputs
have two classes, at most one threshold on each feature, at most two internal nodes in each
tree, no tied point, and the box that frees every feature.

\runin{The soft vote and boosted trees.} Every leaf of the output is labelled with one class. By
Lemma~\ref{lem:app-ens-transfer} the output read under the soft vote, and the output with the
forest replaced by the boosted trees of item~(ii) or item~(iii) of that lemma, are instances with
the same answer and the same restrictions. So \MaxTwoSat{} reduces to the complement of Problem~\ref{prob:cx-verify} for
each of the three kinds.
\end{proof}

\begin{remark}[The bound in print]\label{rem:app-cx-kr}
With at most one threshold per feature a box that contains $x_0$ is a set of features
(Proposition~\ref{prop:dic-axp}), and Problem~\ref{prob:cx-verify} asks whether the term that
gives these features the values of $x_0$ is an implicant of the class of $x_0$. For random
forests over Boolean features, with the majority vote, \citet{audemardEtAl2022aaai} prove that
this test is \coNP-complete (Proposition~3 in the version arXiv:2108.05276 of that paper). Their
lower bound is from the validity of the formulas in disjunctive normal form: the term is empty,
and every term of the formula has a tree, as deep as the term is long. \citet{audemardEtAl2026}
state the bound for the test modulo the theory of the thresholds, for random forests and boosted
trees with two classes.

The bound with two internal nodes per tree is in \citet{ordyniakEtAl2024}. Their Lemma~18
(Lemma~30 of the full version, arXiv:2407.15780) says that it is \NP-hard to decide whether a
majority vote of models over binary features gives some example a class other than that of the all-zero
example, as soon as three models of bounded size are available. Their Theorem~24 applies it to
decision trees, and the proof in the full version (Theorem~36 there) gives the three trees, with
no, one and two inner nodes. The reduction is from Multicoloured Clique. For a graph with $n$
vertices and $e$ edges, properly coloured with $k \le n$ colours, their ensemble has, for every
pair $\{v, w\}$ of non-adjacent vertices, a tree that is positive exactly when the feature of
$v$ or the feature of $w$ is $0$; for every vertex $v$, a tree that is positive exactly when the
feature of $v$ is $1$; and $\binom{n}{2} - e - n + 2k - 1$ trees that are constantly negative.
Read the positive class as the class~2 and the value $0$ of a feature as the cell below $0.5$.
Then this ensemble is, tree for tree, the forest $F(A, \beta)$ for the list $A$ with the clause
$(\neg u_v \vee \neg u_w)$ for every non-adjacent pair and the clause $(u_v \vee u_v)$ for every
vertex, and for $\beta = \binom{n}{2} - e + k$. The trees are those of
cases~\ref{it:app-cx-gadget-two} and~\ref{it:app-cx-gadget-one} of the proof of Lemma~\ref{lem:app-cx-forest}. As
$r = n + \binom{n}{2} - e$, we have $2\beta - r = \binom{n}{2} - e - n + 2k$. This number is
positive: two vertices of one colour are not adjacent, and $\binom{t}{2} - t + 2 \ge 1$ for the
number $t$ of the vertices of each colour. So the padding is that of the case $2\beta > r$, that
is, $\binom{n}{2} - e - n + 2k - 1$ trees of the class~1, and \MaxTwoSat{} is a more general
source problem for the same forests, not another technique.
\end{remark}

\begin{remark}[More than two classes, and trees without tests]\label{rem:app-cx-classes}
The lower bounds of this section are stated with two classes. They hold for every larger set of
classes, because classes that label no leaf can be added. Under the hard vote, under the soft vote and in the boosted trees of
item~(ii) of Lemma~\ref{lem:app-ens-transfer} such a class has the score $0$ at every point, while the scores
of the two classes in use sum to the number of the trees, which is odd in our forests: the
larger of the two is positive, the two are different, and the winner is the same as with two
classes, wherever the two classes stand in the order of~$Y$. The trees without tests that the
reductions add can be avoided as well: each can be replaced by a tree whose root has the test
$(1, 0.5)$ and whose two leaves carry the label of the leaf that is replaced. The classes of the
points do not change, and no feature gets a second threshold.
\end{remark}

\subsubsection{Recognising a maximal reason}\label{sec:app-cx-recognise}\label{app:cx-recognise}

\begin{theorem}[Recognising a maximal reason]\label{thm:cx-recognise}\label{thm:cx-depth}
For the three kinds of ensemble, with any number of classes, Problem~\ref{prob:cx-recognise} is
$\DP$-complete. It is $\DP$-hard already with two classes whose scores are never equal, at most
one threshold per feature, at most two internal nodes per tree, and a box in which at most one
feature is not free.
\end{theorem}

With one threshold per feature the first claim is known (Remark~\ref{rem:app-cx-ims}).
For arbitrary classifiers and constraints, recognising a coverage-based prime-implicant
explanation, which a maximal reason is (Proposition~\ref{prop:dic-cpi}), is $\PiTwo$-complete
\citep[Theorem~1]{cooperAmgoud2023}; we note the exact class for the theory of the thresholds.
The hardness with two internal nodes is ours, to our knowledge.
Two is the least such number, unless $\PTIME = \NP$: a tree with one internal node tests one feature, and
Proposition~\ref{prop:cx-stumps} applies.

\begin{proof}[Proof of Theorem~\ref{thm:cx-recognise}: membership]
An instance consists of an ensemble, a sample $x_0$ and a box $I$. Consider
two sets of instances. The set $L_2$ contains the instances in which $x_0 \in I$ and $I$ is a
reason for $x_0$. The set $L_1$ contains the instances in which every extension of $I$ by one
cell contains a point $x$ with $\TE(x) \neq \TE(x_0)$. $L_2$ is in \coNP: whether $x_0 \in I$ is
checked in polynomial time, and on the instances with $x_0 \in I$ the question is
Problem~\ref{prob:cx-verify}, which is in \coNP{} by Theorem~\ref{thm:cx-verify}. $L_1$ is in
\NP: by Lemma~\ref{lem:app-cx-cert} with $c = \TE(x_0)$, a witness consists of one vector of
indices for each of the at most $2m$ extensions of $I$ by one cell, with the indices in the
intervals of that extension, and the verifier checks with Lemma~\ref{lem:app-cx-eval} that the
point $\xi^{\bar a}$ of each vector has a class other than $\TE(x_0)$.

We show that $I$ is a maximal reason for $x_0$ if and only if the instance is in
$L_1 \cap L_2$. Let $I$ be a reason for $x_0$, so that the instance is in $L_2$. An extension
$J$ of $I$ by one cell contains $x_0$, so $J$ is not a reason for $x_0$ if and only if it
contains a point whose class is not $\TE(x_0)$. By Definition~\ref{def:rea-maximal}, then, $I$
is maximal if and only if the instance is in $L_1$. Since a maximal reason is a reason, the
instances with a positive answer are exactly those of $L_1 \cap L_2$, and
Problem~\ref{prob:cx-recognise} is in $\DP$, the class of the intersections of a set in \NP{}
with a set in \coNP{} \citep{papadimitriouYannakakis1984}. As for Theorem~\ref{thm:cx-verify}, the kind of the
ensemble enters only in the computation of the vote, and the number of the classes plays no
part.

The hardness is proved in Section~\ref{sec:app-cx-depth}.
\end{proof}

\begin{remark}[The lower bound in print]\label{rem:app-cx-ims}
With one threshold per feature a box is a set of features and a maximal reason is an abductive
explanation (Proposition~\ref{prop:dic-axp}); on such instances the first claim of
Theorem~\ref{thm:cx-recognise} is Theorem~1 of \citet{izzaMarquesSilva2021}, who state it for
random forests; \citet{izzaEtAl2026} state it for weighted votes and for boosted trees. The
proof of 2021 starts from the recognition of a prime implicant of a formula in disjunctive
normal form. It gives every term a tree that reaches the positive class exactly on the
assignments that satisfy the term, by a chain of tests, one for each literal, and it adds trees with
a single leaf of the positive class, one fewer than the terms. So the trees are as deep as the terms
are long, and a single one that reaches the positive class decides the vote.
\end{remark}

\subsubsection{Recognising is hard with two internal nodes}\label{sec:app-cx-depth}

With two internal nodes per tree we need a source problem that counts, for the reason given in Remark~\ref{rem:app-cx-disjunction}.

\begin{problem}[\ExactMaxTwoSat]\label{prob:app-cx-exact}
Given a list $A = (\gamma_1, \dots, \gamma_r)$, $r \ge 0$, of clauses, each the disjunction of
two literals over the variables $u_1, \dots, u_s$, and an integer $K$, decide whether
$\mu(A) = K$, where $\mu(A)$ is the largest number of clauses of $A$ that one assignment
satisfies.
\end{problem}

As in Problem~\ref{prob:app-cx-max2sat}, the two literals of a clause need not be over different
variables, and a clause may occur several times. The textbook of
\citet[p.~415]{papadimitriou1994} says without a proof that the exact versions of the \NP-complete
optimisation problems are $\DP$-complete, and names maximum satisfiability among them. We know of no printed proof for clauses of two literals, and we give one. As such
proofs do, it combines two formulas; it does so through the gadget by which
\citet{gareyEtAl1974} prove \MaxTwoSat{} hard.

\begin{lemma}[The gadget]\label{lem:app-cx-gadget}
Let $a$, $b$, $c$ be literals and $d$ a variable that does not occur in them. Let
$G(a, b, c; d)$ be the list of the ten clauses (here and below, $(\lambda)$ stands for $(\lambda \vee \lambda)$)
\[
(a),\ (b),\ (c),\ (d),\ (\neg a \vee \neg b),\ (\neg a \vee \neg c),\ (\neg b \vee \neg c),\
(a \vee \neg d),\ (b \vee \neg d),\ (c \vee \neg d) .
\]
For an assignment $\alpha$ let $t \in \{0, 1, 2, 3\}$ be the number of the three positions $a$,
$b$, $c$ whose literal $\alpha$ makes true. Then $\alpha$ satisfies $6 + t - \binom{t}{2}$
clauses of $G$ if it makes $d$ false, and $4 + 2t - \binom{t}{2}$ if it makes $d$ true.
Consequently: \textup{(i)} every assignment satisfies at most $7$ clauses of $G$, and at most $6$
if $t = 0$; \textup{(ii)} if $t \ge 1$, one of the two values of $d$ makes exactly $7$ clauses
of $G$ satisfied.
\end{lemma}

\begin{proof}
The clauses $(a)$, $(b)$, $(c)$ contribute $t$. The clause $(d)$ contributes $1$ if and only if
$d$ is true. A clause $(\neg a \vee \neg b)$ is falsified if and only if both its positions are
true, so the three clauses of this kind contribute $3 - \binom{t}{2}$. The clauses
$(a \vee \neg d)$, $(b \vee \neg d)$, $(c \vee \neg d)$ contribute $3$ if $d$ is false and $t$
if $d$ is true. The sums are $t + 3 - \binom{t}{2} + 3$ and $t + 1 + 3 - \binom{t}{2} + t$.
Their values for $t = 0, 1, 2, 3$ are $6, 7, 7, 6$ with $d$ false and $4, 6, 7, 7$ with $d$
true. This gives (i); for (ii) take $d$ false when $t$ is $1$ or $2$, and $d$ true when $t = 3$.
The count depends only on the truth values of the three positions and of $d$, so it holds also
when two positions carry the same literal or complementary literals.
\end{proof}

\begin{lemma}[A formula becomes a list with a known optimum]\label{lem:app-cx-optimum}
Let $\varphi = C_1 \wedge \dots \wedge C_r$, $r \ge 0$, where every
$C_i = (\lambda_{i,1} \vee \lambda_{i,2} \vee \lambda_{i,3})$ is a clause of three literals over
$u_1, \dots, u_s$, not necessarily distinct nor over distinct variables. Let $y$,
$w_1, \dots, w_r$, $d_1, \dots, d_r$, $d'_1, \dots, d'_r$ be new variables, and let $A(\varphi)$
be the list made, for $i = 1, \dots, r$, of the clauses of
$G(\lambda_{i,1}, \lambda_{i,2}, w_i; d_i)$ and of $G(\neg w_i, \lambda_{i,3}, y; d'_i)$,
followed by the clause $(\neg y)$. Then $A(\varphi)$ has $20r + 1$ clauses, and
\[
\mu(A(\varphi)) = 14r + 1 \ \text{ if } \varphi \text{ is satisfiable}, \qquad\qquad
\mu(A(\varphi)) = 14r \ \text{ otherwise}.
\]
\end{lemma}

\begin{proof}
Let $D_i = (\lambda_{i,1} \vee \lambda_{i,2} \vee w_i)$ and
$D'_i = (\neg w_i \vee \lambda_{i,3} \vee y)$: the positions of the two gadgets of $i$ are the
literals of $D_i$ and of $D'_i$, so ``$t \ge 1$'' in a gadget means that the assignment
satisfies $D_i$, respectively $D'_i$. An assignment satisfies as many clauses of $A(\varphi)$ as
the sum, over the $2r$ gadgets, of the clauses that it satisfies in each, plus $1$ if it makes
$y$ false.

(a) $\mu(A(\varphi)) \le 14r + 1$, by Lemma~\ref{lem:app-cx-gadget}(i).

(b) $\mu(A(\varphi)) \ge 14r$. Make $y$ true and every $w_i$ true, and give the $u_j$ any
values. Then $D_i$ is satisfied through $w_i$ and $D'_i$ through $y$. Each of the variables
$d_i$, $d'_i$ occurs in one gadget only, so by Lemma~\ref{lem:app-cx-gadget}(ii) they can be
chosen, independently, so that every gadget has $7$ satisfied clauses.

(c) If $\varphi$ is satisfiable, $\mu(A(\varphi)) \ge 14r + 1$. Let $\alpha_0$ satisfy
$\varphi$. Make $y$ false; for every $i$ make $w_i$ true if and only if $\alpha_0$ makes both
$\lambda_{i,1}$ and $\lambda_{i,2}$ false. Then $D_i$ is satisfied. And $D'_i$ is satisfied: if
$w_i$ is false, by $\neg w_i$; if $w_i$ is true, then $\lambda_{i,1}$ and $\lambda_{i,2}$ are
false, so $\lambda_{i,3}$ is true because $\alpha_0$ satisfies $C_i$. Choose the $d_i$, $d'_i$
as in (b): every gadget has $7$ satisfied clauses, and $(\neg y)$ is satisfied.

(d) If some assignment $\alpha$ satisfies $14r + 1$ clauses, $\varphi$ is satisfiable. By
Lemma~\ref{lem:app-cx-gadget}(i), $\alpha$ satisfies exactly $7$ clauses in every gadget and
makes $y$ false; and, by (i) again, $7$ satisfied clauses in a gadget force $t \ge 1$, so
$\alpha$ satisfies every $D_i$ and every $D'_i$. Fix $i$. If $\alpha$ makes $w_i$ true, then in
$D'_i$ the literals $\neg w_i$ and $y$ are false, so $\lambda_{i,3}$ is true. If $\alpha$ makes
$w_i$ false, then $D_i$ gives that $\lambda_{i,1}$ or $\lambda_{i,2}$ is true. In both cases
$\alpha$ satisfies $C_i$.

By (a) and (b) the optimum is $14r$ or $14r + 1$, and by (c) and (d) it is $14r + 1$ if and
only if $\varphi$ is satisfiable.
\end{proof}

The variable $y$ is a valve: with $y$ true every gadget can be filled, at the price of the one
clause $(\neg y)$, so that an unsatisfiable formula loses exactly one clause. The variable $w_i$
splits the clause of four literals $(C_i \vee y)$ into two clauses of three, which the gadget
can handle.

\begin{lemma}[The exact problem]\label{lem:app-cx-exact}
\ExactMaxTwoSat{} is $\DP$-complete.
\end{lemma}

\begin{proof}
\runin{Membership.} The set of the pairs $(A, K)$ with $\mu(A) \ge K$ is in \NP: a witness is an
assignment. The set of the pairs with $\mu(A) \le K$ is in \coNP: its complement asks for an
assignment that satisfies at least $K + 1$ clauses. The problem is their intersection.

\runin{Hardness.} Let $L = L_1 \cap L_2$ with $L_1$ in \NP{} and $L_2$ in \coNP. Satisfiability
is \NP-complete for the formulas whose clauses have three literals, not necessarily distinct: a
shorter clause is written by repeating a literal. So two functions $\rho_1$ and $\rho_2$,
computed in polynomial time, map a word $v$ to formulas of this form such that $v \in L_1$ if
and only if $\rho_1(v)$ is satisfiable, and $v \notin L_2$ if and only if $\rho_2(v)$ is
satisfiable. Given $v$, let $\varphi = \rho_1(v)$ with $r$ clauses and $\varphi' = \rho_2(v)$
with $r'$ clauses. Let $B$ be the list made of $A(\varphi)$ followed by two copies of
$A(\varphi')$, the three lists being written over three pairwise disjoint sets of variables,
and let $K = 14r + 28r' + 1$. No variable is shared, so an assignment of the variables of $B$
is a triple of assignments of the three parts and satisfies the sum of what the three satisfy.
Hence $\mu(B) = \mu(A(\varphi)) + 2\,\mu(A(\varphi'))$, and by Lemma~\ref{lem:app-cx-optimum}
\[
\mu(B) = 14r + 28r' + [\,\varphi \text{ is satisfiable}\,] + 2\,[\,\varphi' \text{ is satisfiable}\,] ,
\]
where a bracket is $1$ if its statement holds and $0$ otherwise. The two brackets contribute
exactly $1$ if and only if $\varphi$ is satisfiable and $\varphi'$ is not. So $\mu(B) = K$ if
and only if $v \in L_1 \cap L_2$. The list $B$ has $20r + 40r' + 3$ clauses and is computed in
polynomial time.
\end{proof}

The map $(\varphi, \varphi') \mapsto (B, K)$ is a reduction from \SatUnsat, the problem of deciding whether
the first of two formulas with three literals per clause is satisfiable and the second is not,
which is $\DP$-complete \citep[Theorem~17.1]{papadimitriou1994}.

\begin{proof}[Proof of Theorem~\ref{thm:cx-recognise}: hardness]
We reduce \ExactMaxTwoSat{} to Problem~\ref{prob:cx-recognise} for the hard vote. Let $(A, K)$
be an instance, with $A = (\gamma_1, \dots, \gamma_r)$ over $u_1, \dots, u_s$.

\runin{Step 0.} Every assignment satisfies between $0$ and $r$ clauses. If $K < 0$ or $K > r$ the
answer is no, and the reduction outputs $T_{\mathrm{no}}$, $x_{\mathrm{no}}$ and
$I_{\mathrm{no}}$, whose box is not a maximal reason for its sample.

\runin{Step 1.} Otherwise let $g$ be a new variable, let
$A^+ = (\gamma_1, \dots, \gamma_r, (g \vee g))$, a list of $r + 1$ clauses over
$u_1, \dots, u_s, g$, and let $\beta = K + 1$, so that $1 \le \beta \le r + 1$. Build the forest
$F(A^+, \beta)$ of Lemma~\ref{lem:app-cx-forest}, in which the feature $s + 1$ stands for $g$,
and let $RF_{\mathrm{hard}}$ be its hard vote. By case~\ref{it:app-cx-gadget-one} of the proof of that lemma the tree of
$(g \vee g)$ is the stump with the test $(s + 1, 0.5)$, the label~1 on the left leaf and the
label~2 on the right leaf. The variable $g$ occurs in the last clause only, so for every point
$x$
\[
\mathrm{sat}_{A^+}(x) = \mathrm{sat}_A(x) + [\,x_{s+1} > 0.5\,] ,
\]
where $\mathrm{sat}_A(x)$ is the number of the clauses of $A$ that $\alpha_x$ satisfies; and by
Lemma~\ref{lem:app-cx-forest}, $RF_{\mathrm{hard}}(x) = 2$ if and only if $\mathrm{sat}_{A^+}(x) \ge K + 1$.

\runin{Step 2.} Let $x_0 = (0, \dots, 0)$ and compute $RF_{\mathrm{hard}}(x_0)$. If $RF_{\mathrm{hard}}(x_0) = 2$, then
$\mathrm{sat}_A(x_0) \ge K + 1$, so $\mu(A) > K$ and the answer is no: the reduction outputs the
fixed instance.

\runin{Step 3.} If $RF_{\mathrm{hard}}(x_0) = 1$, the reduction outputs the forest, the sample $x_0$ and the box
$I^g$ with
\[
I^g(s + 1) = [0, 0], \qquad\qquad I^g(j) = [0, m_j] \ \text{ for every } j \le s .
\]
The box keeps the feature of $g$ in its cell $(-\infty, 0.5]$ and frees every other feature; it
contains $x_0$.

\runin{Correctness in the case of Step 3.} Here $c^* = 1$.
\begin{enumerate}[label=(\Alph*),leftmargin=*]
\item\label{it:app-cx-depth-A} \emph{$I^g$ is a reason for $x_0$ if and only if
  $\mu(A) \le K$.} The points of $I^g$ are the points with $x_{s+1} \le 0.5$, and for them
  $\mathrm{sat}_{A^+}(x) = \mathrm{sat}_A(x)$. Every assignment $\alpha$ of $u_1, \dots, u_s$ is
  $\alpha_x$ on those variables for a point $x$ of $I^g$: take $x_j = 1$ where $\alpha$ is
  true, $x_j = 0$ where it is false, and $x_{s+1} = 0$. So the largest value of
  $\mathrm{sat}_{A^+}$ on $I^g$ is $\mu(A)$, and every point of $I^g$ has the class~1 if and
  only if $\mu(A) < K + 1$.
\item\label{it:app-cx-depth-B} \emph{The only extension of $I^g$ by one cell is
  $I_{\mathrm{lib}}$, and it is a reason for $x_0$ if and only if $\mu(A) < K$.} A feature
  $j \le s$ is free in $I^g$, so there is no extension on it. The feature $s + 1$ has exactly
  one threshold, that of the stump of $(g \vee g)$, and $I^g(s + 1) = [0, 0]$: there is no cell
  below, and the cell above gives the interval $[0, 1]$, that is, the box in which every
  feature is free. The largest value of $\mathrm{sat}_{A^+}$ over all the points is
  $\mu(A) + 1$, reached by an optimal assignment of $A$ with $g$ true; so every point has the
  class~1 if and only if $\mu(A) + 1 < K + 1$.
\end{enumerate}
By Definition~\ref{def:rea-maximal}, $I^g$ is a maximal reason for $x_0$ if and only if it is
a reason and $I_{\mathrm{lib}}$ is not: by~\ref{it:app-cx-depth-A}
and~\ref{it:app-cx-depth-B}, if and only if $\mu(A) \le K$ and not $\mu(A) < K$, that is,
$\mu(A) = K$. In the two cases in which the reduction outputs the fixed instance both answers
are no. So the box of the output is a maximal reason for the sample of the output if and only
if $\mu(A) = K$.

\runin{The instances of the output.} By Lemma~\ref{lem:app-cx-forest} the forest has two classes,
at most one threshold on each feature, at most two internal nodes in each tree and no tied
point; the box frees every feature except $s + 1$. The fixed instance is one stump, and its box
frees its only feature. The reduction runs in polynomial time. With
Lemma~\ref{lem:app-cx-exact}, Problem~\ref{prob:cx-recognise} is $\DP$-hard for the hard vote on
these instances, and Lemma~\ref{lem:app-ens-transfer} carries the reduction to the soft vote and
to boosted trees.
\end{proof}

\begin{remark}[One feature]\label{rem:app-cx-onefeature}
Read as in Remark~\ref{rem:app-cx-ims}, the box $I^g$ is the set that has the feature of $g$ alone, and
the box of the fixed instance is the empty set. So the theorem says that
it is $\DP$-hard to decide whether a given set of at most one feature is an abductive explanation, for a
majority vote of trees with at most two internal nodes. The hardness is not in the number of the
extensions to refute, which is at most one. It is the conjunction of one question of \coNP{} with one of
\NP.
\end{remark}

\begin{remark}[Why the count is needed]\label{rem:app-cx-disjunction}
Call a forest with two classes the \emph{disjunction} of a set $\mathcal{D}$ of its trees if a
point has the class~2 exactly when some tree of $\mathcal{D}$ \emph{fires} at it, that is,
takes it to a leaf labelled~2. With the positive class read as the class~2, the forest of the
published proof (Remark~\ref{rem:app-cx-ims}) is the disjunction of the trees of its terms, which are
as deep as the terms are long. Let a forest be given as the disjunction of a set $\mathcal{D}$ of its trees,
and let every path of every tree of $\mathcal{D}$ have at most two tests. Then
Problems~\ref{prob:cx-verify} and~\ref{prob:cx-recognise} are decided in polynomial time. So,
unless $\PTIME = \NP$, a reduction that builds such disjunctions does not give the second claim of
Theorem~\ref{thm:cx-recognise}: with two internal nodes per tree the hardness has to come from the
count of the votes, which \MaxTwoSat{} and its exact version provide.

For the proof, take an atom $p_{f,j}$ for every threshold, read ``$x_f > \theta_{f,j}$''. The
cell vectors are the assignments of the atoms that satisfy the implications
$p_{f,j+1} \rightarrow p_{f,j}$, and a box fixes the value of some atoms and leaves the others
open. A tree of $\mathcal{D}$ without tests fires at every point or at none. Any other tree of
$\mathcal{D}$ has a root test, on an atom $q$, and under each of the two outcomes a leaf or one
more test. So ``the tree does not fire'' is $(q \vee \pi) \wedge (\neg q \vee \pi')$, where
$\pi$ says that the left subtree does not fire and $\pi'$ that the right subtree does not; each
of the two is a constant or a literal. Hence ``no tree of $\mathcal{D}$ fires'' is a conjunction
of clauses of at most two literals, like the implications between the atoms and the values that
a box fixes. Let $x_0$ be a sample and $I$ a box that contains it. If some tree of $\mathcal{D}$
fires at $x_0$, then $I$ is a reason for $x_0$ if and only if the conjunction of the three is
unsatisfiable, which is decided in polynomial time. If no tree of $\mathcal{D}$ fires at $x_0$,
then $I$ is a reason for $x_0$ if and only if no tree of $\mathcal{D}$ fires at a point of $I$,
which is checked tree by tree and path by path. Recognition takes at most $2m + 1$
verifications, by Definition~\ref{def:rea-maximal}.
\end{remark}

\subsubsection{Finding a maximal reason}\label{sec:app-cx-find}\label{app:cx-find}

\begin{algorithm}[t]
\caption{\Widen$(J)$: from a reason $J$ for $x_0$ to a maximal reason that contains $J$}\label{alg:cx-widen}
\begin{algorithmic}[1]
\State $I \gets J$ \Comment{$I(f) = [\,l_f, h_f\,]$ is the interval of the box held}
\For{every feature $f$, in any order}
    \While{$h_f < m_f$ \textbf{and} $I^{f+}$ is a reason for $x_0$} $I \gets I^{f+}$ \EndWhile
    \While{$l_f > 0$ \textbf{and} $I^{f-}$ is a reason for $x_0$} $I \gets I^{f-}$ \EndWhile
\EndFor
\State \Return $I$
\end{algorithmic}
\end{algorithm}

\begin{theorem}[Finding a maximal reason]\label{thm:cx-find}
For every reason $J$ for $x_0$, with $J(f) = [\,l_f, h_f\,]$, \textup{\Widen}$(J)$
\textup{(Algorithm~\ref{alg:cx-widen})} returns a maximal reason for $x_0$ that contains $J$
after at most $M - \sum_f (h_f - l_f)$ calls to an oracle for Problem~\ref{prob:cx-verify},
so at most $M$ from $I_0$. Hence, for the three kinds of ensemble, some function that solves
Problem~\ref{prob:cx-find} is in $\FPNP$; unless $\PTIME = \NP$, none is computed in polynomial
time, even on the instances of Theorem~\ref{thm:cx-verify}.
\end{theorem}

The algorithm is the widening of \citet{audemardEtAl2026}, of \citet{izzaEtAl2024} and
of \citet{amadoriEtAl2026sum}; we state it from any reason, for Theorem~\ref{thm:en-incp}.

\begin{proof}[Proof of Theorem~\ref{thm:cx-find}]
The first three parts use the vote only through Proposition~\ref{prop:rea-down}, which holds for
every vote that is a function of the leaves reached.
In the algorithm, $l_f$ and $h_f$ are the ends of the interval on $f$ of the box held; we write
$l^J_f$ and $h^J_f$ for those of the box $J$ from which it starts.

\runin{The box held is a reason for $x_0$ at every moment.} At the start it is $J$, a reason for
$x_0$. It changes only in the body of a loop, where it becomes $I^{f+}$ or $I^{f-}$ right after
the oracle has answered that this box is a reason for $x_0$. Every box that is passed to the
oracle extends the box held, so it contains $x_0$, as the oracle requires.

\runin{The number of the calls.} Fix a feature $f$ and consider the first loop of its iteration.
A call is made only while $h_f < m_f$. A call that is accepted raises $h_f$ by one, and a call
that is refused ends the loop. If the loop ends by a refusal after $k$ accepted calls, then
$h^J_f + k < m_f$ at the refused call, so the loop makes $k + 1 \le m_f - h^J_f$ calls. If it
ends because $h_f = m_f$, it makes $m_f - h^J_f$ calls, all of them accepted. In the same way
the second loop makes at most $l^J_f$ calls. So the run makes at most
\[
\sum_{f} \bigl( m_f - h^J_f + l^J_f \bigr) \;=\; M - \sum_{f} \bigl( h^J_f - l^J_f \bigr)
\]
calls, and it terminates. For $J = I_0$ the two ends coincide on every feature, and the bound is
$M$. It is attained: when $I_{\mathrm{lib}}$ is a reason for $x_0$, every call of
\Widen$(I_0)$ is accepted, and there are $M$ of them.

\runin{The box returned is maximal.} Let $I^*$ be the box returned, with
$I^*(f) = [\,l^*_f, h^*_f\,]$; it is a reason for $x_0$ by the first part, and it contains $J$,
because the box held only grows. By Definition~\ref{def:rea-maximal} we have to show that
no extension of $I^*$ by one cell is a reason for $x_0$. Fix a feature $f$ with $h^*_f < m_f$,
and consider the first loop of the iteration on $f$. After this loop the upper end of the
interval on $f$ does not change any more: the second loop changes only the lower end, and the
other iterations change the intervals of the other features. So the first loop ends with
$h_f = h^*_f < m_f$, and therefore it ends with a call that is refused: for the box $I'$ held at
that moment, $(I')^{f+}$ is not a reason for $x_0$. The box only grows during the run, so
$I' \sqsubseteq I^*$, and the two boxes have the same upper end $h^*_f$ on $f$; hence
$(I')^{f+} \sqsubseteq (I^*)^{f+}$. If $(I^*)^{f+}$ were a reason for $x_0$, then by
Proposition~\ref{prop:rea-down} also $(I')^{f+}$, which contains $x_0$, would be one. So
$(I^*)^{f+}$ is not a reason for $x_0$. For a feature $f$ with $l^*_f > 0$ the argument is the
same, with the second loop of the iteration on $f$ in place of the first and $(I^*)^{f-}$ in
place of $(I^*)^{f+}$: after the second loop neither end of the interval on $f$ changes.

\runin{Membership in $\FPNP$.} Let the ensemble be of one of the three kinds. Each call asks
whether a box that contains $x_0$ is a reason for $x_0$: an instance of
Problem~\ref{prob:cx-verify} with the same ensemble and the same sample, hence of polynomial
size. By Theorem~\ref{thm:cx-verify} the complement of Problem~\ref{prob:cx-verify} is in \NP,
so an oracle for this language of \NP{} answers each call, with the answer negated. The number
of the calls is polynomial, and so is the rest of the work: computing the thresholds, the cells
of $x_0$ and the boxes. Hence the function that maps an ensemble and a sample $x_0$ to the box
that \Widen$(I_0)$ returns when it visits the features in the order of their indices is in
$\FPNP$, and its value is a maximal reason for $x_0$.

\runin{No polynomial-time algorithm unless $\PTIME = \NP$.} If $I_{\mathrm{lib}}$ is a reason for
$x_0$, it is the only maximal reason for $x_0$, because it contains every other box; and if it
is not a reason, no algorithm for Problem~\ref{prob:cx-find} returns it. So $I_{\mathrm{lib}}$
is a reason for $x_0$ exactly when an algorithm for Problem~\ref{prob:cx-find} returns it. The
outputs of the reduction in the proof of Theorem~\ref{thm:cx-verify} have the box
$I_{\mathrm{lib}}$, and deciding whether it is a reason for their sample is \coNP-hard. An
algorithm that solved Problem~\ref{prob:cx-find} in polynomial time on these instances would
decide it in polynomial time, and then $\PTIME = \NP$. This holds for each of the three kinds.
The argument is that of \citet[Theorem~5]{cooperMarquesSilva2021} for sets of features. It is a
lower bound, not the exact complexity of the search problem: we do not know whether
polynomially many adaptive calls are needed.
\end{proof}

The reason that \Widen{} holds while it runs is verified at every moment, but it is known to be
maximal only when the run is over: a run that is interrupted leaves a reason for $x_0$, not
necessarily a maximal one. And the order in which the features are visited decides which
maximal reason is returned.

\begin{example}[\Widen{} on the running example]\label{ex:app-cx-widen}
Take the sample $z_0 = (1.5, 1.5)$ of Example~\ref{ex:rea-running}, of class A under the soft
vote, with its two maximal reasons: $R_1 = [0,0] \times [0,2]$, that is, $x_1 \le 2.5$ with the
second feature free, and $R_2 = [0,1] \times [1,1]$, that is, $x_1 \le 4$ and $1 < x_2 \le 2$.
Here $M = 4$ and $I_0 = [0,0] \times [1,1]$, so \Widen$(I_0)$ makes at most four calls. If it
visits the first feature first, the extension of $I_0$ to $x_1 \le 4$ is accepted, and the next
one, which frees the first feature, is refused, because it takes in the cell vector $(2,1)$, of
class B. On the second feature both extensions are refused: upwards because of the cell vector
$(1,2)$, at the top centre of the grid of Figure~\ref{fig:rea-running}, and downwards because of the cell vector $(1,0)$, at the
bottom centre,
both of class B. The result is $R_2$, after four calls. If \Widen{} visits the second feature
first, the two extensions on it are accepted and the feature becomes free. On the first feature
the extension to $x_1 \le 4$ is refused, because it takes in the cell vectors $(1,0)$ and $(1,2)$. The
result is $R_1$, after three calls.
\end{example}

\subsubsection{One feature per tree}\label{sec:app-cx-stumps}

\begin{proposition}[One feature per tree]\label{prop:cx-stumps}
For the three kinds of ensemble and any number of classes, Problems~\ref{prob:cx-verify}, \ref{prob:cx-recognise} and~\ref{prob:cx-find} take polynomial
time when every tree tests at most one feature.
\end{proposition}

In this subsection every tree of the ensemble tests at most one feature: all its tests are on the
same feature, or it has no test. A tree may be deep, as long as it reads one feature; a stump is
the case of one test. For a tree $T_i$ with a test, let $f(i)$ be the feature that it tests.

\begin{lemma}[The scores are separable]\label{lem:app-cx-separable}
\textup{(i)} For every tree $T_i$ with a test and every cell index $a$ of the feature $f(i)$
there is a leaf $\lambda_i(a)$ of $T_i$ such that $\ell_i(x) = \lambda_i(\mathrm{cell}_{f(i)}(x))$
for every point $x$. \textup{(ii)} For a class $c$ let $\kappa_c$ be the sum of
$\hat p_\ell(c)$ over the only leaves $\ell$ of the trees without tests, and for a feature $f$
and a cell index $a$ of $f$ let $\varphi_{f,c}(a)$ be the sum of $\hat p_{\lambda_i(a)}(c)$ over
the trees $T_i$ with $f(i) = f$. Then, for every point $x$ and every class $c$,
\[
s_c(x) = \kappa_c + \sum_{f=1}^{m} \varphi_{f,c}\bigl(\mathrm{cell}_f(x)\bigr) .
\]
\textup{(iii)} The numbers $\kappa_c$ and $\varphi_{f,c}(a)$ are computed in polynomial time.
\end{lemma}

\begin{proof}
(i) By Lemma~\ref{lem:rea-cells} a point goes left at a test $(f, \theta_{f,j})$ if and only if
its cell on $f$ has an index smaller than $j$. So two points with the same cell on $f(i)$ give
the same answer at every node of $T_i$ and reach the same leaf: the leaf reached depends only on
that cell, and $\lambda_i(a)$ is the leaf that a point with the component $\xi_{f(i),a}$ on
$f(i)$ reaches. A leaf that no point reaches is no $\lambda_i(a)$, and plays no part. (ii) A
tree without tests contributes the entry of its only leaf, and a tree with $f(i) = f$ contributes
$\hat p_{\lambda_i(\mathrm{cell}_f(x))}(c)$ by (i); grouping the trees by the feature that they
test gives the formula. (iii) For each tree with a test and each of the $m_{f(i)} + 1$ cells of
its feature the leaf $\lambda_i(a)$ is found by following one path, and $m_f$ is at most the
number of the tests on $f$. Each $\kappa_c$ and each $\varphi_{f,c}(a)$ is a sum of at most $n$
rationals of the instance, with polynomially many bits as in Lemma~\ref{lem:app-cx-eval}.
\end{proof}

\begin{proposition}[Verification with one feature per tree]\label{prop:app-cx-stumps}
Let every tree of the ensemble test at most one feature, let $x_0$ be a sample with class $c^*$,
and let $I$ be a box with $x_0 \in I$. For every class $c \neq c^*$ let
\[
D_c(I) = (\kappa_{c^*} - \kappa_c) + \sum_{f=1}^{m} \ \min_{a \in I(f)} \bigl( \varphi_{f,c^*}(a) - \varphi_{f,c}(a) \bigr) .
\]
Then $D_c(I)$ is the least value of $s_{c^*}(x) - s_c(x)$ over the points $x$ of $I$, and $I$ is
a reason for $x_0$ if and only if $D_c(I) > 0$ for every class $c < c^*$ and $D_c(I) \ge 0$ for
every class $c > c^*$. If the condition fails for a class $c$, the point $\xi^{\bar a}$ with,
on every feature $f$, a cell $a_f$ of $I(f)$ at which
$\varphi_{f,c^*}(a) - \varphi_{f,c}(a)$ is least, is a point of $I$ whose class is not $c^*$.
\end{proposition}

\begin{proof}
Fix a class $c \neq c^*$ and write $\delta_f(a) = \varphi_{f,c^*}(a) - \varphi_{f,c}(a)$. By
Lemma~\ref{lem:app-cx-separable}, for every point $x$,
$s_{c^*}(x) - s_c(x) = (\kappa_{c^*} - \kappa_c) + \sum_f \delta_f(\mathrm{cell}_f(x))$. If
$x \in I$, then $\mathrm{cell}_f(x) \in I(f)$ for every $f$, so each term is at least its minimum
over $I(f)$, and $s_{c^*}(x) - s_c(x) \ge D_c(I)$. Conversely choose for every $f$ an index
$a_f \in I(f)$ at which $\delta_f$ is least over $I(f)$. The point $\xi^{\bar a}$ has the cells
$a_f$, so it is in $I$, and $s_{c^*}(\xi^{\bar a}) - s_c(\xi^{\bar a}) = D_c(I)$. So $D_c(I)$ is
the least value over $I$, and it is attained.

By~\eqref{eq:app-cx-win}, a point $x$ has the class $c^*$ if and only if, for every class
$c \neq c^*$, the difference $s_{c^*}(x) - s_c(x)$ is positive when $c < c^*$ and not negative
when $c > c^*$. The box $I$ is a reason for $x_0$ if and only if this holds for every point $x$
of $I$ and every class $c \neq c^*$. The two universal quantifiers can be exchanged: the box is a
reason if and only if, for every class $c \neq c^*$, the least value $D_c(I)$ is positive when
$c < c^*$ and not negative when $c > c^*$. If the condition fails for $c$, the point
$\xi^{\bar a}$ above has the difference $D_c(I)$, which is negative, or zero with $c < c^*$; by
\eqref{eq:app-cx-win} its class is not $c^*$.
\end{proof}

The point that attains $D_c(I)$ depends on the rival class $c$: with three classes the point
of the box that is worst against one rival is in general not the worst against the other, and no
point need be worst against both. This does no harm, because ``$I$ is a reason'' is a
conjunction over the rivals, and each rival is examined on its own.

\begin{proof}[Proof of Proposition~\ref{prop:cx-stumps}]
By Lemma~\ref{lem:app-cx-separable} and Proposition~\ref{prop:app-cx-stumps},
Problem~\ref{prob:cx-verify} is decided in polynomial time: the tables $\kappa$ and $\varphi$ are
computed, and each $D_c(I)$ is a sum of $m$ minima over at most $m_f + 1$ entries. For
Problem~\ref{prob:cx-recognise}, check that $x_0 \in I$, verify $I$, and verify each of its at
most $2m$ extensions by one cell, each of which contains $x_0$: by
Definition~\ref{def:rea-maximal}, $I$ is a maximal reason if and only if the first verification
succeeds and the others fail. For Problem~\ref{prob:cx-find}, run \Widen$(I_0)$ with this
verification as its oracle: by Theorem~\ref{thm:cx-find} it returns a maximal reason after at
most $M$ verifications. The argument uses the kind of the ensemble only through the scores, so
it holds for the three kinds, with any number of classes; the rule of ties enters
through~\eqref{eq:app-cx-win} alone.
\end{proof}

The separability of the scores over the features is the argument by which
\citet{andriushchenkoHein2019} verify the robustness of boosted stumps on a ball of the maximum
norm, which is a box, with a strict inequality and one minimisation for each rival class. A
condition of the form ``every $D_c$ is above a threshold'' is a multi-threshold classifier in
the sense of \citet{cooperMarquesSilva2021}. For two classes, sets of features and a family of
classifiers that is closed under fixing arguments, they show that an explanation of a positive
decision is found in polynomial time exactly when it is decided in polynomial time whether a
classifier of the family is positive on every input (their Theorem~5), and, for the sums of
functions of a given language, exactly when such sums are minimised in polynomial time (their
Proposition~16). In that frame the functions of one argument are on the easy side, and the
clauses of two literals on the hard one. What Proposition~\ref{prop:app-cx-stumps} adds is the form for boxes,
the three votes in one proof, and the two kinds of inequality that the rule of ties asks for.
Proposition~\ref{prop:cx-stumps} is about Problems~\ref{prob:cx-verify} to~\ref{prob:cx-find}: it says nothing on the choice of a
best reason for a given measure.

\subsubsection{What the bounds mean}

Whoever checks an explanation without trusting its source meets two
unequal halves of maximality. That a bound of a maximal reason cannot move is shown by a point,
checked by computing its class. Unless $\NP = \coNP$, that the box is a reason has no short
witness, and recognising a maximal reason is neither a question of \NP{} nor one of \coNP: a
reason is as reliable as the oracle that said so. An oracle can be asked whether a box is a
reason, and return a counterexample when it is not; the rest is a search that calls it, with
verified reasons at every moment. \Widen, the simplest, stops at one maximal reason, chosen by the
feature order.

\subsection{Enumerating}\label{sec:en-enumerating}

The list of all the maximal reasons decides by containment whether a box around $x_0$ is a reason
(Section~\ref{sec:rea-reasons}), and an incomplete list does not. How long can it be, how is its
completeness known, how is it produced? Lists are read as sets, and
$a_f = \mathrm{cell}_f(x_0)$. One \emph{evaluation} of the ensemble computes the class of one
cell vector.

\begin{definition}[Borders]\label{def:en-borders}
The reasons are closed downwards among the boxes that contain $x_0$
(Proposition~\ref{prop:rea-down}). They are a theory in the sense of
\citet{mannilaToivonen1997}: its \emph{positive border} is $\mathrm{Max}$, and its \emph{negative
border} is the set of the \emph{minimal non-reasons}, the minimal boxes that
contain $x_0$ and are not reasons. A box $J$ that contains $x_0$ is \emph{critical} for a set $L$
of boxes if no member of $L$ contains $J$, while every box that contains $x_0$ and lies strictly
in $J$ lies in a member of $L$. The critical boxes for $L$ are the \emph{negative border of $L$}; those for $\mathrm{Max}$ are the minimal
non-reasons.
\end{definition}

\runin{Conventions.} The ensemble and the sample $x_0$ are fixed, and $c^* = \TE(x_0)$. Every cell
vector $b$ is that of some point, and $\TE(b)$ is the class of the points that have it
(Lemma~\ref{lem:rea-cells}). Hence
\begin{equation}\label{eq:app-en-cells}
\text{a box } I \text{ around } x_0 \text{ is a reason for } x_0 \iff \TE(b) = c^* \text{ for every cell vector } b \in I .
\end{equation}
The class $\TE(b)$ is computed in polynomial time: a rational point with the cell vector $b$ is
written from the thresholds, and its class is computed exactly (Lemma~\ref{lem:app-cx-eval}). An
instance $(E, x_0)$ is an ensemble and a sample, and we write $|E|$ for the number of bits of the two; a box is
written with $2m$ indices, in $O(|E|)$ bits. The lemma on critical boxes and the characterisation of
a complete list use the vote only as a function of the cells: they hold for the three kinds of
ensemble, for any number of classes and for any rule of ties. The upper bounds use in addition that
the class of a cell vector is computed in polynomial time. The lower bounds are proved for forests
with one-hot leaves under the hard vote, and hold for the three kinds by
Lemma~\ref{lem:app-ens-transfer}.

\subsubsection{How many}\label{sec:app-en-many}

\begin{proposition}[How many, and counting them]\label{prop:en-many}\label{prop:en-count}
\textup{(i)}~For every $m \ge 2$, a sample of a forest of Proposition~\ref{prop:dic-families}
with $k = m$ has $\binom{2m-1}{m-1} \ge 2^{m-1}$ maximal reasons; the forest has $m$ features and
fewer than $2m(m+1)$ trees, of at most one test each.
\textup{(ii)}~A sample has at most as many maximal reasons as there are boxes that contain it with
$\sum_f (h_f - l_f) = \lfloor M/2 \rfloor$: they form a largest antichain \citep{deBruijnEtAl1951}.
\textup{(iii)}~Counting the maximal reasons of a sample is $\sharpP$-hard under
polynomial-time Turing reductions, already with two classes, one threshold per feature and trees
of at most two internal nodes.
\end{proposition}

\begin{proof}[Proof of items \textup{(i)} and \textup{(ii)}]
(i)~By Proposition~\ref{prop:dic-families}(i) with $k = m$, the maximal reasons of the sample are
$\binom{2m-1}{m-1} = \frac12 \binom{2m}{m}$ in both forests. The $2m + 1$ numbers $\binom{2m}{j}$ sum
to $4^m$; the middle one is the largest, and the first and the last sum to
$2 \le \binom{2m}{m}$. So $4^m \le 2m \binom{2m}{m}$, and $\binom{2m-1}{m-1} \ge 4^m/(4m)$, which is
at least $2^{m-1}$ because $2^{m-1} \ge m$. The two forests have fewer than $2m(m+1)$ trees, each with
at most one test.

(ii)~This is a theorem of
\citet{deBruijnEtAl1951}, read on boxes. The map that sends a box $I$ around $x_0$ to the numbers
$a_f - l_f$ and $h_f - a_f$ is an isomorphism of orders onto a product of $2m$ chains, of lengths
$a_f$ and $m_f - a_f$, as in the coding of boxes by vectors of \citet{khachiyanEtAl2007}. In a product
of chains whose lengths sum to $M$, by the theorem, the elements whose coordinates sum to
$\lfloor M/2 \rfloor$ form a largest antichain, and two different maximal reasons are not comparable. The sum of the
coordinates of a box is $\sum_f (h_f - l_f)$. With one threshold on each of $m$ features the
bound is $\binom{m}{\lfloor m/2 \rfloor}$.
\end{proof}

On the forest of~(i) every question on one reason is polynomial
(Proposition~\ref{prop:cx-stumps}): enumeration is measured in the size of the output.
Item~(iii) rests on the theorem of \citet{valiant1979} on counting the models of monotone
formulas with two variables per clause; its proof needs the forest of
Section~\ref{sec:app-en-rails}, and is in Section~\ref{sec:app-en-count}.

\subsubsection{Critical boxes}\label{sec:app-en-critical}

The \emph{span} of a cell vector $b$ is the box $\enspan{b}$ with
$\enspan{b}(f) = [\,\min(a_f, b_f), \max(a_f, b_f)\,]$ for every feature $f$. Let $J$ be a box
around $x_0$, with $J(f) = [\,l_f, h_f\,]$. It is \emph{one-sided} if $l_f = a_f$ or $h_f = a_f$
for every feature $f$, and \emph{two-sided} otherwise: then $l_f < a_f < h_f$ for some $f$, and
$J$ extends on both sides of the sample. The \emph{far corner} $\far(J)$ of $J$ is the cell vector
with the entry $l_f + h_f - a_f$ for every feature $f$; it lies in $J$, because $l_f \le a_f \le h_f$. The
\emph{shrinkings} of $J$ are the boxes obtained from $J$ by replacing one interval
$[\,l_f, h_f\,]$ by $[\,l_f, h_f - 1\,]$, when $h_f > a_f$, or by $[\,l_f + 1, h_f\,]$, when
$l_f < a_f$. There are at most $2m$ of them; each is around $x_0$ and lies strictly in $J$.

\begin{lemma}[Spans]\label{lem:app-en-hull}
Let $b$ be a cell vector and $J$ a box around $x_0$.
\begin{enumerate}[label=\textup{(\roman*)},nosep]
\item The span $\enspan{b}$ is a box around $x_0$, $b$ lies in it, and $\enspan{b}$ lies in every box
  around $x_0$ in which $b$ lies.
\item $\enspan{b} = J$ if and only if $J$ is one-sided and $b = \far(J)$.
\end{enumerate}
\end{lemma}

\begin{proof}
(i) Both $a_f$ and $b_f$ are in $[\,\min(a_f, b_f), \max(a_f, b_f)\,]$. If $I$ is around $x_0$
and $b \in I$, the interval $I(f)$ contains $a_f$ and $b_f$, hence every index between
them. (ii) $\enspan{b} = J$ says that $\{a_f, b_f\} = \{l_f, h_f\}$ for every $f$. This holds if
and only if $a_f$ is one of $l_f$, $h_f$ and $b_f = l_f + h_f - a_f$ is the other one, or the
same one when $l_f = h_f$.
\end{proof}

\begin{lemma}[Shrinkings]\label{lem:app-en-shrink}
Let $J$ be a box around $x_0$ and $L$ a set of boxes.
\begin{enumerate}[label=\textup{(\roman*)},nosep]
\item Every box around $x_0$ that lies strictly in $J$ lies in a shrinking of $J$.
\item $J$ is critical for $L$ if and only if no member of $L$ contains $J$ and every shrinking of
  $J$ lies in a member of $L$.
\item If no member of $L$ contains $J$, some box that is critical for $L$ lies in $J$.
\end{enumerate}
\end{lemma}

\begin{proof}
(i) Let $J' \sqsubseteq J$ be around $x_0$, with $J'(f) = [\,l'_f, h'_f\,]$ and $J' \neq J$. On
some feature $l'_f > l_f$ or $h'_f < h_f$. In the first case $l_f < l'_f \le a_f$, so the
shrinking with $[\,l_f + 1, h_f\,]$ on $f$ exists and contains $J'$; the second case is
symmetric. (ii) The shrinkings are boxes around $x_0$ that lie strictly in $J$, so they lie in members
of $L$ when $J$ is critical; the converse is (i). (iii) Start from $J$. As long as some shrinking of the box held
lies in no member of $L$, replace the box by it. A replacement removes one cell from one interval,
so there are at most $\sum_f (h_f - l_f)$ of them. The last box is around $x_0$, lies in $J$ and
in no member of $L$, and all its shrinkings lie in members of $L$: it is critical by (ii).
\end{proof}

\begin{lemma}[Critical boxes]\label{lem:en-critical}
Let the vote be any function of the cells, let $L$ be a finite set of reasons for $x_0$, and let
$J$, with $J(f) = [\,l_f, h_f\,]$, be a box that contains $x_0$ and is critical for $L$, with
the far corner $\far(J)$.
\begin{enumerate}[label=\textup{(\roman*)},nosep]
\item Every cell vector in $J$ other than $\far(J)$ lies in a member of $L$, and so has the class
  $c^*$.
\item If $l_f < a_f < h_f$ for some feature $f$, so that $J$ extends on both sides of the sample,
  then $\far(J)$ too lies in a member of $L$, and $J$ is a reason.
\item Otherwise $\far(J)$ is the corner of $J$ opposite to the sample, it lies in no member of
  $L$, and $J$ is a reason if and only if $\far(J)$ has the class $c^*$.
\end{enumerate}
In both cases $J$ is a reason if and only if $\far(J)$ has the class $c^*$, and in case~(ii) no
evaluation is needed. Criticality for $L$ is decided with at most $(2m+1)\,|L|$ tests of
containment.
\end{lemma}

\begin{proof}
Let $b$ be a cell vector in $J$. By Lemma~\ref{lem:app-en-hull}(i), $\enspan{b}$ is a box around
$x_0$ that lies in $J$. If $\enspan{b} \neq J$, then $\enspan{b}$ lies strictly in $J$, which is
critical: some member $R$ of $L$ contains $\enspan{b}$, hence $b$, and $\TE(b) = c^*$
by~\eqref{eq:app-en-cells}, because $R$ is a reason. By Lemma~\ref{lem:app-en-hull}(ii),
$\enspan{b} = J$ only when $J$ is one-sided and $b = \far(J)$. This proves (i). If $J$ is
two-sided, no cell vector in $J$ has the span $J$, so every cell vector in $J$, the far corner
included, lies in a member of $L$ and has the class $c^*$: $J$ is a reason
by~\eqref{eq:app-en-cells}, which is (ii). Let $J$ be one-sided, so that $\enspan{\far(J)} = J$,
and $\far(J)$ is the corner of $J$ opposite to the sample. A member of $L$ that contained
$\far(J)$ would be a box around $x_0$, because it is a reason, and would contain $J$ by
Lemma~\ref{lem:app-en-hull}(i); but no member of $L$ contains $J$. All the other cell vectors in
$J$ have the class $c^*$, so by~\eqref{eq:app-en-cells} $J$ is a reason if and only if
$\TE(\far(J)) = c^*$, which is (iii). In case (ii) the far corner has the class $c^*$ and $J$ is a
reason, so the equivalence holds in both cases. The last claim is
Lemma~\ref{lem:app-en-shrink}(ii): one test for each member of $L$ on $J$ and on each of its at
most $2m$ shrinkings.
\end{proof}

Item~(i) unfolds the definition of a border. The test of a border element by one evaluation of
the ensemble, or by none, is ours, to our knowledge. With one threshold per feature it is an
elementary fact on minimal hitting sets; for sets of features it fails when a feature has more
than two cells (Remark~\ref{rem:app-en-hyp}).

\begin{remark}[The hypotheses]\label{rem:app-en-hyp}
The members of $L$ must be reasons. Take one feature with the cells $0, \dots, 3$ and the classes
$c^*, c^*, c, c^*$ with $c \neq c^*$, the sample in the cell $0$, and $L = \{[0,1], [0,2]\}$.
The only critical box is $[0,3]$, its far corner is the cell vector $(3)$, of class $c^*$, and it
is not a reason. The box must be critical, and not only outside the members of $L$: in the same example
with $L$ empty, $[0,3]$ lies in no member and is not critical. Maximality of the members is not
needed, and $L$ may be empty: then $I_0$ is the only critical box, and its far corner is the cell
vector of $x_0$. Case (ii) occurs. In
Example~\ref{ex:rea-running}, for $z_0$ and the two reasons $[0,0] \times [0,1]$ and
$[0,0] \times [1,2]$, the box $R_1 = [0,0] \times [0,2]$ is critical and extends on both sides of
$z_0$ on the second feature: the two reasons cover it together, and no evaluation is needed.
With one threshold per feature every box around $x_0$ is one-sided. A box is then the set of
the features that it frees, a reason is a set whose complement is sufficient
(Section~\ref{sec:dic}), and the far corner of a box changes exactly the features that it frees.
A box that is critical for $L$ frees a minimal set of features that meets the complement of
every member, that is, a minimal hitting set of the known sufficient sets: this is the elementary
fact mentioned above, that such a set is tested by changing exactly its features. For sets of features over features with more
cells there is no such test: when a feature with the cells $0, 1, 2$ is freed and the sample is
in the cell $0$, two cells are new, and the known reasons say nothing of either.
\end{remark}

\subsubsection{A complete list}\label{sec:app-en-complete}

\begin{proposition}[A maximal reason outside a list]\label{prop:app-en-char}
Let the vote be any function of the cells, and let $L$ be a finite set of reasons for $x_0$. The
following are equivalent:
\begin{enumerate}[label=\textup{(\roman*)},nosep]
\item $x_0$ has a maximal reason that is not in $L$;
\item some reason for $x_0$ lies in no member of $L$;
\item some box that is critical for $L$ has a far corner of the class $c^*$.
\end{enumerate}
Every box as in \textup{(iii)} is a reason for $x_0$ that lies in no member of $L$.
\end{proposition}

\begin{proof}
(iii) implies (ii): a critical box lies in no member of $L$, and by
Lemma~\ref{lem:en-critical} it is a reason when its far corner has the class $c^*$. (ii) implies
(i): a reason $J$ in no member of $L$ lies in a maximal reason, since the boxes are finitely
many, and that maximal reason is not in $L$. (i) implies (iii): let $R$ be a maximal reason that
is not in $L$. No member of $L$ contains $R$, because a member is a reason, and a reason that
contains $R$ is $R$. By Lemma~\ref{lem:app-en-shrink}(iii) some box $J$ that is critical for $L$
lies in $R$. It is a reason by Proposition~\ref{prop:rea-down}, so its far corner has the class
$c^*$ by~\eqref{eq:app-en-cells}.
\end{proof}

\begin{corollary}[The verification theorem, on boxes]\label{cor:app-en-char}
Let the vote be any function of the cells and let $L$ be a finite set of boxes. Then
$L = \mathrm{Max}$ if and only if \textup{(a)}~every member of $L$ is a reason for $x_0$,
\textup{(b)}~no member of $L$ contains another member, and \textup{(c)}~no box that is critical
for $L$ has a far corner of the class $c^*$.
\end{corollary}

\begin{proof}
Let $L = \mathrm{Max}$. Then (a) holds, (b) holds because a maximal reason lies in no other
reason, and condition (i) of Proposition~\ref{prop:app-en-char} fails, so its condition (iii)
fails: this is (c). Conversely assume (a), (b) and (c). By (a), Proposition~\ref{prop:app-en-char}
applies, and by (c) every maximal reason is in $L$. A member $R$ of $L$ is a reason by (a), so it
lies in a maximal reason, which is in $L$ and is $R$ by (b). So $L = \mathrm{Max}$.
\end{proof}

Without the lemma, (c) reads ``no box that is critical for $L$ is a reason'', and
Corollary~\ref{cor:app-en-char} is the verification theorem of
\citet[Theorem~4]{mannilaToivonen1997} on the boxes around $x_0$: a set is the theory exactly
when the predicate holds on its positive border and fails on its negative border. That some
element of the negative border of an incomplete list satisfies the predicate, which is ``(i)
implies (iii)'' of Proposition~\ref{prop:app-en-char} before the far corner is looked at, is a lemma of \citet{gunopulosEtAl2003} for
families of sets. For a predicate that is tested in \coNP, as ``is a reason'' is by
Theorem~\ref{thm:cx-verify}, that form of (c) has a universal quantifier over the critical boxes
and an existential one over their points: it gives only that the complete lists are recognised
in $\PiTwo$, and that another maximal reason is found in $\SigmaTwo$. The lemma replaces the
inner quantifier by one evaluation.

\begin{corollary}[The negative border]\label{cor:app-en-minnon}
A box $J$ is a minimal non-reason if and only if $J = \enspan{b}$ for a cell vector $b$ with
$\TE(b) \neq c^*$ such that every other cell vector in $\enspan{b}$ has the class $c^*$. Then $J$ is
one-sided and $b = \far(J)$.
\end{corollary}

\begin{proof}
A box around $x_0$ is a reason exactly when it lies in a member of $\mathrm{Max}$, so the minimal
non-reasons are the boxes critical for $\mathrm{Max}$, and none of them is a reason. Let $J$ be
one. By Lemma~\ref{lem:en-critical}, $J$ is one-sided, $\TE(\far(J)) \neq c^*$, the other cell
vectors in $J$ have the class $c^*$, and $J = \enspan{\far(J)}$ by Lemma~\ref{lem:app-en-hull}(ii).
Conversely let $b$ be as in the statement. Then $\enspan{b}$ is not a reason. If a box around $x_0$
lies strictly in $\enspan{b}$, then $b$ does not lie in it, by Lemma~\ref{lem:app-en-hull}(i),
so it is a reason by~\eqref{eq:app-en-cells}.
\end{proof}

So a minimal non-reason is spanned by the sample and by one cell vector of another class that is
nearest in the sense of the statement. In Example~\ref{ex:rea-running} five cell vectors have the
class B; three of them are far corners for $z_0$, whose minimal non-reasons are
$[0,1] \times [0,1]$, $[0,1] \times [1,2]$ and $[0,2] \times [1,1]$, and the spans of the other
two contain one of these. With one threshold per feature a minimal non-reason frees a minimal set
of features whose change can change the class, which is a contrastive explanation
\citep{ignatievEtAl2021}.

\begin{remark}[The second half of maximality]\label{rem:app-en-second}
When $L = \mathrm{Max}$, a point of another class in every extension by one cell of every member
is computed from $L$ alone, with tests of containment. Let $J$ be an extension by one cell of
$R \in L$. No member of $L$ contains $J$, by (b) of Corollary~\ref{cor:app-en-char}. By
Lemma~\ref{lem:app-en-shrink}(iii), whose
procedure only tests containment, some box $K$ that is critical for $L$ lies in $J$; by
Corollary~\ref{cor:app-en-minnon}, $\far(K)$ lies in $J$ and has a class other than $c^*$.
This is the sense in which conditions (a), (b) and (c) imply the existential half of the
maximality of every member.
\end{remark}

\subsubsection{The reduction}\label{sec:app-en-rails}

The lower bounds of Theorems~\ref{thm:en-complete} and~\ref{thm:en-another} on lists of maximal
reasons come from one forest. Take an
instance of \MaxTwoSat{} (Problem~\ref{prob:app-cx-max2sat}), with the clauses
$\gamma_1, \dots, \gamma_r$ over the variables $u_1, \dots, u_s$ and the integer $\beta$.
An assignment \emph{falsifies} a clause if it makes all its literals false, and $\fal(\alpha)$ is
the number of the clauses that $\alpha$ falsifies. With $q = r - \beta + 1$, so that
$1 \le q \le r$, an assignment satisfies at least $\beta$ clauses if and only if
$\fal(\alpha) < q$. We assume $s \ge 2$: a variable that occurs in no clause can be added, and
the answer does not change. In a clause a repeated literal is written once, and a clause with a
variable and its negation, which no assignment falsifies, is called tautological.

\runin{The forest.} There are two classes and $2s$ features: the two \emph{rails} $p_j$ and $n_j$ of each variable
$u_j$. Every test is of the form $(f, \frac12)$, and a feature $f$ is \emph{high} at a point
$x$ if $x_f > \frac12$. Every leaf is one-hot, with $e_1$ or $e_2$: a leaf of the class~1 or of
the class~2. The trees are the following.
\begin{itemize}[nosep]
\item $A_j$: the root tests $p_j$; on the right there is a leaf of the class~2, and on the left
  a node that tests $n_j$, with a leaf of the class~2 on the right and one of the class~1 on the
  left. It votes for the class~2 when some rail of $u_j$ is high.
\item $D_j$: the root tests $p_j$; on the left there is a leaf of the class~1, and on the right
  a node that tests $n_j$, with a leaf of the class~1 on the left and one of the class~2 on the
  right. It votes for the class~2 when both rails of $u_j$ are high.
\item $C_i$: if $\gamma_i$ is tautological, a single leaf of the class~1. Otherwise a chain with
  one node for each literal of $\gamma_i$: the node of a literal over $u_j$ tests $p_j$; on the
  side where the literal is true, the right one for $u_j$ and the left one for $\neg u_j$, there
  is a leaf of the class~1, and on the other side the next node, or a leaf of the class~2 after
  the last node.
\end{itemize}
Let $t = sq + r$. The forest has $t$ copies of $A_j$ and $q$ copies of $D_j$ for every $j$, the
trees $C_1, \dots, C_r$, and $t(s-1) + 2q - 1$ trees without tests that vote for the class~1: in
all $n = 2(st + q) - 1$ trees, since $sq + r = t$. Every tree has at most two internal nodes,
every feature has exactly the threshold $\frac12$, and every leaf is reached by some point,
because the tests of a tree are on different features. The forest is computed in polynomial
time: $n = O(s^2 r)$.

\runin{The vote.} For a point $x$, let $P(x)$ be the number of the variables with a high rail, $B(x)$ the number
of those with both rails high, and $\rho_x$ the assignment that makes $u_j$ true exactly when
$p_j$ is high. A point follows the chain $C_i$ as long as $\rho_x$ makes the literals false, so
$C_i$ votes for the class~2 exactly when $\rho_x$ falsifies $\gamma_i$. Hence the number of the
votes for the class~2 is
\[
N_2(x) = t\,P(x) + Q(x), \qquad Q(x) = q\,B(x) + \fal(\rho_x), \qquad 0 \le Q(x) \le sq + r = t .
\]
The number of the trees is odd, so no point is tied, and the class of $x$ is~2 exactly when
$N_2(x) \ge st + q$. If $P(x) \le s - 1$, then $N_2(x) \le st$. If $P(x) = s$, then
$N_2(x) = st + Q(x)$, and $Q(x) \ge q$ exactly when $B(x) \ge 1$ or $\fal(\rho_x) \ge q$. So,
under the hard vote,
\begin{equation}\label{eq:app-en-vote}
RF_{\mathrm{hard}}(x) = 2 \iff P(x) = s \ \text{ and } \ \bigl( B(x) \ge 1 \ \text{ or } \ \fal(\rho_x) \ge q \bigr).
\end{equation}

\runin{The boxes.} Let $x_0 = (0, \dots, 0)$. No feature is high at $x_0$ and $s \ge 1$, so $c^* = 1$
by~\eqref{eq:app-en-vote}. Every feature has two cells and $x_0$ is in the first: a box around
$x_0$ is the box $I_F$ that frees the features of a set $F$ and keeps the others low (in the $I_S$ of Section~\ref{sec:dic}, $S$ is the set of the features kept), and
$I_F \sqsubseteq I_{F'}$ exactly when $F \subseteq F'$. A point is in $I_F$ exactly when the set
$\hi(x)$ of its high features is contained in $F$, and every set of features is $\hi(x)$ for
some point. The extensions of $I_F$ by one cell are the boxes $I_{F \cup \{f\}}$ with
$f \notin F$. Let $G_j = I_{F_j}$, where $F_j$ has all the features but $p_j$ and $n_j$. For an
assignment $\alpha$, let $F_\alpha$ have $p_j$ when $\alpha$ makes $u_j$ true and $n_j$ when it
makes $u_j$ false, one rail for each variable, and let $I_\alpha = I_{F_\alpha}$.

\begin{lemma}[The forest of the rails]\label{lem:app-en-rails}
Under the hard vote, under the soft vote and for the boosted trees of
Lemma~\ref{lem:app-ens-transfer}\textup{(ii)}:
\begin{enumerate}[label=\textup{(\roman*)},nosep]
\item every $G_j$ is a maximal reason for $x_0$;
\item $I_\alpha$ is a reason for $x_0$ if and only if $\fal(\alpha) < q$, and then it is a maximal
  reason;
\item a box $I_F$ is a reason for $x_0$ if and only if $F$ has no rail of some variable, or
  $F = F_\alpha$ for an assignment $\alpha$ with $\fal(\alpha) < q$;
\item the maximal reasons for $x_0$ are $G_1, \dots, G_s$ and the boxes $I_\alpha$ of the
  assignments $\alpha$ that satisfy at least $\beta$ clauses, and these boxes are pairwise
  different.
\end{enumerate}
\end{lemma}

\begin{proof}
It is enough to argue under the hard vote, by Lemma~\ref{lem:app-ens-transfer}.

(i) At a point of $G_j$ both rails of $u_j$ are low, so $P(x) \le s - 1$ and the class is~1
by~\eqref{eq:app-en-vote}: $G_j$ is a reason. Its extensions by one cell free $p_j$ or $n_j$.
At the point whose high features are those of $F_j$ and $p_j$, every variable has a high rail,
and a variable other than $u_j$, which exists because $s \ge 2$, has both rails high: the class
is~2. The same holds with $n_j$. So $G_j$ is maximal by Definition~\ref{def:rea-maximal}.

(ii) Let $x$ be a point of $I_\alpha$. If $\hi(x) \neq F_\alpha$, some rail of $F_\alpha$ is low
at $x$, and the other rail of its variable is not in $F_\alpha$: that variable has no high rail,
and the class is~1. If $\hi(x) = F_\alpha$, then $P(x) = s$, $B(x) = 0$ and $\rho_x = \alpha$, so
the class is~2 exactly when $\fal(\alpha) \ge q$; and such a point exists. An extension of
$I_\alpha$ by one cell frees the second rail of a variable, and the point whose high features
are all the free ones has $P = s$ and $B \ge 1$. So a reason $I_\alpha$ is maximal.

(iii) If $F$ has no rail of $u_j$, then $I_F \sqsubseteq G_j$ is a reason by (i). Otherwise $F$
has a rail of every variable. If it has both rails of one, the point with $\hi(x) = F$ has
$P = s$ and $B \ge 1$, and $I_F$ is not a reason. If it has exactly one rail of each, then
$F = F_\alpha$ for the assignment that makes $u_j$ true when $p_j \in F$, and (ii) applies.

(iv) By (iii) a maximal reason lies in some $G_j$, and is $G_j$, or it is an $I_\alpha$ with
$\fal(\alpha) < q$; these are maximal reasons by (i) and (ii). The set $F_j$ lacks both rails of
$u_j$ and of no other variable, a set $F_\alpha$ has a rail of every variable, and $F_\alpha$
determines $\alpha$.
\end{proof}

The construction with two elements for each variable, and with the list of the sets that have everything but
one pair, is in the proof of a theorem of \citet{lawlerEtAl1980}: unless $\PTIME = \NP$, the
maximal independent sets of an independence system given by a test cannot all be generated in a
time polynomial in the size of the ground set and in their number. It is also in the proof of
the theorem of \citet{marquesSilvaEtAl2021} that it is \NP-complete to decide whether a monotonic
classifier with $N$ features has $\lfloor N/2 \rfloor + 1$ abductive explanations, by a
reduction from the satisfiability of the formulas in which no literal occurs in every clause.
That hypothesis makes their listed explanations minimal; in the system of Lawler et al.\ the
listed sets are maximal under the same condition, which their theorem does not need. The same
pattern gives the \NP-completeness of deciding whether a negated atom has one more abductive
explanation from a propositional Horn theory \citep{eiterMakino2003}. Here the trees $D_j$ and
the hypothesis $s \ge 2$, which costs nothing, make the listed boxes maximal reasons for every
instance, and make the other maximal reasons correspond one to one to the assignments that satisfy at least $\beta$ clauses. This, the
forest itself, and the two memberships below are what we add.

\subsubsection{Deciding that a list is complete}\label{sec:app-en-proofs}

\begin{theorem}[A complete list]\label{thm:en-complete}
For the three kinds of ensemble, with any number of classes, it is \coNP-complete to decide, given
an ensemble, a sample $x_0$ and a list $L$ of boxes, whether $L$ is the set of the maximal reasons
for $x_0$. It is \coNP-hard already when $L$ is the free box $I_{\mathrm{lib}}$ alone, and already
when every member of $L$ is a maximal reason for $x_0$.
\end{theorem}

\begin{proof}
\runin{Membership.} By Corollary~\ref{cor:app-en-char}, a list $L$ is not the set of the
maximal reasons for $x_0$ if and only if (a), (b) or (c) fails. A nondeterministic machine
guesses and checks one of the following: a member of $L$ that does not contain $x_0$, or a member
with a cell vector in it of a class other than $c^*$; two different members, one contained in
the other; a box around $x_0$ that is critical for $L$, with a far corner of the class $c^*$. Each
check takes a time polynomial in the size of the ensemble and of the list: the classes of two
cell vectors, and at most $(2m+1)\,|L|$ tests of containment (Lemma~\ref{lem:app-en-shrink}(ii),
which asks nothing of $L$). Some guess succeeds if and only if one of the three conditions
fails. So the complement is in \NP, with no promise on the list; the kind of the ensemble and the
number of the classes enter only in the evaluation of the vote.

\runin{Hardness for one box.} If $I_{\mathrm{lib}}$ is a reason for $x_0$, it is the only maximal
reason, because it contains every box; if it is not, it is not a maximal reason. So the list of
$I_{\mathrm{lib}}$ alone is complete exactly when $I_{\mathrm{lib}}$ is a reason, and the lower
bound of Theorem~\ref{thm:cx-verify}, whose instances have the box $I_{\mathrm{lib}}$, applies
with its restrictions.

\runin{Hardness on lists of maximal reasons.} Map an instance of \MaxTwoSat{}, with a second
variable added if it has only one, to the forest of Section~\ref{sec:app-en-rails}, the sample
$x_0 = (0, \dots, 0)$ and the list $(G_1, \dots, G_s)$. By Lemma~\ref{lem:app-en-rails}(i) the
members of the list are maximal reasons, and by (iv) the list is complete if and only if no
assignment satisfies $\beta$ clauses. So \MaxTwoSat{} reduces to the complement of the problem,
on instances with two classes, one threshold per feature and at most two internal nodes per
tree, for the three kinds of ensemble.
\end{proof}

A \emph{promise problem} has a set of instances, those that keep the promise, and a question. It
is in \NP{} if a nondeterministic polynomial-time algorithm answers the question on every
instance that keeps the promise, and \NP-hard if an \NP-hard language reduces to it by a
polynomial-time many-one reduction all of whose outputs keep the promise.

\begin{theorem}[Another maximal reason]\label{thm:en-another}
For the three kinds of ensemble, this promise problem is \NP-complete: given an ensemble,
a sample $x_0$ and a list $L$, promised to consist of maximal reasons for $x_0$, decide whether
$x_0$ has a maximal reason outside $L$. Like the two of Theorem~\ref{thm:en-complete}, its lower
bound holds with two classes, at most one threshold per feature and at most two internal nodes
per tree.
\end{theorem}

\begin{proof}
\runin{Membership.} The algorithm guesses a box $J$ around $x_0$ and accepts if $J$ is critical
for $L$ and $\TE(\far(J)) = c^*$. By Proposition~\ref{prop:app-en-char}, on every list of
reasons for $x_0$, maximal or not, it accepts exactly when $x_0$ has a maximal reason that is
not in $L$.

\runin{Hardness.} The reduction of the proof of Theorem~\ref{thm:en-complete} maps
\MaxTwoSat{} to this problem: all its outputs keep the promise, by
Lemma~\ref{lem:app-en-rails}(i), and $x_0$ has a maximal reason outside the list exactly when
some assignment satisfies $\beta$ clauses.
\end{proof}

On the instances of the reduction the boxes that are
critical for the list are the $2^s$ boxes $I_\alpha$, because a minimal set of rails that meets
every pair has one rail of each; the far corner of $I_\alpha$ is the assignment $\alpha$ written
on the rails, and a witness of the membership is an assignment that satisfies $\beta$ clauses.
By Lemma~\ref{lem:app-en-rails}(iii) a reason is verified there in polynomial time, and the
first $s$ maximal reasons do not depend on the clauses. So the hardness is neither that of
verifying a reason nor that of finding a first maximal reason: it is that of deciding that a
list is over, when the negative border is exponentially larger than the list.

Recognising one maximal reason is $\DP$-complete (Theorem~\ref{thm:cx-recognise}), and the
completeness of a list is in \coNP. This is not a contradiction. The list is part of the instance,
and it can be exponentially longer than the ensemble. And the existential half of maximality, a
point of another class in each extension by one cell, is not guessed for a complete list: the
conditions (a), (b) and (c) of Corollary~\ref{cor:app-en-char} are universal and imply it
(Remark~\ref{rem:app-en-second}). Nor is either problem a special case of the other: to
decide with an algorithm for complete lists whether one box is a maximal reason, one would have to
write down all the others, which can be exponentially many; and a list need not be complete when each
of its members is a maximal reason. So, unless $\NP = \coNP$, the completeness of a list lies
in a class that does not contain the recognition of one maximal reason. For verification this
means that a list with a missing maximal reason has a short refutation, one box and one
evaluation of the ensemble, while a complete list has no short proof of its completeness, unless
$\NP = \coNP$.

\subsubsection{Incremental enumeration}\label{sec:app-en-incp}

\begin{theorem}[Incremental enumeration]\label{thm:en-incp}
For the three kinds of ensemble, a deterministic machine with an oracle for one language of \NP{}
outputs every maximal reason for $x_0$ once and halts, with at most $2M + 1$ calls for each
output and one more. A call costs one step besides writing its question, and the $i$-th output
comes within a time polynomial in $i$ and in the size of the input: incremental polynomial time
\citep{johnsonEtAl1988}.
\end{theorem}

\runin{The machine and its oracle.} The machine is a Turing machine that writes its questions on an oracle tape. We count the calls, the
size of the questions and the time spent outside the calls. The oracle language is the disjoint
union of two languages of \NP{}.
\begin{itemize}[nosep]
\item $\NonReasonL$ is the set of the triples $(E, x_0, K)$ in which $K$ is a box around $x_0$
  and some cell vector in $K$ has a class other than $\TE(x_0)$. A witness is the cell vector.
\item $\SeedL$ is the set of the tuples $(E, x_0, L, \rho)$, with $L$ a list of boxes and $\rho$
  a range of indices for each of the $2m$ ends $l_f$, $h_f$, such that some box $J$ around $x_0$
  with its ends in the ranges of $\rho$ is critical for $L$ and has $\TE(\far(J)) = \TE(x_0)$. A
  witness is $J$: criticality is decided by Lemma~\ref{lem:app-en-shrink}(ii), for any list.
\end{itemize}

\begin{algorithm}[tb]
\caption{\Enum: the maximal reasons for $x_0$ in the ensemble $E$, with an oracle for $\SeedL$ and $\NonReasonL$}\label{alg:app-en-enum}
\begin{algorithmic}[1]
\State $L \gets$ the empty list
\Loop
    \State $\rho \gets$ the full ranges: $[\,0, a_f\,]$ for $l_f$ and $[\,a_f, m_f\,]$ for $h_f$, for every feature $f$
    \If{$(E, x_0, L, \rho) \notin \SeedL$} \Comment{one call}
        \State \textbf{halt}
    \EndIf
    \For{each of the $2m$ ranges of $\rho$, in turn} \Comment{at most $M$ calls in all}
        \While{the range $[\,u, v\,]$ has more than one value}
            \State $w \gets \lfloor (u + v)/2 \rfloor$; replace the range by $[\,u, w\,]$
            \If{$(E, x_0, L, \rho) \notin \SeedL$}
                \State replace the range by $[\,w + 1, v\,]$
            \EndIf
        \EndWhile
    \EndFor
    \State $J \gets$ the box whose ends are the values left in $\rho$ \Comment{the seed}
    \State $R \gets \Widen(J)$, with every test asked to $\NonReasonL$ \Comment{at most $M$ calls}
    \State output $R$, and append it to $L$
\EndLoop
\end{algorithmic}
\end{algorithm}

\begin{proof}[Proof of Theorem~\ref{thm:en-incp}]
The machine runs \Enum{} (Algorithm~\ref{alg:app-en-enum}). We show by induction that at the
beginning of every round of the loop the members of $L$ are pairwise different maximal reasons
for $x_0$.

\runin{The first call of a round.} Every box around $x_0$ has its ends in the full ranges. The
members of $L$ are reasons, so by Proposition~\ref{prop:app-en-char} the answer is yes exactly
when $x_0$ has a maximal reason that is not in $L$. If the answer is no, $L = \mathrm{Max}$, and
every maximal reason has been output once.

\runin{The seed.} During the search the tuple $(E, x_0, L, \rho)$ stays in $\SeedL$: when the
lower half of a range loses every witness, all the witnesses of the old range have that end in
the upper half. At the end each range has one value, so the box $J$ with these ends is itself a
witness: it is critical for $L$, and its far corner has the class $c^*$. By
Lemma~\ref{lem:en-critical} it is a reason, and it lies in no member of $L$. A range of $k + 1$
values is halved at most $\lceil \log_2 (k+1) \rceil \le k$ times, and the ranges of $l_f$ and $h_f$ have
$a_f + 1$ and $m_f - a_f + 1$ values: the search makes at most $\sum_f m_f = M$ calls.

\runin{The output.} By Theorem~\ref{thm:cx-find}, $\Widen(J)$ returns a maximal reason $R$ that
contains $J$, after at most $M$ calls. It is not in $L$, because $J$ lies in no member of $L$.
So the round outputs a maximal reason that was not output before, with at most
$1 + M + M$ calls, and the claim holds at the next round.

\runin{The count.} $\mathrm{Max}$ is finite, so there are $|\mathrm{Max}|$ rounds with an output
and one last round of one call: at most $|\mathrm{Max}|\,(2M + 1) + 1$ calls, whatever the
number of the minimal non-reasons. After $i$ outputs a question for a seed consists of $E$,
$x_0$, the $i$ boxes of $L$ and $4m$ indices, and a question of \Widen{} of $E$, $x_0$ and one
box: their size is $O((i + 1)\,|E|)$. Between the $i$-th output and the next one the machine
writes at most $2M + 1$ questions and updates $\rho$ and the box of \Widen: this takes a time
at most $p(|E|)\,(i + 1)$ for a polynomial $p$. So the $i$-th output comes within a time
$O(p(|E|)\, i^2)$. The kind of the ensemble enters only in the evaluations that put the two
languages in \NP.
\end{proof}

\begin{remark}[The count is attained, and what is not claimed]\label{rem:app-en-delay}
Let the ensemble have $m$ trees, the $f$-th with the single test $(f, \frac12)$ and two leaves of
the same class, and let $x_0 = (0, \dots, 0)$. Then $M = m$, every box is a reason, and the first
round makes $2M + 1$ calls: one, then $M$ for the seed $I_0$, then $M$ accepted calls of \Widen,
which returns $I_{\mathrm{lib}}$. The theorem gives incremental polynomial time, and not polynomial
delay, that is, a time polynomial in $|E|$ between two outputs: the questions for a seed carry the list, and writing them takes a time that grows with the
number of the outputs. In the machine model of \citet{creignouEtAl2019}, where the input of an
oracle call is kept between two calls, the list is extended by one box after each output and is
never written again; there the same algorithm has polynomial delay, by the argument that they
give for the enumeration of the minimal models of a formula. Whether polynomial delay is possible
with questions of a size polynomial in $|E|$, we do not know. The theorem is a statement of
complexity, not a proposal for an implementation: each question for a seed is an instance of a
problem that is \NP-hard by Theorem~\ref{thm:en-another}.
\end{remark}

\begin{remark}[Seeds on both sides of the sample]\label{rem:app-en-twosided}
Case (ii) of Lemma~\ref{lem:en-critical} is needed, also for lists of maximal reasons. Take two
features with two thresholds each, the sample with the cell vector $(1,1)$, and let $(0,0)$ and
$(2,2)$ be the only cell vectors of another class. There are four maximal reasons: the central
row, the central column, and the two squares of four cell vectors that avoid $(0,0)$ and
$(2,2)$. When
$L$ consists of the two squares, four boxes are critical for $L$: the two squares that reach
$(0,0)$ or $(2,2)$, which are one-sided and are not reasons, and the central row and the central
column, which extend on both sides of the sample and are the two maximal reasons that $L$ lacks.
Each of them is covered by the two squares together and lies in neither. So this list has no seed
among the one-sided boxes, and it is not complete.
\end{remark}

The scheme of \Enum{} is classical. One question on what was found so far, a witness fixed one
coordinate at a time, and a greedy completion are in the proof of the theorem of
\citet{lawlerEtAl1980} that generates the maximal independent sets together with the minimal
dependent ones, one at each step, by questions of satisfiability. They are the equivalence
queries and the membership queries by which \citet{angluin1988} learns a monotone formula in
disjunctive normal form, and the two steps of Dualize and Advance \citep{gunopulosEtAl2003},
with its enumeration of a negative border replaced by one question. What is specific to reasons
is that the question for a seed is in \NP, although ``is a reason'' is tested in \coNP: this is
Lemma~\ref{lem:en-critical}.

\subsubsection{Without an oracle, and counting}\label{sec:app-en-count}

\begin{proposition}[Without an oracle]\label{prop:en-without}
Unless $\PTIME = \NP$, no algorithm without an oracle lists the maximal reasons of every sample in a
time polynomial in the sizes of its input and of its output, even on the forests of
Section~\ref{sec:app-en-rails}, where verifying a reason is polynomial and $s$ maximal reasons are
known in advance.
\end{proposition}

\begin{proof}
Let an algorithm list the maximal reasons of every sample within $p(|E| + |y|)$ steps, where $y$
is its output and $p$ a polynomial, and let the polynomial $c(|E|)$ bound the size of one box.
On a forest of Section~\ref{sec:app-en-rails}, run the algorithm for $p(|E| + s\,c(|E|))$ steps, and answer
that no assignment satisfies $\beta$ clauses exactly when it has halted with $s$ boxes. By
Lemma~\ref{lem:app-en-rails}(iv) the answer is right, so \MaxTwoSat{} would be in $\PTIME$. This
is the argument of \citet{lawlerEtAl1980} for independence systems. An algorithm with polynomial
delay, or in incremental polynomial time, is polynomial in its output, so none exists without
an oracle unless $\PTIME = \NP$.
\end{proof}

An enumeration can also fail to be polynomial in its output because its first solution is hard to find; for
sufficient reasons under an arbitrary representation this is noted by
\citet{deColnetMarquis2022}. Here the first $s$ maximal reasons are known, and it is hard to know that
there are no others.

\begin{proof}[Proof of Proposition~\ref{prop:en-many}, item \textup{(iii)}]
A function is $\sharpP$-hard under polynomial-time Turing reductions if every function of
$\sharpP$ is computed in polynomial time with an oracle for it. Counting the satisfying
assignments of a formula $\gamma_1 \wedge \dots \wedge \gamma_r$ in which every $\gamma_i$ is
the disjunction of two variables is $\sharpP$-complete in this sense
\citep[Theorem~1, Problem~7]{valiant1979}. Let such a formula have $r \ge 1$ clauses over
$s \ge 2$ variables; with one variable, add a second one, which doubles the number. Build the
forest of Section~\ref{sec:app-en-rails} for its clauses and $\beta = r$, so that $q = 1$ and
$\fal(\alpha) < q$ says that $\alpha$ satisfies the formula. By
Lemma~\ref{lem:app-en-rails}(iv), $x_0$ has $s$ more maximal reasons than the formula has
satisfying assignments. So one call to an oracle that counts the maximal reasons, and one
subtraction, count the satisfying assignments. The forests have two classes, one threshold per
feature and at most two internal nodes per tree, and Lemma~\ref{lem:app-ens-transfer} gives the
other two kinds of ensemble.
\end{proof}

For abductive explanations, \citet{yuEtAl2024} note that when all the contrastive explanations
have two features the abductive ones are the minimal vertex covers of a graph, and prove that
the feature attribution computed from them is $\sharpP$-hard; the hardness above is of the same
kind, realised by a forest.

The enumeration of Theorem~\ref{thm:en-incp} asks questions of \NP{} about the ensemble and the
whole list. The tableau of Section~\ref{sec:tableau} asks about one box at a time.
\providecommand{\tabIlib}{I_{\mathrm{lib}}}
\providecommand{\tabup}{I^{\uparrow}}
\providecommand{\tabupp}{I^{\uparrow\prime}}
\providecommand{\tabprof}{\mathrm{prof}}
\providecommand{\tabH}{\mathcal{H}}
\providecommand{\tabK}{\mathcal{K}}
\providecommand{\tabrule}[1]{\textup{\textsc{#1}}}
\providecommand{\tabproc}[1]{\textup{\textsc{#1}}}
\providecommand{\TE}{\mathit{TE}}%
\providecommand{\tabbox}{\mathrm{box}}
\providecommand{\tabdep}{\mathrm{dep}}

\section{The tableau}\label{sec:tableau}

Section~\ref{sec:complexity} leaves an oracle inside a search: whether a box is a reason is a
$\coNP$-complete question (Theorem~\ref{thm:cx-verify}), and the maximal reasons can be
exponentially many (Proposition~\ref{prop:en-many}). How can all of them be found with an oracle
for that question alone, and what is
settled when the search ends? The answer is a tableau. It produces the whole answer to ``why $c^*$ at $x_0$?''
in the form of Section~\ref{sec:reasons}: all the boxes around the sample that cannot be widened
and inside which the class is always $c^*$, whatever values the features take. The ensemble, the sample
$x_0$ and its class $c^*$ are fixed; ``reason'' means reason for $x_0$, and $l_f(J)$ and $h_f(J)$
are the ends of $J(f)$.

\runin{Why a tableau.}
A box $J$ \emph{crosses} the threshold $\theta_{f,q}$ if $J(f)$ contains the cells $q-1$ and $q$,
that is, if $l_f(J) < q \le h_f(J)$; a box that contains $x_0$ is determined by the thresholds it
crosses. Take an atom for each of the $M$ thresholds, read ``the reason crosses this threshold''.
The procedure has the form of a tableau \citep{smullyan1968}: a tree of cases that grows by rules
and whose branches close under a condition. Its one branching rule, the \emph{split}, is a case
split on an atom, true on one side and false on the other. A node holds a partial valuation, given
by two boxes, an \emph{inner} box inside an \emph{outer} one: the thresholds that the inner box
crosses are true, those that the outer box does not cross are false, and the reasons that fit the
node lie between the two boxes. A branch closes when no reason fits it, or when its outer box is a
reason, the largest that fits. So this is a calculus for an enumeration problem, not a refutation
calculus for a logic: the result is read off the branches that close on a reason, and the side
conditions of the rules are semantic, decided by an oracle. As a search it belongs to a known
family: the searches with look-ahead that mine maximal sets \citep{bayardo1998} keep at a node,
for subsets, such a pair of a set taken and a set still allowed, and stop there when the larger
set is a solution. The calculus on corridors, and what is proved of it here and in
Section~\ref{sec:anytime}, are new to our knowledge.

\subsection{Corridors}\label{sec:tab-corridor}

\begin{definition}[Corridor]\label{def:tab-corridor}
A \emph{corridor} is a pair of boxes $(I, \tabup)$ with $I_0 \sqsubseteq I \sqsubseteq \tabup$: $I$
is its \emph{inner box} and $\tabup$ its \emph{outer box}. A box $R$ \emph{lies between} the two
boxes of the corridor if $I \sqsubseteq R \sqsubseteq \tabup$. The \emph{space} of the corridor is
the number of
the thresholds that $\tabup$ crosses and $I$ does not,
$\sum_{f} \bigl( (h_f(\tabup) - l_f(\tabup)) - (h_f(I) - l_f(I)) \bigr)$.
\end{definition}

\begin{proposition}[Reasons of a corridor]\label{prop:tab-corridor}\leavevmode
\begin{enumerate}[label=\textup{(\roman*)},nosep]
\item Every reason lies between the two boxes of $(I_0, \tabIlib)$, a corridor of space $M$.
\item If the inner box of a corridor is not a reason, no reason lies between its two boxes.
\item If the outer box of a corridor is a reason, every box that lies between its two boxes is a
      reason, and none of them but the outer box can be maximal.
\end{enumerate}
\end{proposition}

\begin{proof}
(i) A reason $R$ contains $x_0$, so $I_0(f) \subseteq R(f) \subseteq [0, m_f]$ for every feature
$f$. The box $I_0$ crosses no threshold and $\tabIlib$ crosses all of them. (ii) Let $R$ be a
reason with $I \sqsubseteq R$. Since $x_0 \in I$, the box $I$ is a reason, by
Proposition~\ref{prop:rea-down}. (iii) A box $R$ that lies between the two boxes of the corridor
contains $x_0$ and lies in $\tabup$, so it is a reason, by the same proposition; if $R \neq \tabup$, the reason $\tabup$
strictly contains it, and $R$ is not maximal.
\end{proof}

Items (ii) and (iii) are the two ways in which a branch closes.

\subsection{The oracle and its counterexamples}\label{sec:tab-oracle}

The tableau reads the tests of the trees, and it learns the classes only from an oracle. The \emph{profile} of a box $J$, which need not contain $x_0$, is the set of the leaves that its
points reach. In the tree $T_i$ it is $\tabprof_i(J) = \{\ell_i(x) : x \in J\}$, and over all
the trees it is $\tabprof(J) = \bigcup_{i} \tabprof_i(J)$. The profile is computed from the tests alone. A point \emph{reaches} a set of leaves if it reaches each of them.

\begin{definition}[Counterexample, oracle]\label{def:tab-oracle}
A \emph{counterexample} is a set $\kappa$ of leaves that some point reaches, such that every point
that reaches $\kappa$ has a class other than $c^*$. It \emph{lies in} a box $J$ if
$\kappa \subseteq \tabprof(J)$. The \emph{oracle} is asked whether a box $J$ that contains $x_0$
is a reason: it answers that $J$ is one, or it returns a counterexample that lies in $J$.
\end{definition}

A point \emph{arrives at} a node $w$ of a tree if the path that it follows from the root passes
through $w$; it reaches a leaf when it arrives at it. A leaf is \emph{below} a node if it is in
the subtree of that node. By Lemma~\ref{lem:rea-cells}, a point $x$ goes left at a test
$(f, \theta_{f,q})$ if $\mathrm{cell}_f(x) \le q - 1$, and right if $\mathrm{cell}_f(x) \ge q$.
Two boxes \emph{meet} if they have a point in common. Every box has a point, because no cell is
empty.

\begin{lemma}[The box of a node]\label{lem:app-tab-box}
Let $w$ be a node of a tree, internal or a leaf, at which some point arrives. The points that
arrive at $w$ are exactly the points of a box, written $\tabbox(w)$.
\end{lemma}

\begin{proof}
A point $x$ arrives at $w$ if and only if, at every node of the path from the root to $w$ other
than $w$, it goes to the side of the next node of the path. Each of these conditions has the form
$\mathrm{cell}_f(x) \le q - 1$ or $\mathrm{cell}_f(x) \ge q$, where $(f, \theta_{f,q})$ is the
test of the node. For each feature $f$, let $a_f$ be the largest $q$ among the conditions
$\mathrm{cell}_f(x) \ge q$ on $f$, or $0$ if there is none, and let $b_f$ be the smallest $q - 1$
among the conditions $\mathrm{cell}_f(x) \le q - 1$ on $f$, or $m_f$ if there is none. Then $x$
arrives at $w$ if and only if $a_f \le \mathrm{cell}_f(x) \le b_f$ for every $f$. Some point
arrives at $w$, so $0 \le a_f \le b_f \le m_f$ for every $f$: the intervals $[\,a_f, b_f\,]$
define a box, and its points are the points that arrive at $w$.
\end{proof}

Hence a leaf $\ell$ is in the profile of a box $J$ if and only if some point reaches $\ell$ and
$\tabbox(\ell)$ meets $J$. If $J \sqsubseteq J'$, then
$\tabprof_i(J) \subseteq \tabprof_i(J')$ for every tree $T_i$, because the points of $J$ are
points of $J'$. Every $\tabprof_i(J)$ has a leaf, because $J$ has a point.

\begin{lemma}[Boxes that meet two by two]\label{lem:app-tab-helly}
Let $J_1, \dots, J_r$ be boxes, $r \ge 1$, any two of which meet. Then some point belongs to all
of them.
\end{lemma}

\begin{proof}
Fix a feature $f$. For any two indices $a$ and $b$, equal or not, a point of both $J_a$ and $J_b$
has its cell on $f$ between $l_f(J_a)$ and $h_f(J_b)$; so $l_f(J_a) \le h_f(J_b)$ for all $a$ and
$b$. Let $k_f = \max_a l_f(J_a)$. Then $l_f(J_b) \le k_f \le h_f(J_b)$ for every $b$. A point with
its component on $f$ in the cell $C_{f,k_f}$, for every feature $f$, belongs to every $J_b$.
\end{proof}

\begin{lemma}[Leaves reached together]\label{lem:tab-geometry}
Let $S$ be a set of leaves that some point reaches, and let $J$ be a box. If every leaf of $S$ is
in the profile of $J$, then some point of $J$ reaches $S$.
\end{lemma}

\begin{proof}
Let $z$ be a point that reaches $S$. If $S$ is empty, every point of $J$ reaches it. Otherwise,
for every leaf $\ell$ of $S$ the box $\tabbox(\ell)$ is defined and contains $z$, so any two of
these boxes meet; and $\ell$ is in the profile of $J$, so $J$ and $\tabbox(\ell)$ meet. By
Lemma~\ref{lem:app-tab-helly}, applied to $J$ and to the boxes of the leaves of $S$, some point of
$J$ belongs to all of them: it reaches every leaf of $S$.
\end{proof}

\begin{lemma}[Counterexamples and reasons]\label{lem:tab-cex}
If a counterexample lies in a box, some point of the box has a class other than $c^*$. A point $z$
with $\TE(z) \neq c^*$ gives the counterexample $\{\ell_1(z), \dots, \ell_n(z)\}$, which lies in
every box that contains $z$. Hence a box that contains $x_0$ is a reason if and only if no
counterexample lies in it.
\end{lemma}

\begin{proof}
Let a counterexample $\kappa$ lie in a box $J$. Some point reaches $\kappa$, and every leaf of
$\kappa$ is in the profile of $J$; by Lemma~\ref{lem:tab-geometry} some point of $J$ reaches
$\kappa$, and by Definition~\ref{def:tab-oracle} its class is not $c^*$.

Let now $\TE(z) \neq c^*$ and $\kappa = \{\ell_1(z), \dots, \ell_n(z)\}$. The point $z$ reaches
$\kappa$. A point $x$ that reaches $\kappa$ reaches the leaf $\ell_i(z)$ in every tree $T_i$, and
a point reaches one leaf in each tree: so $\ell_i(x) = \ell_i(z)$ for every $i$, and
$\TE(x) = \TE(z) \neq c^*$, because the vote depends only on the leaves reached. Hence $\kappa$ is a
counterexample. If $z \in J$, then $\ell_i(z) \in \tabprof_i(J)$ for every $i$, and $\kappa$ lies
in $J$.

Finally, let $J$ contain $x_0$. If a counterexample lies in $J$, some point of $J$ has a class
other than $c^*$, and $J$ is not a reason. If $J$ is not a reason, some point $z$ of $J$ has
$\TE(z) \neq c^*$, and its leaves are a counterexample that lies in $J$.
\end{proof}

So exactly one of the two answers of the oracle is true of each box. A counterexample is
a set of leaves, and not a point, because a split reads the trees through it; with fewer than $n$
leaves it stands for many points at once.
A counterexample is never empty: the point $x_0$ reaches the empty set of leaves and has the class
$c^*$.

The proofs assume two things of the oracle. Its answers are \emph{exact}: a box declared a reason
is one, and a set returned for $J$ lies in $J$ and is a counterexample as defined, which is a
property of all the points that reach it and not only of those of $J$. And \emph{every call
returns}. Nothing else is assumed: the oracle may return any counterexample, with any number of
leaves, and its answers to different questions need not be related. The tableau never reads the
values in the leaves, nor the vote: the three kinds of ensemble of
Section~\ref{sec:ens-model} differ only inside the oracle.
The proofs use the vote only as a function of the leaves that a point reaches. So they hold
for the three kinds of ensemble, with any number of classes and with the rule of ties. They do not
assume that every leaf of a tree is reached by some point: a leaf that no point reaches is in no
profile and in no counterexample.

The oracle can be realised by an integer program for each class $c \neq c^*$, over the profile of
$J$: $J$ is a reason exactly when no program has a solution, and a solution is a counterexample
of $n$ leaves that lies in $J$ (Section~\ref{app:oracle}). Each call decides a
$\coNP$-complete question: the tableau is a search of polynomial depth with an $\NP$ oracle.

\subsection{The rules}\label{sec:tab-rules}

A box $J$ that does not cross $\theta_{f,q}$ is \emph{above} it if $l_f(J) \ge q$, and
\emph{below} it if $h_f(J) < q$. A threshold is \emph{admissible} for a corridor $(I, \tabup)$ if
$\tabup$ crosses it and $I$ does not: it is an atom that the corridor leaves undecided, and the
space of the corridor counts these atoms.

\begin{figure}[t]
\centering\footnotesize
\begin{tabular}{@{}c@{}}
$\dfrac{\phantom{(I_0)}}{(I_0,\ \tabIlib)}$\,\tabrule{(Start)}
\quad\ \
$\dfrac{(I,\ \tabup)\quad\ \tabup\ \text{is a reason}}{\text{closed with a reason}}$\,\tabrule{(Reason)}
\quad\ \
$\dfrac{(I,\ \tabup)\quad\ I\ \text{is not a reason}}{\text{closed empty}}$\,\tabrule{(Empty)}
\\[3.5ex]
$\dfrac{(I,\ \tabup)\qquad I\ \text{is a reason}\qquad \kappa\ \text{lies in}\ \tabup\qquad
        \theta_{f,q}\ \text{is admissible for}\ (I, \tabup)}
       {(I',\ \tabup)\ \ \text{carrying}\ \kappa,\ \text{if}\ \kappa\ \text{does not lie in}\ I'
        \qquad\Big|\qquad (I,\ \tabupp)}$\,\tabrule{(Split)}
\end{tabular}
\caption{The rules of the tableau. Above the line: the corridor of an open leaf and the side
conditions, where $\kappa$ is a counterexample. Below the line: what becomes of the leaf; in
\tabrule{(Split)}, the commitment child on the left and the renunciation child on the right.}
\label{fig:tab-rules}
\end{figure}

\begin{definition}[The tableau, its rules, runs]\label{def:tab-rules}
A \emph{tableau} is a finite tree whose nodes are labelled by corridors; a leaf of it is
\emph{open} or \emph{closed}. Its rules are those of Figure~\ref{fig:tab-rules}.
\tabrule{(Start)} makes the tableau of one open leaf, the root. \tabrule{(Reason)} closes an open leaf \emph{with a reason}, and \tabrule{(Empty)} closes it
\emph{empty}. \tabrule{(Split)} gives to an open leaf $(I, \tabup)$ two open children: the
\emph{renunciation child} $(I, \tabupp)$ and the \emph{commitment child} $(I', \tabup)$. Here $I'$ is the least box that contains $I$ and crosses $\theta_{f,q}$, and $\tabupp$ is the largest
box that contains $I$, lies in $\tabup$ and does not cross $\theta_{f,q}$,
\[
\begin{array}{lll}
\text{if $I$ is above $\theta_{f,q}$:} & I'(f) = [\,q-1,\ h_f(I)\,], & \tabupp(f) = [\,q,\ h_f(\tabup)\,];\\[0.3ex]
\text{if $I$ is below $\theta_{f,q}$:} & I'(f) = [\,l_f(I),\ q\,],   & \tabupp(f) = [\,l_f(\tabup),\ q-1\,];
\end{array}
\]
on the other features $I'$ is as $I$, and $\tabupp$ as $\tabup$. The commitment child
\emph{carries} the counterexample $\kappa$ of the rule, and it is created only if $\kappa$ does
not lie in $I'$. A \emph{run} starts with \tabrule{(Start)} and then, at each \emph{step}, applies
one rule to any open leaf; a \emph{moment} of the run is its start or the situation after one of its
steps. The run \emph{ends} when no leaf is open.
\end{definition}

The commitment child commits the branch to the reasons that cross the threshold, and the
renunciation child renounces them. If $\kappa$ lies in $I'$, no reason lies between $I'$ and
$\tabup$, by Proposition~\ref{prop:tab-corridor}: the child would be closed at once, so it is not
created. Exactly one rule applies to an open leaf: \tabrule{(Empty)} if $I$ is not a reason,
\tabrule{(Reason)} if $\tabup$ is one, and otherwise \tabrule{(Split)}, because then a
counterexample lies in $\tabup$ and, since $I \neq \tabup$, some threshold is admissible.

\begin{definition}[History]\label{def:tab-history}
The \emph{history} $\tabH$ of a run is the set of the outer boxes of the leaves that it has closed
with a reason and of the inner boxes of the commitment children that it has split. A reason is
\emph{found} when it enters the history.
\end{definition}

So two rules change the history: \tabrule{(Reason)} adds to it the outer box of the leaf, and
\tabrule{(Split)} adds to it the inner box of the leaf, when the leaf is a commitment child.

\begin{lemma}[The two children partition the corridor]\label{lem:app-tab-partition}
Let $(I, \tabup)$ be a corridor, let $\theta_{f,q}$ be a threshold admissible for it, and let $I'$
and $\tabupp$ be the boxes of Definition~\ref{def:tab-rules}.
\begin{enumerate}[label=\textup{(\roman*)},nosep]
\item $(I', \tabup)$ and $(I, \tabupp)$ are corridors, with $I \sqsubseteq I'$, $I \neq I'$,
      $\tabupp \sqsubseteq \tabup$ and $\tabupp \neq \tabup$. The space of each is smaller than
      the space of $(I, \tabup)$ by at least one.
\item A box that lies between $I$ and $\tabup$ lies between the two boxes of exactly one of the
      two corridors: between $I'$ and $\tabup$ if it crosses $\theta_{f,q}$, and between $I$ and
      $\tabupp$ if it does not. A box that lies between the two boxes of one of the two lies
      between $I$ and $\tabup$.
\end{enumerate}
\end{lemma}

\begin{proof}
The box $\tabup$ crosses the threshold, so $l_f(\tabup) < q \le h_f(\tabup)$. The box $I$ does not
cross it, so $I$ is above it or below it. Let $I$ be above it, that is, $l_f(I) \ge q$.

(i) $I'(f) = [\,q - 1, h_f(I)\,]$ is an interval of cells, because
$0 \le q - 1 < l_f(I) \le h_f(I)$. It contains $I(f)$ and the cell $q - 1$, which is not in
$I(f)$. It is contained in $\tabup(f)$, because $l_f(\tabup) \le q - 1$ and
$h_f(I) \le h_f(\tabup)$. So $I_0 \sqsubseteq I \sqsubseteq I' \sqsubseteq \tabup$ and
$I \neq I'$. Next, $\tabupp(f) = [\,q, h_f(\tabup)\,]$ is an interval of cells, because
$q \le h_f(\tabup)$. It is contained in $\tabup(f)$ and lacks the cell $l_f(\tabup) \le q - 1$.
It contains $I(f)$, because $l_f(I) \ge q$ and $h_f(I) \le h_f(\tabup)$. So
$I_0 \sqsubseteq I \sqsubseteq \tabupp \sqsubseteq \tabup$ and $\tabupp \neq \tabup$. The inner box
of the first corridor has at least one cell more than $I$ on $f$, and the outer box of the second
has at least one cell less than $\tabup$ on $f$; on the other features nothing changes. So each
space is smaller by at least one.

(ii) Let $I \sqsubseteq R \sqsubseteq \tabup$; then $h_f(R) \ge h_f(I) \ge q$. If $R$ crosses the
threshold, then $l_f(R) \le q - 1$, so $I'(f) \subseteq R(f)$ and
$I' \sqsubseteq R \sqsubseteq \tabup$; and $R$ does not lie between $I$ and $\tabupp$, because
$l_f(R) < q = l_f(\tabupp)$. If $R$ does not cross it, then $l_f(R) \ge q$, so
$R(f) \subseteq \tabupp(f)$ and $I \sqsubseteq R \sqsubseteq \tabupp$; and $R$ does not lie
between $I'$ and $\tabup$, because the cell $q - 1$ is in $I'(f)$ and not in $R(f)$. The last claim holds
because $I \sqsubseteq I'$ and $\tabupp \sqsubseteq \tabup$.

If $I$ is below the threshold, that is, $h_f(I) < q$, the same argument applies to
$I'(f) = [\,l_f(I), q\,]$ and $\tabupp(f) = [\,l_f(\tabup), q - 1\,]$, with the cell $q$ in the
place of the cell $q - 1$ and the upper ends in the place of the lower ones.
\end{proof}

\begin{lemma}[Invariant]\label{lem:tab-invariant}
In every run, at every moment:
\begin{enumerate}[label=\textup{(\roman*)},nosep,beginpenalty=10000]
\item the label of every node is a corridor, with a space smaller than that of its parent; so a
      node at depth $t$ has space at most $M - t$; and a commitment child has space at least $1$;
\item every box of the history is a reason;
\item the inner box of the root and of every renunciation child is a reason, and a commitment
      child carries a counterexample that lies in its outer box and not in its inner box;
\item every reason lies between the two boxes of exactly one leaf of the tableau;
\item no reason lies between the two boxes of a leaf closed empty, and the outer box of a leaf
      closed with a reason is in the history.
\end{enumerate}
\end{lemma}

\begin{proof}
By induction on the number of the steps. After \tabrule{(Start)} the tableau is the root, open,
with the label $(I_0, \tabIlib)$: a corridor of space $M$ at depth $0$. The history is empty. The
box $I_0$ is a reason (Proposition~\ref{prop:rea-down}), and every reason lies between the two
boxes of the root (Proposition~\ref{prop:tab-corridor}). So (i) to (v) hold. Suppose that they hold before
a step, which applies a rule to an open leaf $v$ with the corridor $(I, \tabup)$.

\runin{The step is \tabrule{(Reason)}.} The box $\tabup$ is a reason and enters the history: (ii)
and (v) hold after the step. The tree, its labels and what its nodes carry do not change, so (i),
(iii) and (iv) hold.

\runin{The step is \tabrule{(Empty)}.} The box $I$ is not a reason, so no reason lies between the
two boxes of $v$ (Proposition~\ref{prop:tab-corridor}): (v) holds, and nothing else changes.

\runin{The step is \tabrule{(Split)},} with a counterexample $\kappa$ that lies in $\tabup$ and a
threshold $\theta_{f,q}$ admissible for $(I, \tabup)$; the box $I$ is a reason. If $v$ is a
commitment child, $I$ enters the history, and (ii) holds. By Lemma~\ref{lem:app-tab-partition} the
labels of the children are corridors, and the space of each is smaller than that of $v$; so, if
$v$ is at depth $t$, it is at most $M - t - 1$. The renunciation child has the inner box $I$, a
reason. The commitment child, if it is created, carries $\kappa$, which lies in its outer box
$\tabup$ and, by the condition under which it is created, not in its inner box $I'$; so
$I' \neq \tabup$, and its space is at least $1$. This gives (i) and (iii). For (iv), let $R$ be a
reason. If $R$ lies between the two boxes of $v$, it lies between those of exactly one of
$(I', \tabup)$ and $(I, \tabupp)$, by Lemma~\ref{lem:app-tab-partition}. If it lies between $I'$
and $\tabup$, then $I'$ is a reason (Proposition~\ref{prop:tab-corridor}), no counterexample lies
in $I'$ (Lemma~\ref{lem:tab-cex}), and the commitment child was created. So $R$ lies between the
two boxes of exactly one child of $v$. If $R$ does not lie between the two boxes of $v$, it lies
between those of no child of $v$, by the same lemma. The other leaves have not changed, so after
the step $R$ lies between the two boxes of exactly one leaf. No leaf has been closed, so (v) holds.
\end{proof}

\subsection{One question for each node}\label{app:tab-invariant}

To \emph{decide} an open leaf is to find its rule and to apply it. One question to the oracle is
enough, about the box that the node has changed with respect to its parent. The root and a
renunciation child have an inner box that is a reason, by (iii) of Lemma~\ref{lem:tab-invariant}.
If their two boxes are equal, the rule is \tabrule{(Reason)} and nothing is asked. Otherwise the
oracle is asked whether the outer box is a reason: the rule is \tabrule{(Reason)}, or
\tabrule{(Split)} with the counterexample returned. A commitment child carries a counterexample
$\kappa$ that lies in its outer box, by (iii). The oracle is asked whether its inner box is a
reason: the rule is \tabrule{(Empty)}, or \tabrule{(Split)} with the same $\kappa$.

Some questions can be spared, because an earlier answer settles them.

\begin{definition}[Memory]\label{def:tab-memory}
The \emph{memory} of a run is the pair $(\tabK, \tabH)$ of the set $\tabK$ of the counterexamples
that the oracle has returned so far and of the history $\tabH$. It spares questions by two tests.
Before a question about the inner box $I$ of a commitment child: if some $\kappa \in \tabK$ lies
in $I$, the rule is \tabrule{(Empty)}. Before a question about the outer box $\tabup$ of the root
or of a renunciation child: if some $R \in \tabH$ has
$\tabprof_i(\tabup) \subseteq \tabprof_i(R)$ for every tree $T_i$, as it does when
$\tabup \sqsubseteq R$, the rule is \tabrule{(Reason)}.
\end{definition}

Each test compares sets of leaves, and both are sound, as the next lemma shows.
Algorithm~\ref{alg:app-tab-branch} is the way in which a leaf is decided with one question, or with
none; the lemma says that it applies the rules. A run in the sense of Definition~\ref{def:tab-rules}
applies a rule only when its side conditions hold, however this is known, and
Lemma~\ref{lem:tab-invariant} is about every such run.

\begin{algorithm}[t]
\caption{\tabproc{Branch} decides the open leaf $v$, with the corridor $(I, \tabup)$; a
commitment child carries a counterexample $\kappa$. The lines marked $\star$ are the tests of the
memory (Definition~\ref{def:tab-memory}); without them $\tabK$ is not needed. The call returns
whether $v$ is closed and, if it is not, its children}\label{alg:app-tab-branch}
\begin{algorithmic}[1]
\Function{Branch}{$v$}
  \If{$v$ is a commitment child} \Comment{its inner box is new}
    \If{some $\kappa' \in \tabK$ lies in $I$} \Comment{$\star$}
      \State close $v$ empty; \Return
    \EndIf
    \State ask the oracle about $I$
    \If{it returns a counterexample $\kappa'$}
      \State add $\kappa'$ to $\tabK$; close $v$ empty; \Return
    \EndIf
    \State add $I$ to $\tabH$ \Comment{$I$ is a reason; $\kappa$ is the counterexample that $v$ carries}
  \Else \Comment{the root or a renunciation child: its outer box is new}
    \If{$I = \tabup$}
      \State add $\tabup$ to $\tabH$; close $v$ with a reason; \Return
    \EndIf
    \If{some $R \in \tabH$ has $\tabprof_i(\tabup) \subseteq \tabprof_i(R)$ for every tree $T_i$} \Comment{$\star$}
      \State add $\tabup$ to $\tabH$; close $v$ with a reason; \Return
    \EndIf
    \State ask the oracle about $\tabup$
    \If{it answers that $\tabup$ is a reason}
      \State add $\tabup$ to $\tabH$; close $v$ with a reason; \Return
    \EndIf
    \State $\kappa \gets$ the counterexample returned; add $\kappa$ to $\tabK$
  \EndIf
  \State choose a threshold $\theta_{f,q}$ admissible for $(I, \tabup)$ \Comment{here as in Lemma~\ref{lem:tab-guided}}
  \State give $v$ the renunciation child $(I, \tabupp)$ \Comment{$I'$, $\tabupp$: Definition~\ref{def:tab-rules}}
  \If{$\kappa$ does not lie in $I'$}
    \State give $v$ the commitment child $(I', \tabup)$, carrying $\kappa$
  \EndIf
\EndFunction
\end{algorithmic}
\end{algorithm}

\begin{lemma}[One question is enough]\label{lem:app-tab-branch}
Let the oracle be exact, and consider a run in which every step after \tabrule{(Start)} is a call
of \tabproc{Branch} on an open leaf, with or without the lines of the memory. Every call applies
to its leaf one rule of Figure~\ref{fig:tab-rules} whose side conditions hold, and asks the oracle
at most once. At every moment every member of $\tabK$ is a counterexample.
\end{lemma}

\begin{proof}
By induction on the number of the calls. The earlier steps have applied rules whose side
conditions held, so (i) to (v) of Lemma~\ref{lem:tab-invariant} hold before the call. Let the call
be on the leaf $v$, with the corridor $(I, \tabup)$.

\runin{$v$ is a commitment child.} By (iii) it carries a counterexample $\kappa$ that lies in
$\tabup$ and not in $I$. If the first test succeeds, some member of $\tabK$, a counterexample,
lies in $I$; so $I$ is not a reason (Lemma~\ref{lem:tab-cex}), and \tabrule{(Empty)} is applied
rightly. If the oracle returns $\kappa'$, then $\kappa'$ is a counterexample that lies in $I$,
because the oracle is exact; it enters $\tabK$, the box $I$ is not a reason, and
\tabrule{(Empty)} is applied rightly. Otherwise the oracle answers that $I$ is a reason, and it is
one. Then $I \neq \tabup$, because $\kappa$ lies in $\tabup$ and not in $I$; so $\tabup$ crosses a
threshold that $I$ does not cross, and the call applies \tabrule{(Split)} with $\kappa$ and an
admissible threshold. The inner box $I$ enters the history, as the rule requires.

\runin{$v$ is the root or a renunciation child.} By (iii) the box $I$ is a reason. If
$I = \tabup$, the outer box is a reason and \tabrule{(Reason)} is applied rightly, with no
question. If the second test succeeds, let $R \in \tabH$ be such that
$\tabprof_i(\tabup) \subseteq \tabprof_i(R)$ for every $i$; by (ii) $R$ is a reason. Let $x$ be a
point of $\tabup$. The set $S = \{\ell_1(x), \dots, \ell_n(x)\}$ is reached by $x$, and each of
its leaves is in the profile of $\tabup$, hence in that of $R$. By Lemma~\ref{lem:tab-geometry}
some point $y$ of $R$ reaches $S$. Then $y$ reaches the same leaves as $x$, so
$\TE(x) = \TE(y) = c^*$. Since $x_0 \in \tabup$, the box $\tabup$ is a reason, and
\tabrule{(Reason)} is applied rightly. If the oracle answers that $\tabup$ is a reason, it is one.
Otherwise the oracle returns a counterexample $\kappa$ that lies in $\tabup$, which enters
$\tabK$. Then $I \neq \tabup$, because $I$ is a reason, and the call applies \tabrule{(Split)}
with $\kappa$ and an admissible threshold.

In every case the oracle is asked at most once, and only counterexamples enter $\tabK$.
\end{proof}

So a run of \tabproc{Branch} is a run of the rules, and Lemma~\ref{lem:tab-invariant} holds for
it. From here on, wherever calls to the oracle are counted, the run is one of \tabproc{Branch}. When the threshold is chosen as in Lemma~\ref{lem:tab-guided}, the hypotheses of that lemma
hold at every split: the inner box is a reason and the counterexample lies in the outer box.
Besides the question, a call of \tabproc{Branch} computes two profiles, walks up one tree from a leaf and compares
boxes: its time is polynomial in the size of the ensemble, and with the tests of the memory in the
size of the ensemble and of the memory.

\subsection{The threshold of a split}\label{sec:tab-threshold}

Every admissible threshold will do for the theorems of Sections~\ref{app:tab-theorems} and~\ref{sec:anytime}. The tableau of this paper takes it from
the counterexample, through the trees.

\begin{lemma}[The node of the split]\label{lem:tab-guided}
Let $(I, \tabup)$ be a corridor whose inner box is a reason, and let $\kappa$ be a counterexample
that lies in $\tabup$. Some leaf $\ell$ of $\kappa$ is outside the profile of $I$. For such a leaf,
let $u$ be the first node, going up from $\ell$ in its tree, below which there is a leaf of the
profile of $I$, and let $\theta_{f,q}$ be the threshold of the test of $u$. Then $\theta_{f,q}$ is
admissible for $(I, \tabup)$, and $\ell$ is outside the profile of $\tabupp$: the counterexample
$\kappa$ does not lie in the outer box of the renunciation child.
\end{lemma}

\begin{proof}
The proof has four steps.

\runin{A leaf outside the profile.} The box $I$ is a reason, so no counterexample lies in it
(Lemma~\ref{lem:tab-cex}): some leaf $\ell$ of $\kappa$ is not in $\tabprof(I)$. It is in
$\tabprof(\tabup)$, because $\kappa$ lies in $\tabup$.

\runin{The node $u$.} Let $T_i$ be the tree of $\ell$, and let $\ell = w_0, w_1, \dots, w_d$ be the
path that goes up from $\ell$ to the root $w_d$ of $T_i$. No leaf of $\tabprof_i(I)$ is below
$w_0$, and all of them are below $w_d$; there is at least one. So there is a least $j \ge 1$ such
that a leaf of $\tabprof_i(I)$ is below $w_j$, and $u = w_j$. Let $u_\ell = w_{j-1}$ be the child
of $u$ on the side of $\ell$, and let $u'$ be the other child. No leaf of $\tabprof_i(I)$ is below
$u_\ell$, so one is below $u'$, and every point of $I$ that arrives at $u$ goes to $u'$: the leaf
that it reaches is in $\tabprof_i(I)$. Let $y$ be a point of $I$ that reaches a leaf below $u'$,
and let $z$ be a point of $\tabup$ that reaches $\ell$. Both arrive at $u$, so $\tabbox(u)$ is
defined (Lemma~\ref{lem:app-tab-box}) and contains both; at $u$ the point $y$ goes to $u'$ and the
point $z$ to $u_\ell$.

\runin{The threshold is admissible.} Let $(f, \theta_{f,q})$ be the test of $u$, and let $u_\ell$
be the left child of $u$. Then $\mathrm{cell}_f(z) \le q - 1$ and $\mathrm{cell}_f(y) \ge q$, so
the interval $\tabbox(u)(f)$ contains the cells $q - 1$ and $q$. Suppose that
$l_f(I) \le q - 1$. Since $h_f(I) \ge \mathrm{cell}_f(y) \ge q$, the cell $q - 1$ is in $I(f)$.
Let $y'$ be equal to $y$ on every feature other than $f$, with $y'_f$ in the cell $C_{f,q-1}$.
Then $y'$ is a point of $I$ and of $\tabbox(u)$: it arrives at $u$, and there it goes left, to
$u_\ell$. This contradicts what was shown of the points of $I$. Hence $l_f(I) \ge q$: the box $I$
is above the threshold, and does not cross it. The box $\tabup$ crosses it:
$l_f(\tabup) \le \mathrm{cell}_f(z) \le q - 1$ because $z \in \tabup$, and
$h_f(\tabup) \ge \mathrm{cell}_f(y) \ge q$ because $y \in I \sqsubseteq \tabup$. If $u_\ell$ is
the right child of $u$, the same argument with the cells $q - 1$ and $q$ exchanged shows that
$h_f(I) < q$, so that $I$ is below the threshold, and that $\tabup$ crosses it. So $I$ is above
the threshold exactly when $\ell$ is below the left child of $u$.

\runin{The leaf leaves the profile.} Let $u_\ell$ be the left child of $u$, so that
$\tabupp(f) = [\,q, h_f(\tabup)\,]$. A point that reaches $\ell$ arrives at $u$ and goes left, so
its cell on $f$ is at most $q - 1$, and it is not a point of $\tabupp$. So
$\ell \notin \tabprof(\tabupp)$ and, since $\ell \in \kappa$, the counterexample $\kappa$ does not
lie in $\tabupp$. The other case is symmetric.
\end{proof}

A chain of commitment children keeps the counterexample, and needs no question about the outer box. The number
of steps of such a chain is bounded, with the thresholds of Lemma~\ref{lem:tab-guided}, by the tests
above the leaves of $\kappa$.
For a leaf $\ell$, let $\tabdep(\ell)$ be the number of the tests on the path from the root of
its tree to $\ell$.

\begin{proposition}[Chains of commitment children]\label{prop:app-tab-descent}
Consider a run in which the leaves are decided by \tabproc{Branch}
\textup{(}Algorithm~\ref{alg:app-tab-branch}\textup{)} and every split takes its threshold as in
Lemma~\ref{lem:tab-guided}. Let $v_0$ be a node that has been split, with the corridor
$(I, \tabup)$ and the counterexample $\kappa$, and let $v_1, \dots, v_t$, with $t \ge 1$, be nodes
such that $v_s$ is the commitment child of $v_{s-1}$. Then $v_1, \dots, v_t$ have the outer box
$\tabup$ and carry $\kappa$, the oracle is not asked about $\tabup$ at any of them, and
\[
t \;<\; \sum_{\ell \,\in\, \kappa \setminus \tabprof(I)} \tabdep(\ell) .
\]
\end{proposition}

\begin{proof}
By Definition~\ref{def:tab-rules} a commitment child has the outer box of its parent and carries
the counterexample of the split of its parent. By Algorithm~\ref{alg:app-tab-branch} the question
about it is on its inner box, and when it is split, it is split with the counterexample that it
carries. This gives the first claims, by induction on $s$.

For a box $J$ and a leaf $\ell$ of $\kappa$, in the tree $T_i$, let $\ell = w_0, \dots, w_d$ be
the path up to the root, with $d = \tabdep(\ell)$, and let $\delta(\ell, J)$ be the least $j$ such
that a leaf of $\tabprof_i(J)$ is below $w_j$. Then $\delta(\ell, J) \le \tabdep(\ell)$, and
$\delta(\ell, J) = 0$ exactly when $\ell \in \tabprof(J)$. If $J \sqsubseteq J'$, then
$\delta(\ell, J') \le \delta(\ell, J)$, because profiles grow with the box. If
$\ell \notin \tabprof(J)$, the node $w_j$ with $j = \delta(\ell, J)$ is the node $u$ of
Lemma~\ref{lem:tab-guided} for $J$ and $\ell$. Let
$\Delta(J) = \sum_{\ell \in \kappa} \delta(\ell, J)$. Then $\Delta(J) = 0$ exactly when $\kappa$
lies in $J$, and $\Delta(J) \le \sum_{\ell \in \kappa \setminus \tabprof(J)} \tabdep(\ell)$.

Let $I^{(s)}$ be the inner box of $v_s$. We claim that
$\Delta(I^{(s)}) \le \Delta(I^{(s-1)}) - 1$ for $1 \le s \le t$. The node $v_{s-1}$ was split with
$\kappa$, at the threshold $\theta_{f,q}$ of the node $u = w_j$ of a leaf
$\ell \in \kappa \setminus \tabprof(I^{(s-1)})$, where $j = \delta(\ell, I^{(s-1)}) \ge 1$. Let
$y$ be a point of $I^{(s-1)}$ that arrives at $u$, and let $\ell$ be below the left child
$w_{j-1}$ of $u$. By the proof of Lemma~\ref{lem:tab-guided}, $I^{(s-1)}$ is above the threshold,
so $I^{(s)}(f) = [\,q - 1, h_f(I^{(s-1)})\,]$, and $\tabbox(u)(f)$ contains the cell $q - 1$. Let
$y'$ be equal to $y$ outside $f$, with $y'_f$ in the cell $C_{f,q-1}$. It is a point of $I^{(s)}$
and of $\tabbox(u)$: it arrives at $u$, goes left to $w_{j-1}$, and reaches a leaf below
$w_{j-1}$. This leaf is in $\tabprof_i(I^{(s)})$, so $\delta(\ell, I^{(s)}) \le j - 1$. The case in
which $\ell$ is below the right child of $u$ is symmetric. For the other leaves of $\kappa$ the
value of $\delta$ does not increase, because $I^{(s-1)} \sqsubseteq I^{(s)}$. This proves the
claim.

The node $v_t$ is a commitment child that was created, so $\kappa$ does not lie in $I^{(t)}$, and
$\Delta(I^{(t)}) \ge 1$. By the claim, $\Delta(I) \ge \Delta(I^{(t)}) + t \ge t + 1$. So
$t < \Delta(I) \le \sum_{\ell \in \kappa \setminus \tabprof(I)} \tabdep(\ell)$.
\end{proof}

A chain can end earlier, on a commitment child whose inner box holds another counterexample. This
is why the oracle is asked about the inner box of every commitment child.

\subsection{A run on the running example}\label{sec:tab-example}

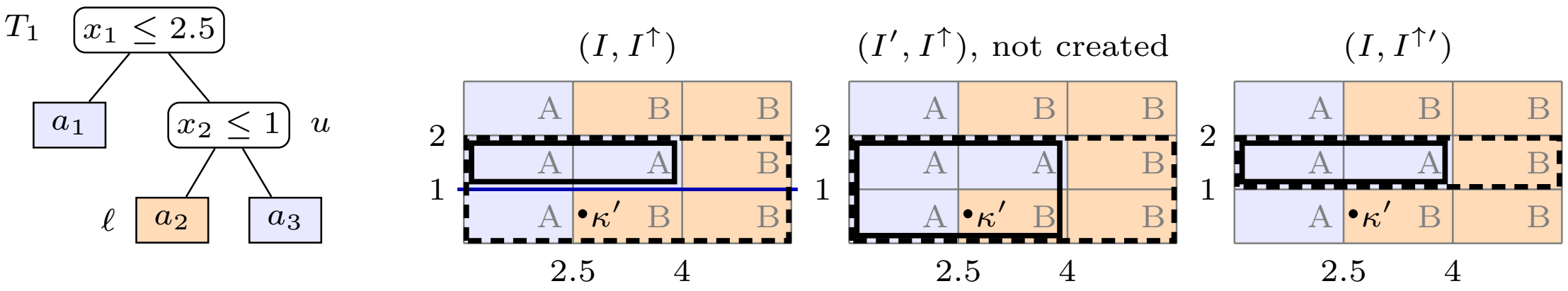
\begin{figure}[t]
\centering
\scalebox{1.2}{\begin{tikzpicture}[x=1cm,y=1cm,font=\drawingfont,
  tst/.style={draw,rounded corners=2.5pt,inner sep=1.8pt,minimum height=3.5mm},
  lfA/.style={draw,inner sep=1.4pt,fill=blue!9,minimum width=5.6mm,minimum height=3.5mm},
  lfB/.style={draw,inner sep=1.4pt,fill=orange!28,minimum width=5.6mm,minimum height=3.5mm},
  inner/.style={very thick},outer/.style={very thick,densely dashed}]
\node[tst] (r) at (0,0) {$x_1\le 2.5$};
\node[lfA] (a) at (-0.62,-0.74) {$a_1$};
\node[tst] (n) at (0.62,-0.74) {$x_2\le 1$};
\node[lfB] (b) at (0.18,-1.48) {$a_2$};
\node[lfA] (c) at (1.06,-1.48) {$a_3$};
\draw (r)--(a) (r)--(n) (n)--(b) (n)--(c);
\node at (-0.98,0.02) {$T_1$};
\node[right=0.5pt] at (n.east) {$u$};
\node[left=0.5pt] at (b.west) {$\ell$};
\foreach \gx in {2.45,5.45,8.45} {
  \begin{scope}[xshift=\gx cm,yshift=-1.66cm]
  \foreach \i/\j in {0/0,0/1,0/2,1/1} \fill[blue!9] (0.85*\i,0.42*\j) rectangle ++(0.85,0.42);
  \foreach \i/\j in {1/0,2/0,2/1,2/2,1/2} \fill[orange!28] (0.85*\i,0.42*\j) rectangle ++(0.85,0.42);
  \draw[gray,thin] (0,0) grid[xstep=0.85,ystep=0.42] (2.55,1.26);
  \foreach \i/\j in {0/0,0/1,0/2,1/1} \node[gray] at (0.85*\i+0.67,0.42*\j+0.21) {A};
  \foreach \i/\j in {1/0,2/0,2/1,2/2,1/2} \node[gray] at (0.85*\i+0.67,0.42*\j+0.21) {B};
  \fill (0.925,0.23) circle (1pt) node[right=0pt,inner sep=1.5pt] {$\kappa'$};
  \node[below] at (0.85,0) {$2.5$};
  \node[below] at (1.7,0) {$4$};
  \node[left] at (0,0.42) {$1$};
  \node[left] at (0,0.84) {$2$};
  \end{scope}}
\begin{scope}[xshift=2.45cm,yshift=-1.66cm]
  \draw[blue!70!black,thick] (-0.05,0.42) -- (2.6,0.42);
  \draw[inner] (0.06,0.48) rectangle (1.64,0.78);
  \draw[outer] (0.02,0.02) rectangle (2.53,0.82);
  \node[above] at (1.275,1.26) {$(I, \tabup)$};
\end{scope}
\begin{scope}[xshift=5.45cm,yshift=-1.66cm]
  \draw[inner] (0.06,0.06) rectangle (1.64,0.78);
  \draw[outer] (0.02,0.02) rectangle (2.53,0.82);
  \node[above] at (1.275,1.26) {$(I', \tabup)$, not created};
\end{scope}
\begin{scope}[xshift=8.45cm,yshift=-1.66cm]
  \draw[inner] (0.06,0.48) rectangle (1.64,0.78);
  \draw[outer] (0.02,0.44) rectangle (2.53,0.82);
  \node[above] at (1.275,1.26) {$(I, \tabupp)$};
\end{scope}
\end{tikzpicture}}
\caption{The rule \tabrule{(Split)} on the leaf $(R_2, \{x_2 \le 2\})$ of
Example~\ref{ex:tab-run}. Left: in $T_1$ the leaf $\ell = a_2$ of $\kappa'$ is outside the
profile $\{a_1, a_3\}$ of $I = R_2$, and $u$ is the node $x_2 \le 1$. Right, on the cell vectors
of Figure~\ref{fig:rea-running}: the leaf, with $I$ (solid) above the threshold $1$ and $\tabup$
(dashed) crossing it; the commitment child, not created, as $\kappa'$ would lie in its inner box;
the renunciation child, whose outer box stops there.}
\label{fig:tab-1}
\end{figure}

\begin{example}[A run of the tableau]\label{ex:tab-run}
Take the ensemble of Example~\ref{ex:rea-running} under the soft vote and, in the role of $x_0$,
the sample $z_0 = (1.5, 1.5)$ of class A, with its maximal reasons $R_1 = \{x_1 \le 2.5\}$ and
$R_2 = \{x_1 \le 4,\ 1 < x_2 \le 2\}$; a box is written by its constraints, and $M = 4$. The
profile of $I_0$ is $\{a_1, b_1, c_2\}$. The oracle returns the three leaves of a point, and a
split takes the leaf of $\kappa$ outside the profile of $I$ whose tree has the least index.
\begin{enumerate}[label=\arabic*.,nosep,leftmargin=*]
\item The root $(I_0, \tabIlib)$. The oracle returns $\kappa = \{a_3, b_3, c_2\}$, the leaves of
      the cell vector $(1, 2)$. Going up from $a_3$ in $T_1$, the node $u$ is the root,
      $x_1 \le 2.5$, and $I_0$ is below the threshold. The renunciation child is $(I_0, R_1)$; the
      commitment child $(R_2, \tabIlib)$ is created, because $b_3$ is not in the profile of $R_2$.
\item $(I_0, R_1)$. The oracle answers that $R_1$ is a reason: the leaf is closed, and $R_1$ is
      found.
\item $(R_2, \tabIlib)$, a commitment child. The oracle answers that $R_2$ is a reason, and $R_2$
      is found. The split uses the same $\kappa$, of which only $b_3$ is outside the profile of
      $R_2$; $u$ is the root of $T_2$, $x_2 \le 2$. The commitment child would have the inner
      box $\{x_1 \le 4,\ x_2 > 1\}$, in which $\kappa$ lies: it is not created. The
      renunciation child is $(R_2, \{x_2 \le 2\})$.
\item $(R_2, \{x_2 \le 2\})$, the leaf of Figure~\ref{fig:tab-1}. The oracle returns
      $\kappa' = \{a_2, b_1, c_1\}$, the leaves of the cell vector $(1, 0)$. The split takes $a_2$
      and the threshold $1$ of $x_2$. There is no commitment child; the renunciation child is
      $(R_2, \{1 < x_2 \le 2\})$.
\item $(R_2, \{1 < x_2 \le 2\})$. The oracle returns $\kappa'' = \{a_3, b_2, c_3\}$, the leaves
      of the cell vector $(2, 1)$. The split takes $b_2$, because $a_3$ is in the profile of
      $R_2$, and the threshold $4$ of $x_1$. There is no commitment child; the renunciation child
      is $(R_2, R_2)$.
\item $(R_2, R_2)$. The two boxes are equal: the leaf is closed with a reason, and nothing is
      asked.
\end{enumerate}
The run has ended: six nodes, five calls to the oracle, three commitment children not created. The
history is $\{R_1, R_2\}$, the two maximal reasons of $z_0$ (Theorem~\ref{thm:tab-complete}).
After step 3 every open leaf has its outer box in $\{x_2 \le 2\}$, which does not contain $R_1$:
from then on $R_1$ is known to be maximal (Section~\ref{sec:anytime}), three steps before the end.
\end{example}

\subsection{Soundness, termination and completeness}\label{app:tab-theorems}

\begin{theorem}[Soundness]\label{thm:tab-sound}
In every run, at every moment, every box of the history is a reason for $x_0$, and no reason lies
between the two boxes of a leaf closed empty.
\end{theorem}

\begin{proof}
The two claims are items (ii) and (v) of Lemma~\ref{lem:tab-invariant}.
\end{proof}

\begin{theorem}[Termination]\label{thm:tab-term}
Every run ends. In it every node is decided once, by one rule and with at most one call to the
oracle; a node has less space than its parent, so every branch has at most $M$ edges; and the
tableau has at most $3 \cdot 2^{M-1} - 1$ nodes if $M \ge 1$, and one node if $M = 0$, so that the
run makes at most as many calls to the oracle.
\end{theorem}

\begin{proof}
A step applies one rule to an open leaf, which becomes a closed leaf or an internal node and is
never open again. So every node is decided at most once, by one rule, and by
Lemma~\ref{lem:app-tab-branch} with at most one question. By (i) of Lemma~\ref{lem:tab-invariant}
a node at depth $t$ has space at most $M - t$, and a space is not negative: every branch has at
most $M$ edges. A node has at most two children, so a tableau has at most $2^{M+1} - 1$ nodes, and
a run has at most as many steps after \tabrule{(Start)}. As long as a leaf is open a step is
possible, because every call of the oracle returns, and a leaf that cannot be closed can be split, for
instance as in Lemma~\ref{lem:tab-guided}. So every run ends.

For the number of the nodes, consider a node of space $0$. Its two boxes are equal. By (i) it is
not a commitment child, so by (iii) its inner box is a reason, and so is its outer box: the only
rule that applies to it is \tabrule{(Reason)}, and it is never split. A node of space $1$ that is
split has no commitment child, because the space of that child would be at least $1$ and smaller
than $1$. For $s \ge 0$ let $S(s)$ be the largest number of nodes that the subtree of a node of
space at most $s$ can have. Then $S(0) = 1$ and $S(1) \le 1 + S(0) = 2$; and
$S(s) \le 1 + 2\,S(s-1)$ for $s \ge 2$, because the children of a node of space at most $s$ have
space at most $s - 1$. By induction $S(s) \le 3 \cdot 2^{s-1} - 1$ for every $s \ge 1$, since
$1 + 2\,(3 \cdot 2^{s-2} - 1) = 3 \cdot 2^{s-1} - 1$. The root has space $M$. Each node is
decided with at most one question, so the calls to the oracle are at most as many as the nodes.
\end{proof}

\begin{theorem}[Completeness]\label{thm:tab-complete}
When a run has ended, the maximal reasons for $x_0$ are exactly the boxes of the history that no
other box of the history strictly contains.
\end{theorem}

\begin{proof}
Let the run have ended, so that every leaf is closed, and let $R^*$ be a maximal reason. By (iv)
of Lemma~\ref{lem:tab-invariant} it lies between the two boxes of a leaf, which by (v) is not
closed empty. So that leaf is closed with a reason, and its outer box $U$ is in the history, hence a
reason by (ii). Since $R^* \sqsubseteq U$ and $R^*$ is maximal, $R^* = U$: the maximal reason
$R^*$ is in the history. No other box of the history strictly contains it, because every box of
the history is a reason.

Conversely, let $R$ be a box of the history that no other box of the history strictly contains.
It is a reason, by (ii), so it lies in a maximal reason $R^*$, which is in the history by the
first part. Hence $R^* = R$.
\end{proof}

The theorems hold for every run: the order of the leaves, the admissible thresholds and the
counterexamples change the tableau that is built, not its result. The proofs use no measure of the
boxes, only inclusion, and of the reasons only that they are closed downwards and that a
counterexample excludes every box in which it lies. The bound of Theorem~\ref{thm:tab-term} is on
the nodes, the worst case of a binary search of depth $M$, and the next proposition shows that it is
attained for every $M \ge 1$, for some answers of the oracle; the calls are fewer when a node asks
nothing, as in Example~\ref{ex:tab-run}.

\begin{proposition}[The bound on the nodes is attained]\label{prop:app-tab-tight}
For every $M \ge 1$ and each of the three kinds there are an ensemble with two classes and $M$
features of one threshold each, and a run of the tableau on it, with the thresholds chosen as in
Lemma~\ref{lem:tab-guided}, that has exactly $3 \cdot 2^{M-1} - 1$ nodes. For $M \ge 2$ the sample
of this run has $2^{M-1}$ reasons, one maximal reason and one minimal non-reason
\textup{(}Definition~\ref{def:en-borders}\textup{)}, and the outer boxes of the $2^{M-1}$ leaves
closed with a reason are all its reasons.
\end{proposition}

\begin{proof}
In both cases below the classes are $1$ and $2$, every feature has the threshold $\tfrac12$, and
every leaf has a distribution concentrated on one class, for which it \emph{votes}: the vector of
the leaf, hence the class of every point, is the same under the hard and under the soft vote. For
boosted trees, put the trees in the group of the class $1$, with the value $1$ on the leaves that
vote for the class $1$ and $0$ on the others, and let the constants be $b_1 = 0$ and
$b_2 = \tfrac12$; the classes are again the same, and the tree of the constants, a single leaf, is
in every profile and plays no part below.

\runin{The case $M = 1$.} One tree with one test, whose left leaf votes for the class $2$ and
whose right leaf votes for the class $1$; the sample $x_0$ goes right, and $c^* = 1$. The box
$\tabIlib$ is not a reason, and every counterexample contains the left leaf, which is outside the
profile of $I_0$. Its node $u$ is the root of the tree, and $I_0$ is above the threshold. The
commitment child would have the inner box $\tabIlib$, in which the counterexample lies: it is not
created. The renunciation child $(I_0, I_0)$ is closed with a reason. The tableau has
$2 = 3 \cdot 2^{0} - 1$ nodes.

\runin{The ensemble for $M = d \ge 2$.} The features are $1, \dots, d$, and
$x_0 = (1, \dots, 1)$. A feature is \emph{high} at a point if the point goes right at its test,
and \emph{low} otherwise; so the cell of a point on a feature is $1$ or $0$, and $x_0$ is high
everywhere. For $j = 2, \dots, d$ the tree $T_j$ tests the feature $j$ at its root and the feature
$1$ at both children of the root. Its four leaves are written $\ell^j_{s,t}$, where $s$ and $t$
are the cells of the features $j$ and $1$; the leaves $\ell^j_{s,1}$ vote for the class $1$, and
the leaves $\ell^j_{s,0}$ for the class $2$. The trees agree at every point, and the class is $1$
exactly where the feature $1$ is high. So $c^* = 1$. A box that contains $x_0$ is written as the set of the features that it frees. It
is a reason if and only if it does not free the feature $1$. So there are $2^{d-1}$ reasons; the
only maximal one frees all the features but the first, and the only minimal non-reason is $\{1\}$.

\runin{The choices.} Asked about a box $B$ that is not a reason, the oracle returns the leaves of
the point that is low exactly on the features that $B$ frees: the point of $B$ farthest from
$x_0$. A split takes a leaf of $\kappa$ in a tree $T_j$ such that the outer box frees $j$ and the
inner box does not, if there is one, and any leaf of $\kappa$ outside the profile of the inner box
otherwise.

\runin{A split.} Let $(A, B)$ be a node that is split with $\kappa$, the leaves of a point $z$;
let $z_j$ be the cell of $z$ on the feature $j$, and let $Z$ be the set of the features on which
$z$ is low. The leaves of $z$ determine its cells, so $\kappa$ lies in a box exactly when $z$ is a
point of the box, that is, when the box frees all the features of $Z$
(Lemma~\ref{lem:tab-geometry}). Hence $Z \subseteq B$; and $1 \in Z$ and $1 \notin A$, because $z$
has the class $2$ and $A$ is a reason. The leaf of $\kappa$ in $T_j$ is $\ell^j_{z_j,0}$. The
profile of $A$ in $T_j$ is $\{\ell^j_{1,1}\}$, with $\ell^j_{0,1}$ added if $j \in A$; so every
leaf of $\kappa$ is outside the profile of $A$. The parent of $\ell^j_{z_j,0}$ tests the feature
$1$, and its other child $\ell^j_{z_j,1}$ is in the profile of $A$ exactly when $z_j = 1$ or
$j \in A$. In that case $u$ is this parent, and the split is on the feature $1$. Otherwise
$j \in Z \setminus A$, the node $u$ is the root of $T_j$, below which $\ell^j_{1,1}$ is, and the
split is on the feature $j$. If the split is on a feature $j \neq 1$, the commitment child
$(A \cup \{j\}, B)$ is created, because $1 \in Z$ and its inner box does not free the feature $1$;
this inner box is a reason, so the child will be split, with the same $\kappa$. The renunciation
child $(A, B \setminus \{j\})$ has an outer box that frees the feature $1$: it is not a reason,
and the child will be split, with a new counterexample. If the split is on the feature $1$, the
renunciation child $(A, B \setminus \{1\})$ has an outer box that is a reason.

\runin{The count.} In this run $Z = B$ at every node that is split: the oracle returns the point
that is low on all of $B$, and a commitment child has the outer box and the counterexample of its
parent. Let $k$ be the number of the features other than $1$ that are in $B$ and not in $A$. If
$k \ge 1$, the split takes a leaf in a tree $T_j$ with $j \in B \setminus A$; since
$j \in Z \setminus A$, the split is on $j$. Both children exist, both will be split, and both have
$k - 1$ in the place of $k$. If $k = 0$, then $B = A \cup \{1\}$, and for every $j \ge 2$ either
$j \in A$ or $z_j = 1$: the split is on the feature $1$. The commitment child would have the inner
box $B$, in which $\kappa$ lies, and it is not created. The renunciation child is $(A, A)$, closed
with a reason. So the subtree of a node that is split has $N(k)$ nodes, of which $r(k)$ are leaves
closed with a reason, where $N(0) = 2$, $r(0) = 1$, $N(k) = 1 + 2N(k-1)$ and
$r(k) = 2\,r(k-1)$: that is, $N(k) = 3 \cdot 2^{k} - 1$ and $r(k) = 2^k$. The root is split, with
$k = d - 1$. The $2^{d-1}$ leaves closed with a reason have pairwise different outer boxes: an
outer box that is a reason lies between the two boxes of its leaf, and by (iv) of
Lemma~\ref{lem:tab-invariant} between those of no other leaf. These boxes are reasons, and there are
$2^{d-1}$ reasons in all.
\end{proof}

The run of the proposition depends on the answers of the oracle and on the leaves chosen, which
the calculus does not fix. On the same ensembles, if the oracle returns the leaves of the point
that is low on the feature $1$ only, the point of the class $2$ nearest to $x_0$, every run with the
thresholds of Lemma~\ref{lem:tab-guided} has two nodes: the first split is on the feature $1$,
whatever leaf it takes, its commitment child is not created, and its renunciation child is closed
with the maximal reason.

\subsection{The memory}\label{sec:tab-memory}

The memory (Definition~\ref{def:tab-memory}) closes leaves and never opens one, and no split takes its
counterexample from it.

\begin{proposition}[The memory only spares questions]\label{prop:app-tab-memory}
Let the oracle be exact, and consider a run of \tabproc{Branch} with the lines of the memory.
If the answer of the oracle depends only on the box asked, and the threshold of a split only on the
corridor and on the counterexample, the run builds the same tableau, with the same history, as the
run without the memory that decides the same leaves in the same order, and it asks the oracle at
most as many times.
\end{proposition}

\begin{proof}
By induction on the steps, the two runs have the same tableau, the same counterexamples
carried by its nodes, and the same history. Consider the calls of the two runs on the same leaf.
Each applies a rule whose side conditions hold (Lemma~\ref{lem:app-tab-branch}), and the side
conditions of \tabrule{(Reason)}, of \tabrule{(Empty)} and of \tabrule{(Split)} exclude one
another: the two calls apply the same rule. If the rule is \tabrule{(Split)} on a commitment
child, both use the counterexample that the child carries. If it is \tabrule{(Split)} on the root
or on a renunciation child, both have asked the oracle about the same outer box and have received
the same counterexample. So the thresholds and the children are the same, and so is what enters
the history. A call with the memory asks the oracle only where the call without it does.
\end{proof}

The memory can also be compiled into decision diagrams
\citep{bryant1986}, so that several known reasons can answer together.

\subsection{One measure only}\label{sec:tab-measure}

For one measure $\rho$ of Proposition~\ref{prop:rea-monotone} the tableau is itself a branch and bound:
every reason between the two boxes of a leaf has value at most $\rho(\tabup)$, so the leaf can be
closed with no question when a reason of the history already has this value or a larger one. The run
then ends with an optimum of $\rho$, and in general without the complete list. Stopped before the
end, the run also bounds the optimum: no reason has a value above both the best one found and the
largest $\rho(\tabup)$ of the open leaves. For the number of constrained features, the run of
Example~\ref{ex:tab-run} ends at step~4, with three calls to the oracle in place of five.
\section{Anytime certification and cost}\label{sec:anytime}

A run of the tableau can be stopped at any moment. What has it established by then, and at what
cost? Apart from Propositions~\ref{prop:any-first} and~\ref{prop:any-delay}, which assume a depth-first run with the commitment child first, and from
Proposition~\ref{prop:app-any-meets}, which fixes the splits and what the oracle returns, the answers hold for every run, whatever its order, its oracle and its thresholds, with or
without the memory.

\subsection{Three levels}\label{sec:any-levels}

\begin{definition}[State, certificate, three levels]\label{def:any-levels}
The \emph{state} of a run at a moment is its history together with the corridors of its open
leaves. A \emph{certificate} of a statement about the ensemble is a property of the state that
implies the statement and is tested on the boxes of the state, with no call to the oracle. The
output of a run has three levels, each with its certificate:
\begin{center}\footnotesize
\begin{tabular}{@{}p{0.21\textwidth}p{0.40\textwidth}p{0.32\textwidth}@{}}
\toprule
Level & Certificate & What it establishes \\
\midrule
\raggedright a box $R$ is \emph{found} & \raggedright $R$ is in the history & \raggedright $R$ is a
reason (Lemma~\ref{lem:tab-invariant}) \tabularnewline
\raggedright a found box $R$ is \emph{certified maximal} & \raggedright (a) no other box of the
history strictly contains $R$, and (b) $R$ is contained in the outer box of no open leaf &
\raggedright $R$ is a maximal reason, from that moment on (Theorem~\ref{thm:any-certificate},
Corollary~\ref{cor:any-stable}) \tabularnewline
\raggedright the enumeration is \emph{complete} & \raggedright no leaf is open & \raggedright the
certified boxes are exactly the maximal reasons (Corollary~\ref{cor:any-stable}) \tabularnewline
\botrule
\end{tabular}
\end{center}
\end{definition}

The levels are three strengths of an answer to why $x_0$ has the class $c^*$. A found box is a
sufficient condition: every point of it has the class $c^*$. A box certified maximal cannot be
weakened: no interval of it can be widened without letting in a point of another class. When the
enumeration is complete the answer has no gap: the list settles by containment whether any given
box around $x_0$ is a reason (Section~\ref{sec:rea-reasons}).

\subsection{Nodes and splits}\label{app:any-nodes}

In the proofs of this section a \emph{run} is a run of the
tableau of Section~\ref{sec:tableau} with an exact oracle (Definition~\ref{def:tab-oracle}), with
or without the memory. The corridor of a node $v$ is written $(I_v, I_v^{\uparrow})$.
At a moment of a run a node is an open leaf, a leaf closed with a reason, a leaf closed empty, or
a \emph{split} node, to which the rule \textsc{(Split)} was applied. It is \emph{decided} if it is
not an open leaf. A decided node stays as it is, and a new node is a child of the node that the
step splits. By Lemma~\ref{lem:tab-invariant}, the inner box of the root and of every renunciation
child is a reason, and a commitment child carries a counterexample that lies in its outer box,
which is therefore not a reason (Lemma~\ref{lem:tab-cex}). So:
\begin{enumerate}[label=(N),nosep,leftmargin=*]
\item a leaf closed with a reason is the root or a renunciation child, and a leaf closed empty is
  a commitment child.
\end{enumerate}
Let a node with the corridor $(I, I^{\uparrow})$ be split on the threshold $\theta$, and let $I'$
and $I^{\uparrow\prime}$ be the boxes of Definition~\ref{def:tab-rules}. A box that contains a box
which crosses $\theta$ crosses $\theta$ as well, and $I^{\uparrow\prime}$ does not cross $\theta$.
With Lemma~\ref{lem:app-tab-partition}, this gives three facts.
\begin{enumerate}[label=(S\arabic*),nosep,leftmargin=*]
\item $I \sqsubseteq I'$ and $I^{\uparrow\prime} \sqsubseteq I^{\uparrow}$. So, from a node to a
  descendant of it, the inner boxes grow and the outer boxes shrink.
\item A box that lies between $I$ and $I^{\uparrow}$ lies between $I'$ and $I^{\uparrow}$, the two
  boxes of the commitment child, if it crosses $\theta$, and between $I$ and
  $I^{\uparrow\prime}$, those of the renunciation child, if it does not. No box that crosses
  $\theta$ lies in $I^{\uparrow\prime}$.
\item If $I'$ is not a reason, as when the commitment child is not created, no reason that lies
  between $I$ and $I^{\uparrow}$ crosses $\theta$: it would contain $I'$, which would be a reason by
  Proposition~\ref{prop:rea-down}.
\end{enumerate}

\subsection{The certificate}\label{app:any-certificate}

\begin{theorem}[Completeness so far]\label{thm:any-sofar}
At every moment of a run, every reason lies between the two boxes of exactly one leaf; if the leaf
is closed, its outer box is a found reason containing it. So a maximal reason not yet found lies
between the two boxes of exactly one open leaf, and a box around $x_0$ that lies in no found box
and between the two boxes of no open leaf is not a reason.
\end{theorem}

\begin{proof}
By Lemma~\ref{lem:tab-invariant}, at every moment every reason $R$ lies between the two boxes of
exactly one leaf $w$, no reason lies between the two boxes of a leaf closed empty, and the outer box
of a leaf closed with a reason is in the history. So, if $w$ is closed, it is closed with a reason, and
$I_w^{\uparrow}$ is a box of the history, hence a found reason (Theorem~\ref{thm:tab-sound}), with
$R \sqsubseteq I_w^{\uparrow}$. Let now $R$ be maximal and not found. If $w$ were closed, the
reason $I_w^{\uparrow}$ would contain $R$ and so be equal to it, and $R$ would be found: hence $w$
is open. Finally, let $J$ be a box that contains $x_0$. If $J$ is a reason, it lies between the
two boxes of a leaf, which is open, or is closed and has as its outer box a found box that
contains $J$. So a box that lies between the two boxes of no open leaf and in no found box is not a
reason.
\end{proof}

The theorem restates Lemma~\ref{lem:tab-invariant} for the reasons not yet found: the open corridors
are a map of what is left.

\begin{theorem}[Certificate of maximality]\label{thm:any-certificate}
At every moment of a run, a box that is certified maximal is a maximal reason for $x_0$.
\end{theorem}

\begin{proof}
Let $R$ be certified maximal at a moment. It is in the history, so it is a reason
(Theorem~\ref{thm:tab-sound}). Suppose that a reason $R' \neq R$ contains $R$. By
Theorem~\ref{thm:any-sofar}, $R'$ lies between the two boxes of one leaf $w$. If $w$ is closed,
$I_w^{\uparrow}$ is a box of the history with $R \sqsubseteq R' \sqsubseteq I_w^{\uparrow}$; it is
not $R$, because it contains $R'$, and it strictly contains $R$, against (a). If $w$ is open,
then $R \sqsubseteq R' \sqsubseteq I_w^{\uparrow}$, against (b). So no other reason contains $R$.
\end{proof}

\begin{corollary}[Stability]\label{cor:any-stable}
A box that is certified maximal at a moment of a run is certified maximal at every later moment.
When the enumeration is complete, the certified boxes are exactly the maximal reasons for $x_0$.
\end{corollary}

\begin{proof}
We use one fact here and in the proof of Lemma~\ref{lem:app-any-exact}. Let $t$ be a moment, and let $x$ be a node of the tableau of a later
moment that is not decided at $t$: it is an open leaf at $t$, or it does not exist at $t$. Going
up from $x$, let $y$ be the first node that exists at $t$. Then $y$ is an open leaf at $t$, and
$I_x^{\uparrow} \sqsubseteq I_y^{\uparrow}$ by (S1). This is clear if $y = x$. If $y \neq x$, the
child of $y$ towards $x$ does not exist at $t$; a split creates the children of a node together,
so $y$ is not split at $t$, and it is not closed at $t$, because it is split later.

Let $R$ be certified maximal at $t$, and let $t'$ be a later moment. By
Theorem~\ref{thm:any-certificate}, $R$ is a maximal reason. The history only grows, so $R$ is in
it at $t'$, and (a) holds at $t'$, because the boxes of the history are reasons and no other
reason contains $R$. For (b), let $x$ be an open leaf at $t'$. It is not decided at $t$, because
a decided node stays as it is. With $y$ as above, (b) at $t$ gives
$R \not\sqsubseteq I_y^{\uparrow}$, hence $R \not\sqsubseteq I_x^{\uparrow}$. When the enumeration
is complete, every maximal reason is in the history (Theorem~\ref{thm:tab-complete}); it
satisfies (a) because it is maximal, and (b) because no leaf is open. Conversely, a certified box
is a maximal reason.
\end{proof}

The certificate is sufficient, not necessary. After step~2 of Example~\ref{ex:tab-run}, $R_1$ is
found and maximal but lies in the outer box of the open leaf $(R_2, I_{\mathrm{lib}})$; it is
certified after step~3. The exact test, that none of the up to
$2m$ extensions by one cell is a reason (Definition~\ref{def:rea-maximal}), costs as many calls,
and the certificate none.

\begin{lemma}[The exact moment]\label{lem:app-any-exact}
Let a run end, let $R$ be a maximal reason, and let $X_R$ be the set of the nodes of the final
tableau whose outer box contains $R$. At a moment $t$ of the run, $R$ is certified maximal if and
only if every node of $X_R$ exists and is decided at $t$.
\end{lemma}

\begin{proof}
Suppose that every node of $X_R$ exists and is decided at $t$. Condition (a) holds, because $R$
is maximal and the history holds only reasons. An open leaf $x$ at $t$ is not in $X_R$, that is,
$R \not\sqsubseteq I_x^{\uparrow}$: this is (b). And $R$ is found. Indeed, at the end $R$ lies
between the two boxes of one leaf $w$, closed with a reason (Theorem~\ref{thm:any-sofar}), and
$I_w^{\uparrow}$ is a reason that contains $R$: it is $R$. So $w$ is in $X_R$; it is decided at
$t$, hence closed, and $R$ was found, at the latest when the rule \textsc{(Reason)} closed it. Conversely, let $R$ be
certified at $t$, and suppose that a node $x$ of $X_R$ is not decided at $t$. By the fact in the
proof of Corollary~\ref{cor:any-stable}, some leaf $y$ that is open at $t$ has
$R \sqsubseteq I_x^{\uparrow} \sqsubseteq I_y^{\uparrow}$, against (b).
\end{proof}

In Example~\ref{ex:tab-run} the nodes whose outer box contains $R_1$ are the root and its two
children, all decided after step~3. Those whose outer box contains $R_2$ are all the nodes but
$(I_0, R_1)$: $R_2$ is found at step~3 and certified at the end, three steps later.

\subsection{A run can be checked}\label{sec:any-check}

What a run has established at a moment assumes that the answers of its oracle were exact, and nothing
else. That the boxes found are reasons, and that every reason lies in one of them or between the
two boxes of an open leaf, rest on different grounds. The first is a statement of \coNP{} about each box alone, which can be put again to any exact
procedure for Problem~\ref{prob:cx-verify}. The second rests on the tableau, which keeps a ground for
every case: a found reason where a leaf closed with one, a counterexample where a leaf closed empty or
a commitment child was not created. When the counterexamples have $n$ leaves, each is checked by one
evaluation of the ensemble.

\begin{proposition}[A tableau can be checked]\label{prop:app-any-check}
Let $\mathcal{T}$ be a finite tree whose nodes are labelled by corridors, with the root labelled
$(I_0, \tabIlib)$, in which every node is of one of four kinds:
\begin{enumerate}[label=\textup{(\arabic*)},nosep]
\item a leaf marked \emph{reason};
\item a leaf marked \emph{empty}, given with a counterexample that lies in its inner box;
\item a leaf marked \emph{open};
\item a node with a label $(I, \tabup)$, given with a threshold admissible for it, which has
      either two children, labelled $(I, \tabupp)$ and $(I', \tabup)$, or the first of them only,
      and is then given with a counterexample that lies in $I'$.
\end{enumerate}
Let $\mathcal{U}$ be the set of the outer boxes of the leaves marked reason.
\begin{enumerate}[label=\textup{(\roman*)},nosep]
\item Every reason lies in a box of $\mathcal{U}$ or between the two boxes of a leaf marked open. A
      maximal element of $\mathcal{U}$ that is a reason, and lies in the outer box of no leaf marked
      open, is a maximal reason. If no leaf is marked open and the maximal elements of $\mathcal{U}$
      are reasons, they are exactly the maximal reasons for $x_0$.
\item At every moment of a run, the tableau, with its open leaves marked open and with the
      counterexamples that the run has used, is a tree of this form, the boxes of $\mathcal{U}$ are
      reasons, and every box that is certified maximal is a maximal element of $\mathcal{U}$ that lies
      in the outer box of no leaf marked open.
\item If every counterexample given has $n$ leaves, whether a labelled tree is of this form is
      decided in time polynomial in its size and in the size of the ensemble.
\end{enumerate}
\end{proposition}

\begin{proof}
(i) Let $R$ be a reason. It lies between the two boxes of the root. If it lies between those of a node of the kind (4), it lies
between $I$ and $\tabupp$ or between $I'$ and $\tabup$, by Lemma~\ref{lem:app-tab-partition}; in the
second case $I'$ is a reason, no counterexample lies in it, and the node has its second child. So $R$
lies between the two boxes of a child of the node and, going down, between those of a leaf. The leaf
is not marked empty, because its inner box, which $R$ contains, is a reason. If it is marked reason,
its outer box is a box of $\mathcal{U}$ that contains $R$. This is the first claim.

For the second, let $U$ be a maximal element of $\mathcal{U}$ that is a reason and lies in the outer
box of no leaf marked open, and let $R$ be a reason that contains $U$. If $R$ lay between the two boxes of a leaf
marked open, $U$ would lie in its outer box, which is excluded. So $R$ lies in a box of
$\mathcal{U}$, which contains $U$ and hence is $U$: so $R = U$, and $U$ is a maximal reason. If no
leaf is marked open and the maximal elements of $\mathcal{U}$ are reasons, this holds for each of
them; conversely, a maximal reason lies in a box of $\mathcal{U}$, hence in a maximal element of
$\mathcal{U}$, which is a reason, and is that element.

(ii) A leaf closed empty has a counterexample that lies in its inner box, the one that the oracle
returned or the one that the first test of the memory met in $\tabK$. A node that has been split has
its threshold, and if its commitment child was not created the counterexample of the split lies in
$I'$. So the tableau is a tree of this form, and the boxes of $\mathcal{U}$ are reasons by
Theorem~\ref{thm:tab-sound}. Let $R$ be certified maximal. By Theorem~\ref{thm:any-sofar} it lies
between the two boxes of one leaf. The leaf is not open, by the condition (b) of
Definition~\ref{def:any-levels}, and it is not closed empty, because its inner box, which $R$
contains, is a reason. So it is closed with a reason, and its outer box is a box of
the history that contains $R$: by the condition (a), it is $R$. Hence $R$ is in $\mathcal{U}$, and
(a) and (b) give the rest, because $\mathcal{U}$ is part of the history.

(iii) That a label is a corridor, that a threshold is admissible and that the children have the boxes
of Definition~\ref{def:tab-rules} are comparisons of indices. That a set of leaves lies in a box is
read off the profile of the box, which is computed from the tests. A set of $n$ leaves that some
point reaches has one leaf in each tree, and all the points that reach it have the same class. So it
is a counterexample if and only if the boxes of its leaves have a point in common, which is decided
feature by feature, and the vote on its leaves is not $c^*$. A leaf marked reason or open
has nothing more to check.
\end{proof}

So the tableau built so far reduces the claim that a certified box is a maximal reason to the claim
that it is a reason, one question of Problem~\ref{prob:cx-verify}; when the run has ended, the claim
that a list is the set of all the maximal reasons takes one question for each box of the list. The
reduction is checked without the oracle. Maximality is $\DP$-complete to decide
(Theorem~\ref{thm:cx-recognise}); here it rests on one answer, ``this box is a reason''. The tableau
itself can be large, as the run of Proposition~\ref{prop:app-tab-tight} shows.

\subsection{The first certificate}\label{app:any-first}

\begin{proposition}[The first certificate]\label{prop:any-first}
Let $M \ge 1$, and let a run be depth first with the commitment child first: it always decides the
open leaf created last and, of the two children of a split, the commitment child first. The first
leaf that
it closes with a reason has a maximal reason as its outer box, certified maximal at that moment.
By then the run has decided at most $2M$ nodes and made at most $2M - 1$ calls to the oracle, and
no box was certified before.
\end{proposition}

\begin{definition}[First branch]\label{def:app-any-branch}
The \emph{first branch} of a run that has ended is the path $v_0, v_1, \dots, v_t$ of its tableau
that starts at the root $v_0$ and goes on from every split node $v_s$: to the commitment child of
$v_s$, if that child was created and its inner box is a reason, and to the renunciation child of
$v_s$ otherwise. A commitment child of a node of the branch that is not on the branch \emph{hangs
off} it.
\end{definition}

\begin{lemma}[The first branch]\label{lem:app-any-branch}
Let $M \ge 1$, and let $v_0, \dots, v_t$ be the first branch of a run that has ended.
\begin{enumerate}[label=\textup{(\roman*)},nosep,leftmargin=*]
\item The node $v_t$ is a leaf closed with a reason, and its outer box $R^*$ is a maximal reason.
\item If $v_{s+1}$ is the commitment child of $v_s$, the outer box of the renunciation child of
  $v_s$ does not contain $R^*$.
\item A node that hangs off the branch is a leaf closed empty.
\item $t \le M$, and the branch and the nodes that hang off it are at most $2M$ nodes.
\end{enumerate}
\end{lemma}

\begin{proof}
(i) The branch goes on from every split node, so $v_t$ is a leaf, closed because the run has
ended. If $v_t$ were a commitment child, its inner box would be a reason, by the definition of
the branch, and it would not be closed empty; by (N) it would not be closed at all. So $v_t$ is
the root or a renunciation child, closed with a reason, and $R^* = I_{v_t}^{\uparrow}$ is a
reason. Let $R$ be a reason that contains $R^*$. We show by induction on $s$ that $R$ lies between
the two boxes of $v_s$; for $s = t$ this gives $R \sqsubseteq R^*$, so $R = R^*$, and $R^*$ is
maximal. Every reason lies between the two boxes of the root. Let $R$ lie between those of $v_s$,
with
$s < t$, and let $\theta$ be the threshold on which $v_s$ is split. If $v_{s+1}$ is the commitment
child, its inner box crosses $\theta$ and, by (S1), is contained in
$I_{v_t} \sqsubseteq R^* \sqsubseteq R$; so $R$ crosses $\theta$, and it lies between the two boxes
of $v_{s+1}$ by (S2). If $v_{s+1}$ is the renunciation child, the inner box of the commitment child
is not a reason: either the child was not created, or the branch did not take it. By (S3), $R$
does not cross $\theta$, and it lies between the two boxes of $v_{s+1}$ by (S2).

(ii) By the first case above with $R = R^*$, the box $R^*$ crosses $\theta$, and by (S2) no box
that crosses $\theta$ is contained in the outer box of the renunciation child.

(iii) Such a node was created, and its inner box is not a reason. So it is not split, and by (N)
it is not closed with a reason: at the end it is closed empty.

(iv) By Lemma~\ref{lem:tab-invariant}, a node at depth $s$ has space at most $M - s$, and a
commitment child has space at least $1$. So $t \le M$. Each of $v_0, \dots, v_{t-1}$ has at most
one child that hangs off the branch, which makes at most $2t + 1$ nodes, and $2t + 1 \le 2M - 1$
if $t \le M - 1$. If $t = M$, the node $v_{M-1}$ has no commitment child, since such a child would
be at depth $M$, with space at most $0$; the nodes are then at most $(M + 1) + (M - 1) = 2M$.
\end{proof}

\begin{proof}[Proof of Proposition~\ref{prop:any-first}]
The run ends (Theorem~\ref{thm:tab-term}); let $v_0, \dots, v_t$ be its first branch. We show
that, until $v_t$ is closed, the run decides the nodes of the branch in their order and, between
them, the nodes that hang off it, and nothing else. The root is decided first. Let the run have
just split $v_s$. The open leaves created last are the children of $v_s$, and the run decides the
commitment child $c$ first, if it was created. If the inner box of $c$ is a reason, $c$ is
$v_{s+1}$. If it is not, $c$ hangs off the branch and is closed empty; it has no children, so the
open leaf created last is now the renunciation child of $v_s$, which is $v_{s+1}$ and is decided
next. If $c$ was not created, the renunciation child is $v_{s+1}$ and is decided next. A node
$v_{s+1}$ with $s + 1 < t$ is split when it is decided, and the argument repeats. No node decided
before $v_t$ is closed with a reason: the nodes $v_s$ with $s < t$ are split, and the others are
closed empty. So $v_t$ is the first leaf closed with a reason, its outer box $R^*$ is a maximal
reason, and the nodes decided up to that moment are those of the branch and those that hang off
it: at most $2M$, by Lemma~\ref{lem:app-any-branch}. Each is decided with at most one call to the
oracle (Theorem~\ref{thm:tab-term}). If they are $2M$, then $t = M$, by the proof of
Lemma~\ref{lem:app-any-branch}(iv); so $v_t$ is at depth $M$ and has space $0$
(Lemma~\ref{lem:tab-invariant}), its two boxes are equal, and nothing is asked about it
(Section~\ref{app:tab-invariant}). So the calls are at most $2M - 1$.

At that moment $R^*$ is in the history, and (a) holds because $R^*$ is maximal. Every node that
was created is decided, except the renunciation children of the nodes $v_s$ that the branch leaves
through their commitment child. These are the open leaves, and by
Lemma~\ref{lem:app-any-branch}(ii) the outer box of none of them contains $R^*$: this is (b), and
$R^*$ is certified maximal.

At an earlier moment, let $v_s$ be the last node of the branch that exists. It is an open leaf:
otherwise it would be split, since $v_t$ is not yet closed, and $v_{s+1}$ would exist. By (S1) its
outer box contains $I_{v_t}^{\uparrow} = R^*$. The boxes found so far are inner boxes of
commitment children on the branch, so by (S1) they are contained in
$I_{v_t} \sqsubseteq R^*$, hence in the outer box of the open leaf $v_s$: none of them satisfies
(b).
\end{proof}

\begin{remark}[The bounds are attained; the two counts]\label{rem:app-any-first}
Let $m \ge 1$. Take $m$ features with one threshold each, the sample $x_0$ below every threshold,
the classes $1$ and $2$, and the forest under the hard vote with one stump for every feature,
whose leaf for the points below the threshold votes for the class $1$ and the other for the class
$2$, and with $m - 1$ trees without tests that vote for the class $2$. A point that is above $h$
thresholds has $m - h$ votes for the class $1$ and $m - 1 + h$ for the class $2$: the class is $1$
exactly below all the thresholds, the only reason is $I_0$, and $M = m$. Let the oracle return the
leaves of the point of the box that is above every threshold that the box crosses, and let each
split be that of Lemma~\ref{lem:tab-guided} for the leaf of the counterexample, outside the
profile of the inner box, whose stump has the least index. The first branch then goes down from the root through $m$ renunciation children, and
its splits are on the thresholds of the features $1, \dots, m$ in this order; each of its first
$m - 1$ nodes has a commitment child, which is closed empty; and its last node is $(I_0, I_0)$. So the depth-first run decides $2M$
nodes up to its first certificate, and these are the whole tableau: the bound of
Proposition~\ref{prop:any-first} on the nodes is attained, for every $M \ge 1$. Every leaf of this forest is one-hot, so the same holds under the soft vote and
for the boosted trees that have a copy of every tree for each class
(Lemma~\ref{lem:app-ens-transfer}). Nothing is asked about a node whose two boxes are equal
(Section~\ref{app:tab-invariant}), so the calls of this run are $2M - 1$: the bound of
Proposition~\ref{prop:any-first} on the calls is attained as well.

The count is linear in $M$, as for one widening. But it is not to be read against the at most $M$ calls of $\textsc{Widen}(I_0)$
(Theorem~\ref{thm:cx-find}) as if the two were in one currency, because \textsc{Widen} needs only
a yes or a no from its oracle. And neither count is always the smaller. On the family above
$\textsc{Widen}(I_0)$ makes $M$ calls, one refusal for each feature. On an ensemble in which
$I_{\mathrm{lib}}$ is a reason the tableau makes one call, and $\textsc{Widen}(I_0)$ makes $M$.
\end{remark}

\subsection{The delay of a certificate}\label{app:any-delay}

\begin{proposition}[The delay of a certificate]\label{prop:any-delay}
Let $M \ge 1$, and let a run be depth first with the commitment child first. Every maximal reason is
certified maximal at the moment when a leaf is closed with it, and the run decides at most $2M - 2$
nodes after the one that finds it, up to and including that leaf.
\end{proposition}

\begin{proof}
Let $R$ be a maximal reason. The run ends (Theorem~\ref{thm:tab-term}), and then $R$ lies between
the two boxes of exactly one leaf $w$, which is closed; its outer box is a reason that contains $R$
(Theorem~\ref{thm:any-sofar}), so it is $R$. No other leaf is closed with $R$, because $R$ would lie
between its two boxes as well.

\runin{The certificate.} Take the moment when $w$ has just been closed. Condition~(a) holds, because
$R$ is maximal and the history holds only reasons. For~(b), let $x$ be an open leaf. The run is depth
first: when it splits a node it decides one of the children at once, with everything below it, and
only then the other. So the parent of $x$ is on the branch of $w$, the child of it that was decided
first is on this branch too, and that child is the commitment child $y$, while $x$ is the
renunciation child. Let $\theta$ be the threshold of the split. The inner box of $y$ crosses
$\theta$; the inner box of $w$ contains it, by (S1), and $R$ contains the inner box of $w$: so $R$
crosses $\theta$. The outer box of $x$ does not cross $\theta$, so it does not contain $R$.

\runin{The delay.} If $R$ enters the history when $w$ is closed, it is found and certified at the
same node. Otherwise it entered the history before, as the inner box of a commitment child $v$ that
was split. Then $R$ lies between the two boxes of $v$, and $w$ is below $v$. Follow the branch from
$v$ to $w$. As long as it takes renunciation children the inner box is still $R$. A commitment child
of a node with the inner box $R$ has an inner box that strictly contains $R$, which is not a reason:
it is closed empty. So the branch from $v$ to $w$ takes renunciation children only, and every other
node below $v$ is a commitment child closed empty that hangs off it. The space of $v$ is at most
$M - 1$, and it decreases by at least one along each edge (Lemma~\ref{lem:tab-invariant}): the branch
has at most $M - 1$ nodes below $v$, and at most as many hang off it. The run decides all of them
right after $v$, and $w$ is the last.
\end{proof}

So a
run of this kind, stopped at any moment, has certified every maximal reason that it found more than
$2M - 2$ nodes before.

\subsection{Nodes for each reason closed on}\label{app:any-pernode}

\begin{proposition}[Nodes for each reason closed on]\label{prop:any-pernode}
At the end of a run let $N$ leaves be closed with a reason. Their outer boxes are $N$ distinct
reasons and every maximal reason is one of them, so $N$ lies between $|\mathrm{Max}|$ and the
number of all the reasons for $x_0$. If $M \ge 1$, the tableau has at most $2MN$ nodes, and the
run has made at most $2MN$ calls to the oracle.
\end{proposition}

\begin{proof}
Let the run have ended, and call \emph{reason leaves} the $N$ leaves closed with a reason. Their
outer boxes are reasons (Theorem~\ref{thm:tab-sound}). If two reason leaves had the same outer box
$U$, the reason $U$ would lie between the two boxes of both, against Lemma~\ref{lem:tab-invariant}:
so the outer boxes are $N$ distinct reasons. A maximal reason lies between the two boxes of one
leaf, which is closed with a reason, and it is the outer box of that leaf (Theorem~\ref{thm:any-sofar}). So
$N$ is at least $|\mathrm{Max}|$ and at most the number of the reasons.

Let $M \ge 1$. Every node is now a split node, a reason leaf or a leaf closed empty, and by (N) a
reason leaf is the root or a renunciation child, and a leaf closed empty is a commitment child. A
split node always has a renunciation child. From a split node $v$, follow the renunciation
children: the path leaves the split nodes after at most $M$ edges (Theorem~\ref{thm:tab-term}), at
a renunciation child that is not split, that is, at a reason leaf $\lambda(v)$. Define a map
$\varphi$ from the nodes to the reason leaves: $\varphi(w) = w$ for a reason leaf $w$;
$\varphi(v) = \lambda(v)$ for a split node $v$; and $\varphi(z) = \lambda(v)$ for a leaf $z$
closed empty, where $v$ is its parent. The number of the nodes is the sum, over the reason leaves
$w$, of the sizes of the sets $\varphi^{-1}(w)$. Fix $w$. The split nodes of $\varphi^{-1}(w)$ are
the nodes $a_1, \dots, a_k$ met going up from $w$ through renunciation children: $a_1$ is the
parent of $w$, and $a_{i+1}$ is the parent of $a_i$ if $a_i$ is a renunciation child.
So $k$ is at most the depth of $w$, which is at most $M$. The leaves closed empty of
$\varphi^{-1}(w)$ are commitment children of $a_1, \dots, a_k$, at most one for each. Hence
$\varphi^{-1}(w)$ has at most $2k + 1$ nodes, and $2k + 1 \le 2M - 1$ if $k \le M - 1$. If
$k = M$, the node $a_1$ is at depth $M - 1$ and has no commitment child, as in the proof of
Lemma~\ref{lem:app-any-branch}(iv), and $\varphi^{-1}(w)$ has at most $1 + M + (M - 1) = 2M$
nodes. In all, the tableau has at most $2MN$ nodes, and every node costs at most one call to the
oracle (Theorem~\ref{thm:tab-term}).
\end{proof}

A leaf closed empty is charged to the reason leaf of its parent, and a commitment child that was
split to its own: charging to $w$ every commitment child of $a_1, \dots, a_k$ would count the
second kind twice. The bound on the nodes is attained with $N = 1$, by the run of
Remark~\ref{rem:app-any-first}. Both ends of the interval for $N$ occur. In
Example~\ref{ex:tab-run}, $N = 2 = |\mathrm{Max}|$, with six nodes and $M = 4$. In the run of
Proposition~\ref{prop:app-tab-tight}, $N = 2^{M-1}$ is the number of all the reasons; there the oracle returns the leaves of
the point that is low on every feature that the box frees, and on the same ensemble the tableau
has two nodes when it returns those of the point that is low on the first feature only. So $N$,
and with it the bound, depend on answers that the tableau does not choose, and on the leaf that
each split takes.

\subsection{What a procedure of this kind must cost}\label{app:any-angluin}

The tableau learns the classes only from the oracle. What must this cost?

\begin{proposition}[after \citealp{angluin1988}, Lemma~1 and Theorem~2]\label{prop:any-angluin}
For every $p \ge 1$ and each of the three kinds there is an ensemble $E_0$ with two classes, $2p$
features of one threshold each, $p$ maximal reasons and $2^p$ minimal non-reasons, with this
property. A procedure that finds the maximal reasons of every ensemble, and learns the classes only
by asking whether a box is a reason (Definition~\ref{def:tab-oracle}) or what the class of a point
is, receives on $E_0$ at least $2^p$ answers that are a counterexample or a class, even if it knows
the trees and their tests.
\end{proposition}

\begin{definition}[Procedures that learn from the oracle]\label{def:app-any-model}
A \emph{skeleton} consists of the features with their thresholds, the trees with their tests, the
kind of the ensemble, the classes, for boosted trees the group of every tree, and a sample $x_0$
with a class $c^*$. An \emph{instance} of the skeleton is an ensemble that adds to it the values
in the leaves, and in which $x_0$ has the class $c^*$. A \emph{procedure} receives a skeleton and
learns about the instance through two kinds of question only. It asks whether a box that contains
$x_0$ is a reason of the instance, and the oracle of Definition~\ref{def:tab-oracle} answers that
it is, or returns a counterexample of the instance that lies in the box, any one. Or it asks
for the class of a point in the instance: this is the \emph{evaluation of a point}. A question is
\emph{informative} if it is the evaluation of a point or if it is answered with a counterexample.
A procedure, which may toss coins, is \emph{correct} on a set of instances of one skeleton if on
each of them it halts and outputs the set of the maximal reasons for $x_0$, whatever the oracle
answers and whatever the outcomes of the coins.
\end{definition}

The tableau is such a procedure, correct on all the instances of every skeleton: it computes the
profiles, the node of a split and the tests of the memory from the tests of the trees, and it
asks about boxes only.

\runin{The family.}
Fix $p \ge 1$. There are $2p$ features $a_1, b_1, \dots, a_p, b_p$ with one threshold each, and
the classes $1$ and $2$. A point is \emph{high} on a feature if it is above its threshold, and
\emph{low} otherwise; $x_0$ is high on every feature. The \emph{pair tree} $P_j$ tests $a_j$ at
its root. A point that is low on $a_j$ reaches the leaf $A_j$; a point that is high on $a_j$ goes
to a test on $b_j$, and reaches the leaf $B_j$ if it is low on $b_j$ and the leaf $C_j$ otherwise.
The skeleton, under the hard vote, has $p$ copies of every pair tree, numbered pair by pair, and
then $(p - 1)^2$ trees without tests. In the instance $E_0$ the leaves $A_j$ and $B_j$ vote for
the class $2$, and the leaves $C_j$ and the trees without tests for the class $1$. A
\emph{choice} $T = (t_1, \dots, t_p)$ takes one feature $t_j \in \{a_j, b_j\}$ in every pair; the
\emph{chosen leaf} of the pair $j$ is $A_j$ if $t_j = a_j$, and $B_j$ if $t_j = b_j$. The instance
$E_T$ is $E_0$ with one change for every pair: in the last copy of $P_j$, the chosen leaf votes
for the class $1$. Every leaf of these forests is one-hot. So the same forests under the soft
vote, and the boosted trees that have a copy of every tree for each class, have the same tests
and the same scores (Lemma~\ref{lem:app-ens-transfer}): they are the instances of a skeleton of
each of the other two kinds. What follows uses the trees only through the facts that a copy of
$P_j$ has the tests and the leaves of $P_j$ and that a tree without tests has one leaf, and it
uses the instances only through the classes of the cell vectors: it holds for the three kinds.

A box that contains $x_0$ is given by the set of the features that it \emph{frees}, those whose
threshold it crosses, and a cell vector by the set of the features on which it is low. A pair is
\emph{high} in a cell vector if the cell vector is high on both its features. For a choice $T$,
let $U_T$ be the set of the cell vectors that reach the chosen leaf of every pair, that is, the
cell vectors that are low on $a_j$ where $t_j = a_j$, and high on $a_j$ and low on $b_j$ where
$t_j = b_j$; and let $F_T$ be the box that frees exactly the features of $T$.

\begin{lemma}[The family]\label{lem:app-any-family}
In $E_0$ and in every $E_T$ the sample $x_0$ has the class $1$, and no cell vector is tied.
Moreover:
\begin{enumerate}[label=\textup{(\roman*)},nosep,leftmargin=*]
\item In $E_0$ a cell vector has the class $1$ if and only if some pair is high in it. So a box is
  a reason of $E_0$ if and only if it frees no feature of some pair; $E_0$ has $p$ maximal reasons,
  which free all the features but those of one pair, the $2^p$ minimal non-reasons $F_T$, and
  $4^p - 3^p$ reasons.
\item The sets $U_T$ are pairwise disjoint, and their union is the set of the cell vectors of class
  $2$ in $E_0$.
\item $E_T$ gives the class $1$ to the cell vectors of $U_T$, and to every other cell vector the
  class that it has in $E_0$. So every reason of $E_0$ is a reason of $E_T$.
\item $F_T$ is a reason of $E_T$ and not of $E_0$, and the two instances do not have the same
  maximal reasons.
\item Let $\kappa$ be a counterexample of $E_0$. The cell vectors that reach $\kappa$ are in $U_T$
  for exactly one choice $T$, and $\kappa$ is a counterexample of $E_{T'}$ for every $T' \neq T$.
\end{enumerate}
\end{lemma}

\begin{proof}
A leaf of a copy of $P_j$ depends on the pair $j$ only: $A_j$ is reached when $a_j$ is low, $B_j$
when $a_j$ is high and $b_j$ low, $C_j$ when the pair is high.

(i) In a cell vector with $h$ high pairs the class $1$ has $ph + (p-1)^2$ votes and the class $2$
has $p(p-h)$. The difference is $2ph - 2p + 1$: negative for $h = 0$, positive for $h \ge 1$. A
box is a reason if and only if every cell vector that lies in it has a high pair. If the box frees
a feature of every pair, the cell vector in it that is low on all the freed features has none;
otherwise some pair is high in all the cell vectors that lie in it. So the reasons are the boxes
that free no feature of some pair. The maximal ones free everything outside one pair, the minimal
non-reasons free one feature of every pair, and the reasons are the $4^p$ sets of features but the
$3^p$ that meet every pair.

(ii) A cell vector of class $2$ has no high pair, so for every pair it reaches $A_j$ or $B_j$, and
not both: this is a choice $T$, the cell vector is in $U_T$, and it is in no other $U_{T'}$. A cell
vector of $U_T$ has no high pair.

(iii) Call a pair \emph{matched} in a cell vector if the cell vector reaches its chosen leaf; a
matched pair is not high. With respect to $E_0$, each matched pair moves one vote from the class
$2$ to the class $1$, and nothing else changes. So in a cell vector with $h$ high pairs and $r$
matched pairs the difference is $2ph - 2p + 1 + 2r$. It is $1$ in a cell vector of $U_T$, where
$h = 0$ and $r = p$; it is negative if $h = 0$ and $r \le p - 1$; it is positive if $h \ge 1$.
This is the claim, and the cell vectors of class $2$ of $E_T$ are among those of $E_0$.

(iv) A cell vector that lies in $F_T$ is low on some features of $T$ and high on all the others.
The cell vector $z_T$ that is low exactly on $T$ has no high pair, and it is in $U_T$; every other
cell vector that lies in $F_T$ has a high pair. By (i) and (iii), $F_T$ is a reason of $E_T$ and
not of $E_0$. If the two instances had the same maximal reasons, $F_T$ would lie in a maximal
reason of $E_T$, hence of $E_0$, and would be a reason of $E_0$ by Proposition~\ref{prop:rea-down}.

(v) Let $Z$ be the set of the cell vectors that reach $\kappa$. It is not empty, and its cell
vectors have the class $2$ in $E_0$ (Definition~\ref{def:tab-oracle}). A leaf of a copy of $P_j$
constrains the pair $j$ only, and the leaf of a tree without tests constrains nothing. So $Z$ is a
product over the pairs: a cell vector is in $Z$ if and only if, for every $j$, what it is on the
pair $j$ agrees with the leaves of $\kappa$ in the copies of $P_j$. If for some $j$ these leaves
let the pair be high, $Z$ would contain a cell vector with a high pair, of class $1$ by (i). So for
every $j$ they do not: $\kappa$ contains a leaf $A_j$ or a leaf $B_j$ of some copy, and not both,
because no point reaches both. Let $t_j$ be $a_j$ in the first case and $b_j$ in the second. Then
every cell vector of $Z$ reaches the chosen leaf of every pair, so $Z \subseteq U_T$ for
$T = (t_1, \dots, t_p)$, and for no other choice, by (ii). For $T' \neq T$ the cell vectors of $Z$
are outside $U_{T'}$, and by (iii) they have the class $2$ in $E_{T'}$ too: every point that
reaches $\kappa$ has a class other than $c^* = 1$ in $E_{T'}$.

Finally, all the pairs are high in the cell vector of $x_0$, and the differences above are odd.
\end{proof}

\begin{proof}[Proof of Proposition~\ref{prop:any-angluin}]
The ensemble is $E_0$, for each of the three kinds, and Lemma~\ref{lem:app-any-family}(i) gives its
two borders. A procedure as in the statement is correct on $E_0$ and on the $2^p$ instances $E_T$
(Definition~\ref{def:app-any-model}), and the proof uses nothing else of it. Fix one, and a run of it
on $E_0$, that is, the answers of the oracle and the outcomes of the coins. Say that an informative question \emph{touches} a choice $T$ if it is answered with
a counterexample $\kappa$ such that the cell vectors that reach $\kappa$ are in $U_T$, or if it is
the evaluation of a point whose cell vector is in $U_T$. By (v) and (ii), an informative question
touches at most one choice. Suppose that the run has fewer than $2^p$ informative questions. Then
some choice $T^*$ is touched by none, and every answer of the run is a correct answer on
$E_{T^*}$. A box declared a reason is a reason of $E_0$, hence of $E_{T^*}$, by (iii). A
counterexample returned for a box does not touch $T^*$, so it is a counterexample of $E_{T^*}$ by
(v); and it lies in the box, because this depends on the tests only. A point that is evaluated
has its cell vector outside $U_{T^*}$, where the two instances agree by (iii). So the same
questions and answers, with the same outcomes of the coins, are a run of the procedure on
$E_{T^*}$, and it ends with the same output. The procedure is correct on both instances, so this
output is the set of the maximal reasons of both: against (iv).
\end{proof}

This is a theorem of Angluin on learning monotone formulas in disjunctive normal form by subset
and membership queries. Ours is the transport: ensembles of the three kinds that share their
trees, and the step that a counterexample made of leaves, and not a point, still excludes only one
of the $2^p$ alternatives to $E_0$. The count is exponential in the number $p$ of the maximal
reasons and linear in the size $p + 2^p$ of the two borders (Definition~\ref{def:en-borders}): it
excludes a procedure of this kind, the tableau included, that is polynomial in the number of the
maximal reasons. It belongs to the kind of question,
not to the problem: with questions of \NP{} on the whole ensemble, $2M + 1$ calls for each maximal
reason, and one more, suffice (Theorem~\ref{thm:en-incp}).

\begin{remark}[What is due to Angluin]\label{rem:app-any-angluin}
Read ``high on a feature'' as ``the variable is true''. A box is then the monomial of the features
that it does not free, a box is a reason when its monomial implies the function ``the class is
$1$'', a question about a box is a subset query answered with a counterexample, and the evaluation
of a point is a membership query, in the vocabulary of \citet{angluin1988}. The function of $E_0$
is $a_1 b_1 \vee \dots \vee a_p b_p$, the formula that the members of the class of her Theorem~2
have in common; each member adds to it one monomial, for a choice of one variable in every pair.
The instances $E_T$ stand for those members, and they are not the same functions: the instances
must share their trees, so $E_T$ moves to the class $1$ the whole set $U_T$ and not one cell
vector. What matters is the hypothesis of her Lemma~1, which Lemma~\ref{lem:app-any-family}(ii)
and (iii) give:
two of the $2^p + 1$ instances give the class $1$ to the same point only where $E_0$ does. The
adversary that answers as for $E_0$ is hers, and so is the count, one query less than the number
of the sets; that every run on $E_0$ is long is that adversary read with $E_0$ as the target.
\end{remark}

The bound of Proposition~\ref{prop:any-angluin} is attained, by the tableau itself.

\begin{proposition}[The tableau on $E_0$]\label{prop:app-any-meets}
On $E_0$, let the oracle return the leaves of the point of the box that is low on every feature
that the box frees, and let every split be that of Lemma~\ref{lem:tab-guided} for the leaf of the
counterexample, outside the profile of the inner box, whose tree has the least index. Then every
run has a tableau of $3\,(2^p - 1)$ nodes, closes $2^p - 1$ leaves with a reason, and receives
exactly $2^p$ counterexamples.
\end{proposition}

\begin{proof}
Name a box by the set of the features that it frees. For a box $B$, let $\tau(B)$ be the choice
that takes $a_j$ if $B$ frees $a_j$, and $b_j$ otherwise. By Lemma~\ref{lem:app-any-family}(i),
$B$ is not a reason exactly when it frees $\tau(B)$, and the oracle then returns the leaves
$\kappa(B)$ of the cell vector that is low exactly on $B$. In the copies of $P_j$ they are the chosen
leaf of $\tau(B)$, so $\kappa(B)$ lies in a box if and only if the box frees $\tau(B)$. Let a
node $(A, B)$ be split with $\kappa(B)$. The leaves of $\kappa(B)$ outside the profile of $A$ are
the chosen leaves of the pairs $j$ with $\tau(B)_j \notin A$, and for such a leaf the node of
Lemma~\ref{lem:tab-guided} is the one that tests $\tau(B)_j$, because $x_0$ reaches the leaf
$C_j$ below it. So the split is on the feature $\tau(B)_j$ for the least such $j$: the commitment
child is $(A \cup \{\tau(B)_j\}, B)$, created if $A \cup \{\tau(B)_j\}$ does not contain
$\tau(B)$, and the renunciation child is $(A, B \setminus \{\tau(B)_j\})$.

Call a corridor $(A, B)$ \emph{standard} for a non-empty set $Q$ of pairs if $B$ frees both
features of every pair of $Q$, $A$ frees none of them, and $A$ frees $\tau(B)_j$ for every
$j \notin Q$. Then $A$ is a reason and $B$ is not. We claim that, if a node $v$ with a corridor
standard for $q$ pairs is split with $\kappa(B)$, there are $3\,(2^q - 1)$ nodes from $v$
downwards, $2^q - 1$ of them are closed with a reason, and the oracle returns $2^q - 1$
counterexamples for the nodes below $v$. Let $j$ be the least pair of $Q$. The features of
$\tau(B)$ outside $A$ are the $a_i$ with $i \in Q$, so $v$ is split on $a_j$. Its renunciation
child $X = (A, B')$, with $B' = B \setminus \{a_j\}$, has an outer box that frees a feature of
every pair: the oracle returns $\kappa(B')$, where $\tau(B')$ is $\tau(B)$ but for
$\tau(B')_j = b_j$, and $X$ is split on $b_j$. The renunciation child of $X$ has an outer box that
frees no feature of the pair $j$: it is closed with a reason. If $q = 1$, neither $v$ nor $X$ has
a commitment child, and the claim holds with $3$, $1$ and $1$. If $q \ge 2$, the commitment
children $(A \cup \{a_j\}, B)$ of $v$ and $(A \cup \{b_j\}, B')$ of $X$ are created; their
corridors are standard for $Q \setminus \{j\}$, so their inner boxes are reasons, and they are
split with $\kappa(B)$ and $\kappa(B')$. By induction there are $3 + 2 \cdot 3\,(2^{q-1} - 1)$
nodes, $1 + 2\,(2^{q-1} - 1)$ of them closed with a reason, and $1 + 2\,(2^{q-1} - 1)$
counterexamples. The corridor of the root is standard for all the $p$ pairs, and the question
about the root returns one more counterexample. Nothing here depends on the order of the steps.
The memory can only spare questions whose answer is that a box is a reason, because in this run no
commitment child has an inner box that is not one.
\end{proof}

The count is for these answers of the oracle and these leaves. With others the tableau on $E_0$
can be larger: for $p = 2$ some runs have $14$ nodes, against $9$.

\subsection{The other route: dualisation}\label{sec:any-dual}

In the scheme of Dualize and Advance \citep{gunopulosEtAl2003}
and of MARCO \citep{liffitonEtAl2016}, moved from sets to boxes, one would keep the two borders
known so far, look for a box that lies in no known maximal reason and contains no known minimal
non-reason, ask the oracle whether it is a reason, and widen or shrink it into a new element of a
border. Every reason is then maximal when it is reported, the boxes not yet excluded are the record
of what is left, and the rounds are as many as the elements of the two borders, each with a number
of calls linear in $M$. We do not claim that the tableau makes fewer calls: its bound is in $N$, which can
exceed the two borders together. It gives two other things. It reports a reason as soon as it is
found, and its certificate costs no call and holds when the run stops. And its record of what is
left is a partition: the open corridors hold disjoint sets of reasons, and deciding a leaf needs
nothing of what was found at the others. So several workers could decide different leaves at the same
time: they would build the tableau of a run, the one that applies their rules in the order in which
they finish, and what is proved of every run holds for it. How they share the leaves, and how a
certificate is read while they work, is left to a later paper.
\section{The oracle as an integer program}\label{app:oracle}

Section~\ref{sec:tableau} asks of the oracle only its contract (Definition~\ref{def:tab-oracle}):
it is asked whether a box $J$ that contains $x_0$ is a reason, and it returns a counterexample that
lies in $J$ when $J$ is not one. This section meets the contract with integer programs: finite sets
of linear equations and inequalities with rational coefficients over variables with the values $0$
and $1$, that is, sets of pseudo-Boolean constraints over propositional variables, here one for each
leaf. A solver returns a \emph{solution}, an assignment that satisfies all of them, or says that
there is none. Integer programs over the leaves are a classical way to search a tree ensemble for a
point of another class \citep{kantchelianEtAl2016}.

The setting is that of Section~\ref{sec:tableau}: an ensemble of one of the three kinds of
Section~\ref{sec:ens-model}, with the vector $\hat p_\ell$ in each leaf $\ell$, the sample
$x_0$ and its class $c^*$. The profile $\tabprof_i(J)$ of a box $J$ in the tree $T_i$ is the set of
the leaves that the points of $J$ reach; a leaf that no point reaches is in no profile, and the sets
$\tabprof_1(J), \dots, \tabprof_n(J)$ are disjoint and not empty. The boxes of this section need
not contain $x_0$.

\subsection{Selections and the rule of ties}\label{sec:app-ora-ties}

A \emph{selection} is a set $\sigma$ of $n$ leaves, one of each tree; $\sigma_i$ is its leaf in
$T_i$. It \emph{lies in} a box $J$ if $\sigma \subseteq \tabprof(J)$, as a counterexample does. A
point $x$ reaches the selection $\{\ell_1(x), \dots, \ell_n(x)\}$ and no other. The
\emph{scores} and the \emph{vote} of a selection are those of equation~\eqref{eq:ens-vote},
computed on its leaves:
\[
s_c(\sigma) = \sum_{i=1}^{n} \hat p_{\sigma_i}(c), \qquad
g(\sigma) = \min \operatorname*{arg\,max}_{c \in Y} \, s_c(\sigma) ,
\]
so that $g(\sigma) = \TE(x)$ for every point $x$ that reaches $\sigma$; $g$ is defined also on the
selections that no point reaches. For a class $c \neq c^*$, the \emph{advantage} of $c$ in a leaf
$\ell$ is $d_c(\ell) = \hat p_\ell(c) - \hat p_\ell(c^*)$, so that
$\sum_i d_c(\sigma_i) = s_c(\sigma) - s_{c^*}(\sigma)$. For a rational number $a$ we write
$a \succeq_c 0$ for $a \ge 0$ if $c < c^*$, and for $a > 0$ if $c > c^*$: this is the rule of ties
of Definition~\ref{def:ens-ensemble}, by which a class wins a tie against every class of larger
index. The class $c$ \emph{beats} $\sigma$ if $\sum_i d_c(\sigma_i) \succeq_c 0$.

\begin{lemma}[A vote other than $c^*$]\label{lem:app-ora-beats}
For every selection $\sigma$, $g(\sigma) \neq c^*$ if and only if some class $c \neq c^*$ beats
$\sigma$.
\end{lemma}

\begin{proof}
By the definition of $g$, $g(\sigma) = c^*$ if and only if $s_{c^*}(\sigma) > s_c(\sigma)$ for
every class $c < c^*$ and $s_{c^*}(\sigma) \ge s_c(\sigma)$ for every class $c > c^*$, that is, if
and only if $s_c(\sigma) - s_{c^*}(\sigma) \succeq_c 0$ holds for no class $c \neq c^*$. The
statement is the contrapositive.
\end{proof}

\subsection{One program for each class}\label{sec:app-ora-program}

Two leaves of different trees are \emph{incompatible} if no point reaches both. For two leaves each of which
some point reaches, this happens exactly when their boxes (Lemma~\ref{lem:app-tab-box}) do not
meet, which is read feature by feature on the intervals of the two boxes.

\begin{definition}[The program of a class]\label{def:app-ora-program}
Let $J$ be a box and $c \neq c^*$ a class. The program $P_c(J)$ has a variable $y_\ell$, with the
values $0$ and $1$, for each leaf $\ell \in \tabprof(J)$, and the rows
\begin{align}
\textstyle\sum_{\ell \in \tabprof_i(J)} y_\ell &\ =\ 1 && \text{for every tree } T_i, \label{eq:app-ora-one}\\
\textstyle\sum_{\ell \in \tabprof(J)} d_c(\ell)\, y_\ell &\ \succeq_c\ 0 , \label{eq:app-ora-win}\\
y_\ell + y_{\ell'} &\ \le\ 1 && \text{for every incompatible pair } \ell, \ell' \in \tabprof(J). \label{eq:app-ora-pair}
\end{align}
The assignment $y^\sigma$ of a selection $\sigma$ that lies in $J$ gives $1$ to the leaves of
$\sigma$ and $0$ to the others.
\end{definition}

The rows~\eqref{eq:app-ora-one} say ``exactly one leaf of each tree'', the
rows~\eqref{eq:app-ora-pair} are the clauses $\neg y_\ell \vee \neg y_{\ell'}$, and
row~\eqref{eq:app-ora-win} alone reads the values in the leaves; on $y^\sigma$ its left side is
$\sum_i d_c(\sigma_i)$.

\begin{lemma}[Leaves reached two by two]\label{lem:app-ora-pairs}
Let $J$ be a box and $\sigma$ a selection that lies in $J$. Some point of $J$ reaches $\sigma$ if
and only if no two leaves of $\sigma$ are incompatible.
\end{lemma}

\begin{proof}
A point that reaches $\sigma$ reaches every two of its leaves. Conversely, let no two leaves of
$\sigma$ be incompatible. Every $\sigma_i$ is in $\tabprof_i(J)$, so some point of $J$ reaches it,
and its box $\tabbox(\sigma_i)$ meets $J$. Any two of these boxes meet, because some point reaches
both leaves. By Lemma~\ref{lem:app-tab-helly}, applied to $J$ and to
$\tabbox(\sigma_1), \dots, \tabbox(\sigma_n)$, some point belongs to all of them: it is a point of
$J$ that reaches $\sigma$.
\end{proof}

So the selections reached by a point are the cliques, one leaf per tree, of the graph that joins
two leaves reached by one point, as in the robustness verification of \citet{chenEtAl2019}.

\begin{proposition}[The programs decide the box]\label{prop:app-ora-program}
Let $J$ be a box.
\begin{enumerate}[label=\textup{(\roman*)},nosep]
\item For every class $c \neq c^*$, the solutions of $P_c(J)$ are exactly the assignments
  $y^\sigma$ of the selections $\sigma$ that lie in $J$, that some point of $J$ reaches, and that
  $c$ beats.
\item If $y^\sigma$ is a solution of some $P_c(J)$, then $\sigma$ is a counterexample that lies in
  $J$: some point of $J$ reaches it, and every point that reaches it has the class
  $g(\sigma) \neq c^*$.
\item Some program $P_c(J)$ with $c \neq c^*$ has a solution if and only if some point of $J$ has a
  class other than $c^*$. Hence, if $x_0 \in J$, then $J$ is a reason if and only if no such
  program has a solution.
\end{enumerate}
\end{proposition}

\begin{proof}
(i) The sets $\tabprof_i(J)$ are disjoint and their union is $\tabprof(J)$, so an assignment
satisfies the rows~\eqref{eq:app-ora-one} if and only if it gives the value $1$ to exactly one leaf
of each of them, that is, if and only if it is $y^\sigma$ for a selection $\sigma$ that lies in $J$.
On $y^\sigma$, row~\eqref{eq:app-ora-win} holds if and only if $c$ beats $\sigma$, and the
rows~\eqref{eq:app-ora-pair} hold if and only if no two leaves of $\sigma$ are incompatible, that
is, by Lemma~\ref{lem:app-ora-pairs}, if and only if some point of $J$ reaches $\sigma$.

(ii) By (i), some point of $J$ reaches $\sigma$ and $c$ beats $\sigma$, so $g(\sigma) \neq c^*$ by
Lemma~\ref{lem:app-ora-beats}. A point $z$ that reaches $\sigma$ has $\ell_i(z) = \sigma_i$ for
every $i$, hence $\TE(z) = g(\sigma)$. So $\sigma$ is a counterexample in the sense of
Definition~\ref{def:tab-oracle}, and it lies in $J$.

(iii) If some program has a solution, (ii) gives a point of $J$ whose class is not $c^*$.
Conversely, let $z \in J$ have $\TE(z) \neq c^*$, and let
$\sigma = \{\ell_1(z), \dots, \ell_n(z)\}$. It lies in $J$, the point $z$ of $J$ reaches it, and
$g(\sigma) = \TE(z) \neq c^*$; by Lemma~\ref{lem:app-ora-beats} some class $c \neq c^*$ beats it, and
$y^\sigma$ is a solution of $P_c(J)$ by (i). The last sentence is the definition of a reason.
\end{proof}

Only the last sentence of (iii) uses $x_0$: on any box the programs decide whether all its points
have the class $c^*$. Their counterexamples have $n$ leaves, those of a point of $J$ of another
class, although Definition~\ref{def:tab-oracle} allows fewer.

\begin{remark}[Strict for one side only]\label{rem:app-ora-ties}
Row~\eqref{eq:app-ora-win} follows the rule of ties, and neither uniform choice would do: take one
feature with one threshold, one tree and two classes, under the soft vote. If both leaves carry
$(\frac12, \frac12)$, every point has the class $1$ and every box around $x_0$ is a reason; with
``$\ge 0$'' also for the class $2$, its program would have a solution, of vote $c^*$, on every
box. If the left leaf carries $(0, 1)$ and the right one $(\frac12, \frac12)$, and $x_0$ is on the
left, then $c^* = 2$ and the right cell has the class $1$, so the box of the two cells is not a
reason; with ``$> 0$'' also for the class $1$, whose advantages are $-1$ and $0$, its program would
have no solution.
\end{remark}

\subsection{Pairs, strict rows, and the procedure}\label{sec:app-ora-procedure}

\runin{The rows of the pairs, as the solver meets them.}
A profile of $k$ leaves can have of the order of $k^2$ incompatible pairs, and the row of a pair can
wait until a solution contains the pair. A program with fewer rows admits every solution of the full
one, so when it has none, the full one has none; and a solution with no incompatible pair is a
solution of the full program. These rows do not depend on the class, and stay for the next.

\runin{The strict row in integers.}
Under the hard vote every leaf carries a vector $e_c$, every advantage is $-1$, $0$ or $1$, and the
left side of row~\eqref{eq:app-ora-win} is an integer: ``$> 0$'' is ``$\ge 1$''. The program has
integer coefficients and is decided exactly, with no tolerance. Under the soft vote and for boosted
trees the advantages are rationals. Multiplied by a positive common denominator $D$ of the
advantages of the leaves of $\tabprof(J)$, row~\eqref{eq:app-ora-win} gets integer coefficients,
``$> 0$'' becomes ``$\ge 1$'' again, and the program is again exact.

\runin{A margin, and an exact check.}
A solver that computes in floating point rounds such coefficients and decides a strict row only up
to the rounding: a selection on which $c$ beats $c^*$ by less than the error may be lost. The safe
way gives up the strictness. For a rational $\varepsilon > 0$, the program $P^{\varepsilon}_c(J)$ is
$P_c(J)$ with row~\eqref{eq:app-ora-win} replaced, for every class $c \neq c^*$, by
\begin{equation}\label{eq:app-ora-margin}
\textstyle\sum_{\ell \in \tabprof(J)} d_c(\ell)\, y_\ell \ \ge\ -\varepsilon .
\end{equation}
Every solution of $P_c(J)$ satisfies~\eqref{eq:app-ora-margin} with a slack of at least
$\varepsilon$, so an error below $\varepsilon$ on its left side loses none of them, and when no
program with the margin has a solution, no exact program has one. A solution of
$P^{\varepsilon}_c(J)$ may instead be a \emph{false alarm}: a selection on which $c$ comes within
$\varepsilon$ of $c^*$ while its vote is $c^*$. So the vote of every selection returned is computed
again in exact arithmetic, with $n$ additions for each class, and a false alarm $\sigma$ is excluded
by the row
\begin{equation}\label{eq:app-ora-nogood}
\textstyle\sum_{\ell \in \sigma} y_\ell \ \le\ n - 1 .
\end{equation}
Among the assignments $y^\tau$ of the selections $\tau$ that lie in $J$, this row excludes
$y^\sigma$ alone, since on $y^\tau$ its left side counts the trees in which $\tau$ and $\sigma$ have
the same leaf. No class beats $\sigma$ (Lemma~\ref{lem:app-ora-beats}), so by
Proposition~\ref{prop:app-ora-program}(i) the row excludes no solution of any $P_c(J)$, and it
stays for the next classes.

\begin{algorithm}[t]
\caption{\textsc{Oracle}$(J)$; the row of a class is~\eqref{eq:app-ora-win} with integer
coefficients, or~\eqref{eq:app-ora-margin}; $X$ holds the rows added so far}\label{alg:app-ora-oracle}
\begin{algorithmic}[1]
\Function{Oracle}{$J$}
  \State $X \gets$ some rows~\eqref{eq:app-ora-pair} of $\tabprof(J)$, or none
  \For{every class $c \neq c^*$}
    \While{the rows~\eqref{eq:app-ora-one}, the row of $c$ and the rows of $X$ have a solution $y^\sigma$}
      \If{two leaves of $\sigma$ are incompatible}
        \State add to $X$ the row~\eqref{eq:app-ora-pair} of every such pair of $\sigma$
      \ElsIf{$g(\sigma) = c^*$, computed in exact arithmetic}
        \State add to $X$ the row~\eqref{eq:app-ora-nogood} of $\sigma$ \Comment{a false alarm}
      \Else
        \State \Return $\sigma$ \Comment{a counterexample of $n$ leaves that lies in $J$}
      \EndIf
    \EndWhile
  \EndFor
  \State \Return ``all the points of $J$ have the class $c^*$'' \Comment{if $x_0 \in J$: $J$ is a reason}
\EndFunction
\end{algorithmic}
\end{algorithm}

\begin{proposition}[The oracle realised]\label{prop:app-ora-oracle}
Let $J$ be a box, and let the solver decide every program that it is given: it returns a solution
when there is one, and otherwise says that there is none. Let the row of each class
be~\eqref{eq:app-ora-win} with integer coefficients, or~\eqref{eq:app-ora-margin} for some rational
$\varepsilon > 0$. Then \textsc{Oracle}$(J)$ \textup{(}Algorithm~\ref{alg:app-ora-oracle}\textup{)} ends after at most $p + s$ rounds of its inner loop that
do not return, where $p$ is the number of the incompatible pairs of leaves of $\tabprof(J)$ and
$s = \prod_i |\tabprof_i(J)|$ the number of the selections that lie in $J$. It returns a selection
if and only if some point of $J$ has a class other than $c^*$, and that selection is a
counterexample of $n$ leaves that lies in $J$. So, on the boxes that contain $x_0$, it is an exact
oracle whose calls return (Section~\ref{sec:tab-oracle}), whatever $\varepsilon$ is.
\end{proposition}

\begin{proof}
At every moment, every solution of $P_c(J)$, for the class $c$ of the loop, is a solution of the
program that is solved: that program has the rows~\eqref{eq:app-ora-one}; row~\eqref{eq:app-ora-win}
or the weaker row~\eqref{eq:app-ora-margin}; rows~\eqref{eq:app-ora-pair} of $P_c(J)$; and
rows~\eqref{eq:app-ora-nogood} of selections of vote $c^*$, which no solution of $P_c(J)$ violates.
A round that does not return adds a row that its solution violates, hence a row not yet in $X$: the
row of one of the $p$ incompatible pairs, or the row that excludes one of the $s$ selections. So
there are at most $p + s$ such rounds, and the procedure ends. If it returns $\sigma$, then $\sigma$
lies in $J$ by the rows~\eqref{eq:app-ora-one}, some point of $J$ reaches it by
Lemma~\ref{lem:app-ora-pairs}, and $g(\sigma) \neq c^*$; as in the proof of
Proposition~\ref{prop:app-ora-program}(ii), $\sigma$ is a counterexample that lies in $J$, and that
point has a class other than $c^*$. Otherwise the program of every class had no solution, so no
$P_c(J)$ has one, and all the points of $J$ have the class $c^*$ by
Proposition~\ref{prop:app-ora-program}(iii).
\end{proof}

With row~\eqref{eq:app-ora-win} the test of line~7 of Algorithm~\ref{alg:app-ora-oracle} succeeds only if the solver errs; with the
margin, a false alarm met for the class $c$ has $-\varepsilon \le \sum_i d_c(\sigma_i) \le 0$.
The programs can also be decided by a search of one's own, the branch and bound of
Section~\ref{sec:app-ora-search}.

\begin{example}[The first question of Example~\ref{ex:tab-run}]\label{ex:app-ora-run}
For $z_0$, of the class A, the first question is about the free box, whose profile holds the nine
leaves of Figure~\ref{fig:rea-running}. Under the soft vote the advantages of B are multiples of
$\frac15$, and with $D = 5$ the program of B has the rows $y_{a_1} + y_{a_2} + y_{a_3} = 1$,
$y_{b_1} + y_{b_2} + y_{b_3} = 1$, $y_{c_1} + y_{c_2} + y_{c_3} = 1$ and
\[
-4y_{a_1} + 3y_{a_2} - 2y_{a_3} - 3y_{b_1} + 2y_{b_2} + 4y_{b_3} + y_{c_1} - y_{c_2} + 3y_{c_3}
\ \ge\ 1 ,
\]
strict before the scaling, because B comes after A. Nine of the $27$ pairs of leaves of different
trees are incompatible, such as $a_2$, which asks $x_2 \le 1$, and $b_3$, which asks $x_2 > 2$. Of
the $27$ selections, $9$ are reached by a point, one for each cell vector, and the solutions are the
$5$ of the cell vectors of the class B. One of them is $\{a_3, b_3, c_2\}$, of the cell vector
$(1,2)$, with the left side $1$: the oracle returns it at step~1 of Example~\ref{ex:tab-run}.
Without the rows of the pairs a solver may return $\{a_2, b_3, c_3\}$, with the left side $10$,
which no point reaches; then $y_{a_2} + y_{b_3} \le 1$ is added.
\end{example}

\subsection{The size of a question, and a question divided}\label{sec:app-ora-size}

Let $L$ be the number of the leaves of the ensemble. A question about a box $J$ asks at most
$|Y| - 1$ programs, each with $|\tabprof(J)| \le L$ variables, $n$ rows~\eqref{eq:app-ora-one}, one
row of the class and at most $\binom{|\tabprof(J)|}{2}$ rows~\eqref{eq:app-ora-pair}; with the
margin, also one row~\eqref{eq:app-ora-nogood} for each false alarm met. The box of a leaf is read off
the tests on its path (Lemma~\ref{lem:app-tab-box}), the boxes are compared feature by feature, and the
least $D$ has at most as many bits as the denominators of the values in the leaves together: so
the profile, the incompatible pairs, the integer coefficients and the check of a selection take time
polynomial in the size of the ensemble. The solutions are witnesses of polynomial size that a box is
not a reason, as in Theorem~\ref{thm:cx-verify}; what can be exponential is the number $s$ of the
selections.

\begin{remark}[A question divided]\label{rem:app-ora-divide}
A realisation of the oracle has limits, on the size of a program or on the time of a solver. When a
question exceeds them, or the solver stops without an answer, the box $J$ can be divided: for a
feature $f$ with $l_f(J) < h_f(J)$ and an index $k$ with $l_f(J) \le k < h_f(J)$, let $J'$ and $J''$
be as $J$, but with $[\,l_f(J), k\,]$ and $[\,k+1, h_f(J)\,]$ on $f$. Both lie in $J$ and every
point of $J$ is in one of them, so all the points of $J$ have the class $c^*$ if and only if all
those of $J'$ and of $J''$ have it; a counterexample that lies in a half lies in $J$, since the
profile grows with the box; and the programs of a half have no more variables and no more rows than
those of $J$. The programs do not use $x_0$ (Proposition~\ref{prop:app-ora-program}(iii)), so a half
without $x_0$ is asked the same question. Dividing ends at the latest at the boxes of one cell
vector, whose class is one evaluation of the ensemble, and the answer about $J$ stays exact,
whatever the limits, at the price of more questions. The division happens inside the oracle: it is
not the rule \tabrule{(Split)}, and the tableau sees one answer.
\end{remark}

\subsection{The oracle by branch and bound}\label{sec:app-ora-search}

In the experiments of Section~\ref{sec:experiment} the programs are decided by a search. For the box $J$ of the
question and one class $c \neq c^*$ after the other, the oracle looks for a \emph{solution}, here a point of $J$ at which $c$
beats the selection that the point reaches. A state of the search is a box $B \sqsubseteq J$, at
the beginning $J$ itself. For each tree take the largest and the smallest advantage $d_c$ among the
leaves that $B$ reaches, and let $a^+$ and $a^-$ be their sums over the trees. If $a^+ \succeq_c 0$
fails, $c$ beats no selection reached in $B$, and the state is cut. If $a^- \succeq_c 0$ holds, $c$
beats all of them, and the oracle returns the leaves reached by the least cell vector of $B$.
Otherwise some tree has two leaves of different advantage; the oracle takes one with the fewest leaves
reached by $B$, the least index breaking ties, and for each of these leaves, by decreasing advantage
and then by index, it goes on with the intersection of $B$ and the box of the leaf. These
intersections are not empty and cover $B$, and in each of them one more tree reaches one leaf only. So
the search ends, and it returns a counterexample exactly when there is one. A state lies in the boxes
of all the leaves chosen on the way to it, so no two of these are incompatible, and the rows of the pairs are not needed; and the sums are sums of integers.

Most of these searches are short: in the runs, about four questions in five need no more than 100 states for
any class. But on some ensembles the search of a question goes through hundreds of thousands of states. So the
search for a class stops after 100 states, and it starts again with a help: a test that may say of a state that no
point of its box is a solution. The search alone would enter such a state, find nothing and come back; now it does
not enter it. So the oracle ends in the same state and returns the same counterexample: the help changes the time
of a run and nothing else.

The help is a bound better than $a^+$, which adds the largest advantages of the trees although no point may reach
all these leaves together. Let each tree $T_i$ have a number $\mu_{i,f}(k)$ for each feature $f$ and each cell $k$ of $f$ in $B$, and
let the numbers of the trees on a cell add up to at least~$0$. The \emph{value} of a leaf $\ell$ of $T_i$ that $B$
reaches is $d_c(\ell)$ plus, for each feature $f$, the largest $\mu_{i,f}(k)$ over the cells $k$ of $f$ that are in
$B$ and in the box of $\ell$. Each cell of a point of $B$ is in the boxes of the leaves that the point reaches,
so the values of these leaves add up to at least their advantages. So if $c$ does not win with the largest
value of each tree, added over the trees, no point of $B$ is a solution, whatever the numbers $\mu$ are. The
oracle makes them feature by feature: on each cell it makes equal what the trees can still give to a point with that cell. This is known as
max-sum diffusion \citep{werner2007}. The computation is in integers, and what a division loses is added to
the bound.

The oracle also keeps, for each class, what its searches have found of a box: that it holds no solution, or that all
its points are solutions. A box that lies in one of the first holds none, and is closed at once; a box
that meets one of the second holds one, and no bound is tried on it. This is true of the boxes whatever is kept and whatever
is forgotten, so it spares work and changes no answer.

A few questions stay long, because the order of the leaves is fixed and the bound closes the states one by one. So when
the search has visited 10{,}000 states inside a state and has found no solution there, that state is decided by a second
search, which has an order of its own: it cuts the box of the state in two at the threshold where this lowers the bound
the most, and goes on in the two parts. If it finds no solution, the state is closed, and the answer does not change, as
with the bound. If it finds one, or takes too long itself, the first search goes on, because the answer is the first
solution in its own order.
\section{Experiments}\label{sec:experiment}

How good is the tableau as an anytime procedure? Section~\ref{sec:anytime} proves that a depth-first run that decides the
commitment child first certifies a maximal reason within $2M$ nodes, and each of the others at most $2M - 2$
nodes after it finds it. It does not say how many maximal reasons a run has certified when it is stopped, nor
which part of them all they are. This section measures both, on random forests and boosted trees trained on
public datasets.

\subsection{What is measured}\label{sec:exp-measured}

The clock of a run counts the nodes that it has decided, not the seconds: the count is exact and
repeatable. A maximal reason $R$ is \emph{found at} node $k$ if it enters the history when the
$k$-th node is decided, and \emph{certified at} node $k'$ if the certificate of
Definition~\ref{def:any-levels} first holds for it when $k'$ nodes are decided; the certificate is
tested after every node. The \emph{delay} of $R$ is $k' - k$. In the run of
Example~\ref{ex:tab-run}, which decides the renunciation child first, $R_1$ is found at node~2 and certified at node~3, and $R_2$ is found at
node~3 and certified at node~6, the last. A run is stopped after ten million nodes if it has not
ended. Its first $k$ nodes are those of a run stopped after $k$, so one run tells what an earlier stop would
have given.

\subsection{The program}\label{sec:exp-program}

The runs are made with a small program written for this paper, which runs the calculus of
Section~\ref{sec:tableau} exactly: the rules of
Figure~\ref{fig:tab-rules}, the memory of Definition~\ref{def:tab-memory}, and the threshold of a
split as in Lemma~\ref{lem:tab-guided}, with the leaf chosen as in Example~\ref{ex:tab-run}. The oracle
decides the integer programs of Section~\ref{app:oracle} by branch and bound, in whole numbers, with a better bound
when the search is long (Section~\ref{sec:app-ora-search}). It is exact, and its counterexample depends only on the box.
So a run is a function of the instance: it decides the same nodes on every machine. All the runs are depth first and decide the
commitment child first, as in Propositions~\ref{prop:any-first} and~\ref{prop:any-delay}; of the two other orders that we tried,
up to a million nodes and on seven samples of each dataset, the renunciation child first leaves every run that is stopped with no certificate, and a child drawn at random 94\% of
them (Section~\ref{sec:exp-orders}).

\subsection{The instances}\label{sec:exp-instances}

An instance is an ensemble with its vote and a sample. The ensembles are trained on 33 public
datasets, with numeric features, that the literature on tree ensembles already uses. They are random forests, each
under the hard and the soft vote, and boosted trees, with the depths and the trees or rounds of
Table~\ref{tab:exp-groups}. The sources of the datasets are in Table~\ref{tab:exp-datasets}. A round adds one tree when there are two classes, and one
tree for each class when there are more, so the boosted ensembles have from 20 to 2{,}600 trees. In all, $M$ goes from
21 to 3{,}050. The samples of a dataset, the same for all its ensembles, are the first fifteen rows
of a random permutation of its test part.

\begin{table}[t]
\caption{The datasets and their forests of depth~3 under the hard vote: the rows, the features, the
classes and the rows of the test part of each dataset; for each forest, the number $M$ of its
thresholds, its leaves, and the percentage of the test part to which it gives the right class. The
datasets have at most 10, then 11 to 20, 21 to 60 and 64 to 216 features. The last three rows sum up the forests of
depth~3, 4 and~5: each number is the median over the 33 datasets.}
\label{tab:exp-datasets}
\centering\footnotesize\setlength{\tabcolsep}{2.6pt}
\providecommand{\dsmark}[1]{\smash{$^{#1}$}}
\begin{tabular}{@{}lrrrrrrrrrrrrr@{}}
\toprule
 & & & & & \multicolumn{3}{c}{20 trees} & \multicolumn{3}{c}{50 trees} & \multicolumn{3}{c}{100 trees} \\
\cmidrule(lr){6-8}\cmidrule(lr){9-11}\cmidrule(l){12-14}
Dataset & Rows & Feat. & Cl. & Test & $M$ & Leaves & \% & $M$ & Leaves & \% & $M$ & Leaves & \% \\
\midrule
appendicitis\dsmark{*,4} & 106 & 7 & 2 & 32 & 74 & 117 & 87.5 & 143 & 292 & 87.5 & 221 & 606 & 87.5 \\
banknote\dsmark{4} & 1{,}372 & 4 & 2 & 412 & 98 & 137 & 95.9 & 205 & 349 & 96.8 & 341 & 700 & 96.8 \\
bupa\dsmark{2} & 345 & 6 & 2 & 104 & 88 & 148 & 66.3 & 152 & 365 & 67.3 & 223 & 719 & 69.2 \\
glass\dsmark{1} & 205 & 9 & 5 & 62 & 90 & 127 & 64.5 & 190 & 324 & 64.5 & 313 & 658 & 62.9 \\
glass2\dsmark{4} & 163 & 9 & 2 & 49 & 86 & 128 & 81.6 & 183 & 328 & 83.7 & 296 & 662 & 83.7 \\
haberman\dsmark{2} & 306 & 3 & 2 & 92 & 62 & 150 & 73.9 & 89 & 360 & 67.4 & 114 & 706 & 69.6 \\
iris\dsmark{4} & 150 & 4 & 3 & 45 & 35 & 101 & 97.8 & 53 & 254 & 100.0 & 67 & 503 & 100.0 \\
lupus\dsmark{*,2} & 87 & 3 & 2 & 27 & 56 & 119 & 85.2 & 98 & 305 & 81.5 & 137 & 595 & 77.8 \\
magic\dsmark{4} & 19{,}020 & 10 & 2 & 5{,}706 & 138 & 160 & 77.8 & 330 & 399 & 79.7 & 620 & 798 & 79.8 \\
new-thyroid\dsmark{4} & 215 & 5 & 3 & 65 & 63 & 104 & 90.8 & 118 & 260 & 90.8 & 163 & 525 & 92.3 \\
phoneme\dsmark{*,4} & 5{,}404 & 5 & 2 & 1{,}622 & 119 & 160 & 78.8 & 262 & 398 & 80.2 & 455 & 795 & 80.0 \\
pima\dsmark{*,1} & 768 & 8 & 2 & 231 & 104 & 155 & 77.5 & 213 & 390 & 76.2 & 357 & 780 & 75.3 \\
shuttle\dsmark{4} & 58{,}000 & 9 & 7 & 17{,}400 & 69 & 153 & 99.4 & 117 & 384 & 99.5 & 168 & 771 & 99.5 \\
\midrule
letter\dsmark{4} & 20{,}000 & 16 & 26 & 6{,}000 & 54 & 160 & 36.4 & 84 & 396 & 38.5 & 106 & 794 & 43.5 \\
pendigits\dsmark{4} & 10{,}992 & 16 & 10 & 3{,}298 & 89 & 160 & 68.7 & 187 & 400 & 74.6 & 304 & 800 & 75.0 \\
ring\dsmark{*,4} & 7{,}400 & 20 & 2 & 2{,}220 & 132 & 154 & 79.2 & 317 & 388 & 79.4 & 600 & 780 & 79.0 \\
twonorm\dsmark{*,4} & 7{,}400 & 20 & 2 & 2{,}220 & 137 & 160 & 90.2 & 346 & 400 & 92.7 & 683 & 800 & 93.7 \\
vehicle\dsmark{1} & 846 & 18 & 4 & 254 & 86 & 150 & 67.3 & 165 & 382 & 66.1 & 252 & 763 & 66.1 \\
wine-quality-red\dsmark{3} & 1{,}599 & 11 & 6 & 480 & 100 & 160 & 59.4 & 208 & 398 & 59.8 & 330 & 796 & 60.6 \\
wine-quality-white\dsmark{3} & 4{,}898 & 11 & 7 & 1{,}470 & 111 & 160 & 54.3 & 214 & 400 & 53.8 & 345 & 798 & 54.3 \\
wine-recognition\dsmark{4} & 178 & 13 & 3 & 54 & 92 & 128 & 98.1 & 194 & 313 & 98.1 & 316 & 619 & 98.1 \\
\midrule
sonar\dsmark{4} & 208 & 60 & 2 & 63 & 125 & 149 & 85.7 & 306 & 369 & 81.0 & 590 & 741 & 81.0 \\
spambase\dsmark{4} & 4{,}601 & 57 & 2 & 1{,}381 & 117 & 155 & 90.7 & 279 & 388 & 91.2 & 507 & 777 & 91.2 \\
spectf\dsmark{4} & 267 & 44 & 2 & 81 & 112 & 142 & 79.0 & 233 & 359 & 80.2 & 357 & 712 & 81.5 \\
texture\dsmark{*,4} & 5{,}500 & 40 & 11 & 1{,}650 & 123 & 154 & 49.7 & 295 & 389 & 54.7 & 540 & 780 & 55.6 \\
waveform-21\dsmark{4} & 5{,}000 & 21 & 3 & 1{,}500 & 122 & 160 & 81.0 & 293 & 400 & 82.5 & 540 & 800 & 82.6 \\
waveform-40\dsmark{4} & 5{,}000 & 40 & 3 & 1{,}500 & 134 & 160 & 80.3 & 302 & 400 & 80.2 & 540 & 800 & 80.9 \\
wdbc\dsmark{4} & 569 & 30 & 2 & 171 & 116 & 147 & 95.3 & 269 & 363 & 94.7 & 495 & 730 & 94.2 \\
wpbc\dsmark{4} & 194 & 33 & 2 & 59 & 107 & 138 & 78.0 & 256 & 343 & 78.0 & 474 & 689 & 78.0 \\
zernike\dsmark{3} & 2{,}000 & 47 & 10 & 600 & 130 & 155 & 57.5 & 323 & 390 & 57.2 & 604 & 785 & 59.2 \\
\midrule
factors\dsmark{3} & 2{,}000 & 216 & 10 & 600 & 129 & 158 & 76.3 & 298 & 396 & 81.0 & 542 & 796 & 84.3 \\
fourier\dsmark{3} & 2{,}000 & 76 & 10 & 600 & 135 & 159 & 67.7 & 331 & 396 & 69.5 & 643 & 796 & 70.2 \\
karhunen\dsmark{4} & 2{,}000 & 64 & 10 & 600 & 139 & 160 & 71.8 & 340 & 399 & 83.2 & 668 & 799 & 87.3 \\
\midrule
\multicolumn{14}{@{}l}{\emph{Medians over the 33 datasets}} \\
Depth~3, as above &  &  &  &  & 107 & 154 & 78.8 & 214 & 388 & 80.2 & 357 & 777 & 80.0 \\
Depth~4 &  &  &  &  & 191 & 279 & 82.1 & 422 & 685 & 81.9 & 704 & 1{,}384 & 81.9 \\
Depth~5 &  &  &  &  & 296 & 454 & 82.7 & 640 & 1{,}160 & 82.5 & 1{,}105 & 2{,}337 & 84.0 \\
\botrule
\end{tabular}
\tablenote{*}{PMLB \citep{olsonEtAl2017}; the others, UCI Machine Learning Repository \citep{kellyEtAl2023}.\newline
In published experiments with tree ensembles: $^{1}$\citet{breiman2001}, where pima is called diabetes and glass has 214 rows and six classes; $^{2}$\citet{izzaEtAl2025};
$^{3}$\citet{olsonEtAl2017}, who compare thirteen methods, random forests and gradient tree boosting among them, on the
datasets of PMLB; $^{4}$\citet{izzaMarquesSilva2021}.}
\end{table}

\runin{The trained forests.}
The datasets come with RFxpl, the explainer of random forests of \citet{izzaMarquesSilva2021}, whose
repository holds 54 datasets. We take those in which every feature has more than two distinct values,
and one file when two hold the same data. That leaves 33, in Table~\ref{tab:exp-datasets}: thirteen
with at most ten features, and twenty with 11 to 216. The marks beside the names give
the source of each dataset, and a published paper that uses it in experiments with tree ensembles. Two of the datasets are related: 161 of the 163 rows of
glass2 have the features of a row of glass, with other labels. A class with fewer than five rows is
dropped; on these 33 datasets none is. In the repository of the explainer glass already lacks one of its six classes, of nine rows.

Each dataset has nine forests, with depth 3, 4 and~5 and with 20, 50 and 100 trees: 297 in all, each read
under the two votes. The training part is 70\% of the rows, stratified by class, and the forests are trained by
scikit-learn~1.5.2 with its other parameters at their default values; one seed, 20261231, fixes the split, the
forests and the samples. The three forests of a dataset and a depth are nested: the first 20 trees of the
forest of 50 are the forest of 20, and the first 50 of the forest of 100 are the forest of 50. Twenty samples of each
dataset were kept, and the runs use the first fifteen. Two rows can fall in the same cells of a forest: the twenty
samples of the 297 forests are 5{,}916 distinct inputs, out of 5{,}940.

Table~\ref{tab:exp-datasets} has the forests of depth~3, and the medians at the three depths. $M$ goes up to 1{,}469 at depth~4
and to 3{,}050 at depth~5. Under the hard vote the right class goes to 36.4\% to 100\% of the test part. A leaf votes for its most frequent class, the first
one in a tie, and the class of a sample is that of the hard vote too: for 304 of the 5{,}940 samples the
library, which takes the soft vote, gives another.

The library reads the features as 32-bit numbers and compares them with 64-bit thresholds. In an
instance a threshold is the largest 32-bit number that does not exceed that of the library: this
changes no test on a 32-bit input. Two thresholds of a feature with no 32-bit number between them are
one test, and become one threshold; there are 559 such cases, in 109 of the 297 forests. So every cell of an
instance holds an input of the forest, and every input reaches the same leaves in the
instance as in the library.

The repository of the program holds the ensembles, one file for each: the thresholds as exact decimal
numbers, the trees with whole numbers in their leaves, and the cells of its twenty samples. A script writes from it
the instances that the program reads. No number of the program is rounded.

\runin{The soft vote.}
Under the soft vote a leaf holds the fraction of each class, a 64-bit floating-point number, that is, an
integer over a power of two. An instance has these numbers exactly: all those of a forest are multiplied by
one power of two, from $2^{56}$ to $2^{68}$, that makes integers of them. The program adds them in
128~bits, and refuses an instance whose sums could need more. The library adds them in floating
point, so near a tie its class may not be that of the exact sums, which is the class of the ensemble.
The two classes are the same on the 5{,}940 samples and on the 455{,}832 rows of the test parts, over the 297
forests, and on 3{,}373{,}740 points placed at every threshold and just beside it, but for two: there the exact
sums of two classes are equal. The right class goes to 51.6\% to 100\% of the test part, with median 81.8\%.

\begin{table}[t]
\caption{The boosted trees of depth~3, on the datasets of Table~\ref{tab:exp-datasets}: the classes of each dataset; for each
ensemble, its trees, the number $M$ of its thresholds, its leaves, and the percentage of the test part to
which it gives the right class. The last three rows sum up the ensembles of depth~3, 4 and~5: each number is the median over
the 33 datasets.}
\label{tab:exp-boosted}
\centering\footnotesize\setlength{\tabcolsep}{2.4pt}
\providecommand{\dsmark}[1]{\smash{$^{#1}$}}
\begin{tabular}{@{}lrrrrrrrrrrrrr@{}}
\toprule
 & & \multicolumn{4}{c}{20 rounds} & \multicolumn{4}{c}{50 rounds} & \multicolumn{4}{c}{100 rounds} \\
\cmidrule(lr){3-6}\cmidrule(lr){7-10}\cmidrule(l){11-14}
Dataset & Cl. & Trees & $M$ & Leaves & \% & Trees & $M$ & Leaves & \% & Trees & $M$ & Leaves & \% \\
\midrule
appendicitis\dsmark{*,4} & 2 & 20 & 30 & 93 & 84.4 & 50 & 50 & 191 & 84.4 & 100 & 57 & 315 & 84.4 \\
banknote\dsmark{4} & 2 & 20 & 65 & 137 & 99.8 & 50 & 113 & 280 & 100.0 & 100 & 131 & 421 & 100.0 \\
bupa\dsmark{2} & 2 & 20 & 56 & 136 & 69.2 & 50 & 92 & 333 & 69.2 & 100 & 121 & 626 & 66.3 \\
glass\dsmark{1} & 5 & 100 & 129 & 452 & 66.1 & 250 & 176 & 856 & 67.7 & 500 & 200 & 1{,}335 & 67.7 \\
glass2\dsmark{4} & 2 & 20 & 57 & 130 & 89.8 & 50 & 79 & 264 & 91.8 & 100 & 95 & 416 & 91.8 \\
haberman\dsmark{2} & 2 & 20 & 36 & 132 & 71.7 & 50 & 50 & 327 & 69.6 & 100 & 56 & 632 & 68.5 \\
iris\dsmark{4} & 3 & 60 & 22 & 185 & 100.0 & 150 & 24 & 349 & 97.8 & 300 & 26 & 599 & 97.8 \\
lupus\dsmark{*,2} & 2 & 20 & 21 & 104 & 77.8 & 50 & 30 & 244 & 74.1 & 100 & 33 & 465 & 70.4 \\
magic\dsmark{4} & 2 & 20 & 124 & 159 & 86.0 & 50 & 282 & 392 & 86.9 & 100 & 487 & 776 & 87.3 \\
new-thyroid\dsmark{4} & 3 & 60 & 37 & 190 & 98.5 & 150 & 43 & 325 & 98.5 & 300 & 46 & 525 & 98.5 \\
phoneme\dsmark{*,4} & 2 & 20 & 98 & 149 & 85.4 & 50 & 214 & 365 & 86.1 & 100 & 348 & 711 & 87.1 \\
pima\dsmark{*,1} & 2 & 20 & 78 & 134 & 77.5 & 50 & 155 & 326 & 76.2 & 100 & 243 & 650 & 77.1 \\
shuttle\dsmark{4} & 7 & 140 & 61 & 454 & 99.9 & 350 & 97 & 834 & 100.0 & 700 & 110 & 1{,}315 & 100.0 \\
\midrule
letter\dsmark{4} & 26 & 520 & 169 & 3{,}833 & 84.3 & 1{,}300 & 187 & 9{,}202 & 91.8 & 2{,}600 & 188 & 17{,}942 & 95.0 \\
pendigits\dsmark{4} & 10 & 200 & 650 & 1{,}474 & 97.7 & 500 & 923 & 3{,}169 & 98.8 & 1{,}000 & 1{,}002 & 4{,}778 & 98.8 \\
ring\dsmark{*,4} & 2 & 20 & 117 & 150 & 94.7 & 50 & 277 & 382 & 96.3 & 100 & 474 & 733 & 96.8 \\
twonorm\dsmark{*,4} & 2 & 20 & 138 & 160 & 95.8 & 50 & 326 & 396 & 97.2 & 100 & 523 & 754 & 97.3 \\
vehicle\dsmark{1} & 4 & 80 & 196 & 530 & 76.0 & 200 & 330 & 1{,}219 & 77.6 & 400 & 397 & 2{,}093 & 81.1 \\
wine-quality-red\dsmark{3} & 6 & 120 & 298 & 783 & 63.5 & 300 & 512 & 1{,}895 & 64.6 & 600 & 666 & 3{,}546 & 65.0 \\
wine-quality-white\dsmark{3} & 7 & 140 & 350 & 894 & 59.3 & 350 & 614 & 2{,}195 & 60.8 & 700 & 845 & 4{,}357 & 62.8 \\
wine-recognition\dsmark{4} & 3 & 60 & 50 & 152 & 94.4 & 150 & 50 & 242 & 94.4 & 300 & 50 & 392 & 94.4 \\
\midrule
sonar\dsmark{4} & 2 & 20 & 75 & 123 & 81.0 & 50 & 109 & 224 & 81.0 & 100 & 122 & 325 & 84.1 \\
spambase\dsmark{4} & 2 & 20 & 89 & 147 & 95.4 & 50 & 191 & 323 & 96.1 & 100 & 330 & 611 & 96.2 \\
spectf\dsmark{4} & 2 & 20 & 70 & 123 & 82.7 & 50 & 115 & 264 & 82.7 & 100 & 134 & 411 & 84.0 \\
texture\dsmark{*,4} & 11 & 220 & 660 & 1{,}330 & 97.2 & 550 & 1{,}133 & 2{,}575 & 98.1 & 1{,}100 & 1{,}280 & 3{,}728 & 98.2 \\
waveform-21\dsmark{4} & 3 & 60 & 317 & 462 & 86.6 & 150 & 675 & 1{,}111 & 85.9 & 300 & 1{,}139 & 2{,}185 & 86.0 \\
waveform-40\dsmark{4} & 3 & 60 & 337 & 472 & 85.2 & 150 & 738 & 1{,}116 & 85.7 & 300 & 1{,}291 & 2{,}202 & 85.2 \\
wdbc\dsmark{4} & 2 & 20 & 75 & 119 & 95.3 & 50 & 106 & 214 & 95.3 & 100 & 114 & 314 & 95.3 \\
wpbc\dsmark{4} & 2 & 20 & 78 & 133 & 78.0 & 50 & 119 & 256 & 79.7 & 100 & 137 & 383 & 81.4 \\
zernike\dsmark{3} & 10 & 200 & 858 & 1{,}428 & 77.5 & 500 & 1{,}460 & 2{,}879 & 79.5 & 1{,}000 & 1{,}788 & 4{,}349 & 80.2 \\
\midrule
factors\dsmark{3} & 10 & 200 & 659 & 1{,}154 & 95.3 & 500 & 766 & 1{,}672 & 95.5 & 1{,}000 & 800 & 2{,}247 & 95.7 \\
fourier\dsmark{3} & 10 & 200 & 752 & 1{,}325 & 80.3 & 500 & 1{,}419 & 2{,}675 & 82.0 & 1{,}000 & 1{,}771 & 3{,}907 & 82.5 \\
karhunen\dsmark{4} & 10 & 200 & 865 & 1{,}393 & 93.0 & 500 & 1{,}105 & 2{,}203 & 94.0 & 1{,}000 & 1{,}171 & 2{,}914 & 94.0 \\
\midrule
\multicolumn{14}{@{}l}{\emph{Medians over the 33 datasets}} \\
Depth~3, as above &  & 60 & 98 & 160 & 85.4 & 150 & 187 & 382 & 86.1 & 300 & 243 & 733 & 87.1 \\
Depth~4 &  & 60 & 160 & 255 & 87.2 & 150 & 241 & 647 & 87.3 & 300 & 326 & 1{,}201 & 87.7 \\
Depth~5 &  & 60 & 189 & 439 & 87.5 & 150 & 279 & 914 & 87.9 & 300 & 367 & 1{,}383 & 87.8 \\
\botrule
\end{tabular}
\tablenote{}{The marks beside the names are those of Table~\ref{tab:exp-datasets}. A round adds one tree when there are two
classes, and one for each class when there are more.}
\end{table}

\runin{The boosted trees.}
The boosted trees have the 33 datasets, with the same classes, the same training part and the same samples:
XGBoost~3.5.0 trains 297 ensembles, with depth 3, 4 and~5 and with 20, 50 and 100 rounds, on one thread and with its
other parameters at their default values. The three ensembles of a dataset and a depth are nested: the trees
of the first 20 rounds of the ensemble of 50 are the ensemble of 20, and so on. Table~\ref{tab:exp-boosted} has those of
depth~3, and the medians at the three depths. $M$ goes up to 2{,}297 at depth~4 and to 2{,}953 at depth~5. The right class
goes to 59.3\% to 100\% of the test part. The twenty samples of
the 297 ensembles are 5{,}836 distinct inputs, out of 5{,}940.

A leaf holds one number, for the class of its tree, and the score of each class starts from a number that the
library computes from the training part: in an instance these are one more tree, a single leaf
(Section~\ref{sec:ens-model}), which Table~\ref{tab:exp-boosted} does not count. With two classes the
library has the score of the second one only, and takes this class when the score is above~0: the first class has
the score~0. The numbers of the library have 32 bits, and an instance has them exactly: those of an ensemble are
multiplied by one power of two, from $2^{29}$ to $2^{51}$, that makes integers of them. The test of the library
is $x_f < \theta$ on 32-bit numbers, and the threshold of an instance is the largest 32-bit number below
$\theta$, so that $x_f \le$ this number is the same test on every 32-bit input. The library adds in 32~bits, so
near a tie its class may not be that of the exact sums, which is the class of the ensemble: the two are the same,
for each ensemble, on all the rows of its dataset, 1{,}519{,}137 in all, and on 3{,}329{,}025 points placed at every
threshold and just beside it.

\subsection{The runs and their logs}\label{sec:exp-runs}

A run is made by the command
\begin{center}\footnotesize
\texttt{maximal-reasons -{}-order commitment -{}-oracle branch -{}-memory on -{}-budget 10000000 \char`\\} \\
\texttt{\hspace*{2em}-{}-out FILE INSTANCES}
\end{center}
where the option \texttt{-{}-budget} sets the nodes after which the run is stopped. The first three options
are the choices of Section~\ref{sec:exp-program}. The log of a run is a function of the instance and of the options, and
the figures and the tables are the same on every machine.

\runin{From the logs to the numbers.}
The log of a run is one line. It has the counts of the run and, for each box that enters the history and that no other
box of the history contains, the node at which it enters and the node after which it is certified. When a run is stopped, the program then asks the oracle, for each box without
a certificate, about its extensions by one cell, up to the first that is a reason: the box is a
maximal reason if none is (Definition~\ref{def:rea-maximal}). The log gives these answers and counts
these questions apart. The delay of a maximal reason is the difference of its two nodes, and the first certificate
is the least node of certification. What a run has certified within $k$ nodes is read off the log of the whole
run: the certificates given at the nodes up to $k$. A run that has ended before keeps its last count, in the medians and
in the percentiles too, which are all taken over the instances.

\subsection{The results}\label{sec:exp-results}

\begin{table}[t]
\caption{How many runs end, and how many maximal reasons a run has certified, within $k$ nodes, for the four largest
powers of ten $k$ up to the limit: the percentage of the instances of the row whose runs have ended, and the median over the instances of the
row of the maximal reasons certified. A run that has ended keeps its count. The instances of a row are as many as its
datasets, times the ensembles of each, times the fifteen samples.}
\label{tab:exp-groups}
\centering\footnotesize\setlength{\tabcolsep}{3.0pt}
\setlength{\aboverulesep}{0pt}\setlength{\belowrulesep}{0pt}%
\begin{tabular}{@{}lrrrrrrr|rrrr@{}}
\toprule
\rule{0pt}{8.4pt} & & & & \multicolumn{4}{c|}{Ended within} & \multicolumn{4}{c}{Certified within, median} \\[1.7pt]
\cmidrule(lr){5-8}\cmidrule(l){9-12}
\rule{0pt}{8.4pt} & Datasets$^{*}$ & Ensembles & Instances & $10^{4}$ & $10^{5}$ & $10^{6}$ & $10^{7}$ & $10^{4}$ & $10^{5}$ & $10^{6}$ & $10^{7}$ \\[1.7pt]
\midrule
\rule{0pt}{8.4pt}All the instances & 33 & 27 & 13{,}365 & 18\% & 24\% & 30\% & 37\% & 36 & 134 & 457 & 1{,}484 \\[5pt]
\multicolumn{8}{@{}l|}{\emph{Features of the dataset}}&\multicolumn{4}{c}{} \\
3 to 10 & 13 & 27 & 5{,}265 & 42\% & 53\% & 65\% & 75\% & 48 & 155 & 312 & 418 \\
11 to 20 & 8 & 27 & 3{,}240 & 5\% & 11\% & 15\% & 21\% & 26 & 114 & 522 & 2{,}440.5 \\
21 to 60 & 9 & 27 & 3{,}645 & 1\% & 2\% & 4\% & 8\% & 24 & 96 & 408 & 1{,}900 \\
64 to 216 & 3 & 27 & 1{,}215 & 0\% & 0\% & $<$1\% & $<$1\% & 57 & 240 & 1{,}100 & 4{,}896 \\[5pt]
\multicolumn{8}{@{}l|}{\emph{Trees or rounds}}&\multicolumn{4}{c}{} \\
20 & 33 & 9 & 4{,}455 & 22\% & 31\% & 40\% & 49\% & 52 & 197 & 677 & 1{,}936 \\
50 & 33 & 9 & 4{,}455 & 17\% & 22\% & 27\% & 33\% & 33 & 130 & 432 & 1{,}590 \\
100 & 33 & 9 & 4{,}455 & 15\% & 20\% & 24\% & 28\% & 25 & 91 & 297 & 1{,}020 \\[5pt]
\multicolumn{8}{@{}l|}{\emph{Random forests}$^{1}$\emph{, hard vote}}&\multicolumn{4}{c}{} \\
Depth 3 & 33 & 3 & 1{,}485 & 18\% & 26\% & 36\% & 44\% & 51 & 204 & 826 & 2{,}544 \\
Depth 4 & 33 & 3 & 1{,}485 & 13\% & 18\% & 24\% & 30\% & 32 & 129 & 525 & 2{,}110 \\
Depth 5 & 33 & 3 & 1{,}485 & 11\% & 15\% & 19\% & 24\% & 24 & 94 & 376 & 1{,}152 \\[5pt]
\multicolumn{8}{@{}l|}{\emph{Random forests}$^{1}$\emph{, soft vote}}&\multicolumn{4}{c}{} \\
Depth 3 & 33 & 3 & 1{,}485 & 18\% & 27\% & 35\% & 45\% & 93 & 468 & 2{,}044 & 7{,}837 \\
Depth 4 & 33 & 3 & 1{,}485 & 13\% & 18\% & 24\% & 31\% & 48 & 237 & 1{,}219 & 5{,}623 \\
Depth 5 & 33 & 3 & 1{,}485 & 11\% & 14\% & 19\% & 24\% & 33 & 145 & 659 & 2{,}967 \\[5pt]
\multicolumn{8}{@{}l|}{\emph{Boosted trees}$^{2}$}&\multicolumn{4}{c}{} \\
Depth 3 & 33 & 3 & 1{,}485 & 28\% & 37\% & 41\% & 46\% & 26 & 74 & 146 & 291 \\
Depth 4 & 33 & 3 & 1{,}485 & 25\% & 32\% & 38\% & 43\% & 24 & 63 & 140 & 317 \\
Depth 5 & 33 & 3 & 1{,}485 & 24\% & 32\% & 37\% & 41\% & 18 & 52 & 134 & 300 \\[3pt]
\bottomrule[.75pt]
\end{tabular}
\tablenote{*}{Sources in Table~\ref{tab:exp-datasets}.\newline
$^{1}$scikit-learn \citep{pedregosaEtAl2011}.\quad $^{2}$XGBoost \citep{chenGuestrin2016}.}
\end{table}

\begin{figure}[t]
\centering
\includegraphics[width=0.87\textwidth,alt={Six panels, for forests under the hard vote, forests under the soft vote and boosted trees. Above: the maximal reasons certified grow steadily with the nodes decided, up to ten million, on logarithmic axes. Below: the part of all the maximal reasons certified against the part of the nodes decided; the median is a little above the diagonal.}]{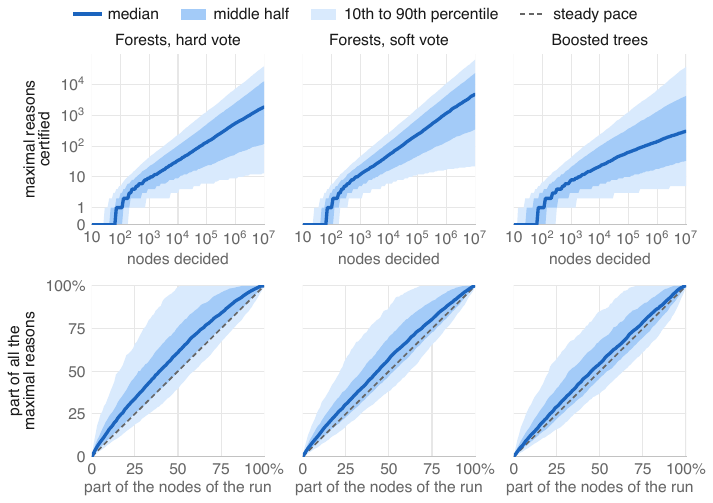}
\caption{What a run has at every moment. Above: the maximal reasons certified against the nodes decided, over the
4{,}455 instances of each kind of ensemble; a run that has ended keeps its count. Below: in the 3{,}281
runs that end after at least 1{,}000 nodes, the part of all the maximal reasons of the instance that is certified,
against the part of the nodes of the run that is decided. The dashed line is a run that certifies at a
steady pace.}
\label{fig:exp-anytime}
\end{figure}

\runin{A run certifies the maximal reasons that it finds.}
Every run certifies its first maximal reason within 732 nodes, and half of them within
68: never later than 52\% of the bound of Proposition~\ref{prop:any-first}, and in
median before 13\% of it. From then on, every maximal reason found is certified. Of the 258{,}953{,}136
maximal reasons that the runs certify, 99.9\% have their certificate at the very node that finds them, and no
delay is above 33. When they are stopped, the histories of the 8{,}474 runs that have not ended have
228{,}504{,}427 maximal boxes in all. All of them but 23 have a certificate, and
none of these 23 is a maximal reason. So the maximal boxes of the history of a stopped run are, but for a handful,
maximal reasons, each of them proved to be one.

\runin{The list keeps growing.}
Figure~\ref{fig:exp-anytime} (above) follows the runs node by node. Half of them have certified at least 10 maximal
reasons after 1{,}000 nodes, 36 after 10{,}000, 134 after 100{,}000, 457 after 1{,}000{,}000 and 1{,}484 after
10{,}000{,}000: ten times the nodes give between three and four times the maximal reasons. The instances differ
much: at the limit a tenth of the runs have certified more than 48{,}328, and a tenth at most
11. Of the runs that are stopped, 61\% have certified a maximal reason in the last tenth of their
nodes, so in most of them it paid to go on up to the limit. The maximal reasons come in bursts: in a run that is stopped, the longest
stretch with no new one is in median 23\% of the nodes.

\runin{Which part of the answer a run has.}
When a run ends, we know how many maximal reasons there are, and so which part of them it had certified at every
moment (Figure~\ref{fig:exp-anytime}, below). Of the 3{,}281 runs that end after at least 1{,}000 nodes, half have
certified at least 14\% of the maximal reasons after a tenth of their nodes, 31\% after a
quarter, 58\% after a half and 81\% after three quarters. The curve is a little above that of a
steady pace: the maximal reasons do not wait for the end of the run, and those of its first half are more than half of them
in 68\% of the runs.

\runin{When the list is complete.}
12\% of the runs end within 1{,}000 nodes, 18\% within 10{,}000, 24\% within 100{,}000, 30\% within 1{,}000{,}000 and
37\% within 10{,}000{,}000. A complete list has 158 maximal reasons in median, and up to 408{,}048.
Table~\ref{tab:exp-groups} says which runs end. The number of the features counts most: with at most ten,
75\% of the runs end; with 64 or more, three of 1{,}215. Then the
size of the ensemble: from 20 to 100 trees or rounds the runs that end go from 49\% to
28\%, and from depth~3 to~5, over the three kinds, from 45\% to 30\%. A run that does not
end still gives its list: with 64 features or more, half of the runs have certified at least
4{,}896 maximal reasons at the limit.

\runin{Forests and boosted trees.}
The three kinds of ensembles can be compared on the same dataset, the same sample, the same depth and as many
trees or rounds. The two votes read the same forests. Their runs end as often, 1{,}468 under the hard vote and
1{,}481 under the soft vote of 4{,}455 each, but under the soft vote a run certifies more: in median
4{,}862 maximal reasons against 1{,}865. The boosted trees end more often. With two classes they
have as many trees as the forests and fewer thresholds, 121.5 in median against 301.5, and
1{,}307 of 2{,}160 runs end, against 860 under the hard vote. With more classes a round
has a tree for each class, and they have more thresholds, 659 against 316; still
635 of 2{,}295 runs end, against 608. But a run certifies less there: in
median 194 maximal reasons, against 5{,}971 under the hard vote.

\runin{Where a run gives little.}
Of the runs that are stopped, 3\% have certified at most ten maximal reasons, and 40 only one. They are on
eighteen of the 33 datasets, most of them on \emph{waveform-40}, \emph{ring}, \emph{fourier}, \emph{zernike} and
\emph{karhunen}. In median 97\% of the nodes of such a run are one stretch with no new maximal reason, and the run
cannot say how many are missing. It says where they are: between the two boxes of a leaf that is still open
(Theorem~\ref{thm:any-sofar}).

\begin{table}[t]
\caption{The results by dataset: the percentage of the runs that end, and the median of the maximal reasons that a run
certifies, within $k$ nodes, for the last two powers of ten $k$ of Table~\ref{tab:exp-groups}. For each dataset, its features and classes. There are
135 instances for each dataset and each kind of ensemble: nine ensembles, times the fifteen samples.}
\label{tab:exp-by-dataset}
\centering\footnotesize\setlength{\tabcolsep}{3.0pt}
\providecommand{\dsmark}[1]{\smash{$^{#1}$}}
\setlength{\tabcolsep}{0pt}\begin{tabular*}{\linewidth}{@{\extracolsep{\fill}}lrr@{\hspace{3pt}\extracolsep{\fill}}rr@{\hspace{3pt}\extracolsep{\fill}}rr@{\hspace{3pt}\extracolsep{\fill}}rr@{\hspace{3pt}\extracolsep{\fill}}rr@{\hspace{3pt}\extracolsep{\fill}}rr@{\hspace{3pt}\extracolsep{\fill}}rr@{}}
\toprule
 & & & \multicolumn{6}{c}{Ended, \%} & \multicolumn{6}{c}{Certified, median} \\
\cmidrule(lr){4-9}\cmidrule(l){10-15}
 & & & \multicolumn{2}{c}{Hard} & \multicolumn{2}{c}{Soft} & \multicolumn{2}{c}{Boosted} & \multicolumn{2}{c}{Hard vote} & \multicolumn{2}{c}{Soft vote} & \multicolumn{2}{c}{Boosted} \\
Dataset & Feat. & Cl. & $10^{6}$ & $10^{7}$ & $10^{6}$ & $10^{7}$ & $10^{6}$ & $10^{7}$ & $10^{6}$ & $10^{7}$ & $10^{6}$ & $10^{7}$ & $10^{6}$ & $10^{7}$ \\
\midrule
appendicitis\dsmark{*,4} & 7 & 2 & 30 & 59 & 37 & 61 & 100 & 100 & 3{,}369 & 8{,}589 & 3{,}319 & 9{,}192 & 42 & 42 \\
banknote\dsmark{4} & 4 & 2 & 99 & 100 & 99 & 100 & 100 & 100 & 241 & 241 & 273 & 273 & 15 & 15 \\
bupa\dsmark{2} & 6 & 2 & 80 & 91 & 81 & 93 & 100 & 100 & 248 & 248 & 252 & 252 & 61 & 61 \\
glass\dsmark{1} & 9 & 5 & 18 & 30 & 21 & 34 & 31 & 64 & 3{,}258 & 17{,}381 & 4{,}834 & 21{,}710 & 2{,}352 & 6{,}282 \\
glass2\dsmark{4} & 9 & 2 & 22 & 36 & 21 & 37 & 100 & 100 & 1{,}574 & 7{,}827 & 3{,}258 & 14{,}555 & 345 & 345 \\
haberman\dsmark{2} & 3 & 2 & 100 & 100 & 100 & 100 & 100 & 100 & 13 & 13 & 16 & 16 & 6 & 6 \\
iris\dsmark{4} & 4 & 3 & 100 & 100 & 100 & 100 & 100 & 100 & 31 & 31 & 29 & 29 & 4 & 4 \\
lupus\dsmark{*,2} & 3 & 2 & 100 & 100 & 100 & 100 & 100 & 100 & 8 & 8 & 6 & 6 & 1 & 1 \\
magic\dsmark{4} & 10 & 2 & 12 & 23 & 15 & 25 & 18 & 30 & 180 & 1{,}066 & 1{,}647 & 10{,}060 & 1{,}677 & 9{,}709 \\
new-thyroid\dsmark{4} & 5 & 3 & 38 & 66 & 39 & 64 & 100 & 100 & 18{,}654 & 43{,}617 & 21{,}007 & 56{,}680 & 81 & 81 \\
phoneme\dsmark{*,4} & 5 & 2 & 48 & 66 & 50 & 66 & 73 & 93 & 1{,}998 & 5{,}567 & 2{,}917 & 11{,}770 & 1{,}259 & 1{,}259 \\
pima\dsmark{*,1} & 8 & 2 & 19 & 33 & 19 & 36 & 64 & 87 & 660 & 3{,}358 & 1{,}664 & 8{,}117 & 1{,}411 & 1{,}911 \\
shuttle\dsmark{4} & 9 & 7 & 47 & 59 & 39 & 56 & 99 & 100 & 1{,}554 & 5{,}732 & 2{,}515 & 7{,}367 & 83 & 83 \\
\midrule
letter\dsmark{4} & 16 & 26 & 68 & 85 & 67 & 76 & 1 & 3 & 253 & 253 & 726 & 891 & 149 & 860 \\
pendigits\dsmark{4} & 16 & 10 & 13 & 14 & 10 & 15 & 0 & 0 & 1{,}588 & 10{,}120 & 2{,}730 & 18{,}468 & 27 & 80 \\
ring\dsmark{*,4} & 20 & 2 & 10 & 16 & 16 & 27 & 8 & 14 & 12 & 25 & 664 & 3{,}821 & 2{,}143 & 13{,}301 \\
twonorm\dsmark{*,4} & 20 & 2 & 3 & 4 & 3 & 4 & 2 & 3 & 72 & 274 & 567 & 5{,}202 & 443 & 3{,}189 \\
vehicle\dsmark{1} & 18 & 4 & 3 & 10 & 1 & 7 & 1 & 2 & 1{,}056 & 5{,}955 & 1{,}893 & 14{,}628 & 149 & 714 \\
wine-quality-red\dsmark{3} & 11 & 6 & 12 & 20 & 10 & 19 & 1 & 1 & 659 & 2{,}674 & 1{,}840 & 8{,}131 & 64 & 288 \\
wine-quality-white\dsmark{3} & 11 & 7 & 18 & 26 & 13 & 25 & 0 & 0 & 741 & 3{,}260 & 2{,}357 & 14{,}334 & 29 & 105 \\
wine-recognition\dsmark{4} & 13 & 3 & 6 & 16 & 4 & 15 & 100 & 100 & 3{,}513 & 24{,}811 & 4{,}055 & 26{,}717 & 701 & 701 \\
\midrule
sonar\dsmark{4} & 60 & 2 & 1 & 2 & 1 & 2 & 21 & 33 & 132 & 359 & 256 & 864 & 13{,}850 & 93{,}436 \\
spambase\dsmark{4} & 57 & 2 & 1 & 1 & 0 & 1 & 1 & 3 & 216 & 1{,}238 & 649 & 4{,}220 & 842 & 5{,}340 \\
spectf\dsmark{4} & 44 & 2 & 1 & 2 & 0 & 1 & 8 & 22 & 92 & 358 & 314 & 1{,}071 & 2{,}183 & 13{,}786 \\
texture\dsmark{*,4} & 40 & 11 & 1 & 1 & 5 & 7 & 0 & 0 & 1{,}080 & 6{,}750 & 1{,}904 & 11{,}368 & 83 & 186 \\
waveform-21\dsmark{4} & 21 & 3 & 9 & 16 & 10 & 13 & 0 & 1 & 314 & 1{,}389 & 2{,}438 & 14{,}678 & 54 & 246 \\
waveform-40\dsmark{4} & 40 & 3 & 3 & 5 & 4 & 7 & 0 & 0 & 219 & 1{,}056 & 1{,}411 & 8{,}215 & 24 & 52 \\
wdbc\dsmark{4} & 30 & 2 & 2 & 3 & 1 & 3 & 18 & 44 & 193 & 1{,}288 & 211 & 1{,}088 & 21{,}365 & 143{,}817 \\
wpbc\dsmark{4} & 33 & 2 & 0 & 0 & 0 & 1 & 24 & 39 & 52 & 213 & 106 & 348 & 3{,}509 & 26{,}392 \\
zernike\dsmark{3} & 47 & 10 & 0 & 1 & 0 & 1 & 0 & 0 & 1{,}624 & 7{,}358 & 1{,}781 & 9{,}296 & 26 & 60 \\
\midrule
factors\dsmark{3} & 216 & 10 & 0 & 0 & 0 & 0 & 0 & 0 & 7{,}748 & 31{,}911 & 2{,}248 & 12{,}622 & 1{,}494 & 5{,}850 \\
fourier\dsmark{3} & 76 & 10 & 0 & 0 & 0 & 0 & 0 & 0 & 1{,}088 & 4{,}698 & 1{,}326 & 5{,}814 & 126 & 485 \\
karhunen\dsmark{4} & 64 & 10 & 1 & 1 & 0 & 1 & 0 & 0 & 1{,}764 & 9{,}331 & 1{,}815 & 10{,}340 & 38 & 96 \\
\botrule
\end{tabular*}
\tablenote{}{The marks beside the names are those of Table~\ref{tab:exp-datasets}.}
\end{table}

\runin{The results by dataset.}
Table~\ref{tab:exp-by-dataset} divides Table~\ref{tab:exp-groups} by dataset. On \emph{haberman}, \emph{lupus},
\emph{banknote} and \emph{iris} all the runs end; on \emph{fourier} and \emph{factors} none does. On a dataset
with many features few runs end, but this does not say how many maximal reasons they certify: over the 27 ensembles together, the median at the limit is
12{,}918 on \emph{factors}, the largest among the twenty datasets with more than ten features, and at most 835 on
\emph{letter}, \emph{waveform-40} and \emph{wpbc}.

\subsection{The two other orders of the search}\label{sec:exp-orders}

In the three orders the runs are depth
first: when a split has two children, the run decides one of them next, and it comes back to the other when no leaf is
open below the first. The orders differ in the child that they decide first: the commitment child~(C), as in
the runs above; the renunciation child~(R); or a child drawn at random~(D), one draw for each split with two
children, by a generator of pseudo-random numbers (SplitMix64) whose seed is a hash of the name of the instance (FNV-1a, on
64 bits). The counterexample of the oracle depends only on the box, so the tableau does not depend on the order: the three
runs of an instance, when they end, have decided the same nodes, in three orders; and they end, or are stopped, together. They were made up to
1{,}000{,}000 nodes, on the first seven samples of each dataset: 6{,}237 instances, of which
1{,}863 end.

The order matters because of what it leaves open. A reason has no certificate as long as it lies in
the outer box of an open leaf (condition~(b) of Definition~\ref{def:any-levels}), and the two children
of a split are not alike in this: the commitment child keeps the outer box of its parent, while that of the
renunciation child is cut at the threshold. With the commitment child first, the leaves left open are
renunciation children. A reason found below the sibling of one of them crosses the threshold of the
split, so it does not lie in the box cut there: nothing that was left open holds it back, and this is why the
delays of Proposition~\ref{prop:any-delay} are short. With the renunciation child first, the leaves left
open are commitment children. A reason found below the sibling of one of them lies in its outer box, which is
also that of every node reached from it through commitment children only, and it waits until all these nodes
are decided. The extreme case is the root, whose outer box is the free box: as long as the root, or a node reached from
it through commitment children only, is open, nothing is certified, whatever has been found. The run leaves
each of these nodes, but the root, until the subtree of its sibling is decided, so a run that is stopped before it
has decided them all has no certificate.

\begin{table}[t]
\caption{The three orders of the search on the first seven samples: the percentage of the instances whose runs end within 1{,}000{,}000
nodes, the same in the three orders, and the maximal reasons that a run certifies and those that it finds before it ends or is stopped:
medians over the instances of the row. The instances of a row are as many as its datasets, times the ensembles of each, times the
seven samples.}
\label{tab:exp-orders}
\centering\footnotesize\setlength{\tabcolsep}{4.0pt}
\begin{tabular}{@{}lrrrrrrrrrr@{}}
\toprule
 & & & & & \multicolumn{3}{c}{Certified} & \multicolumn{3}{c}{Found} \\
\cmidrule(lr){6-8}\cmidrule(l){9-11}
 & Datasets$^{*}$ & Ensembles & Instances & Ended & C & R & D & C & R & D \\
\midrule
All the instances & 33 & 27 & 6{,}237 & 30\% & 468 & 0 & 0 & 468 & 8 & 18 \\
\addlinespace
\multicolumn{11}{@{}l}{\emph{Random forests}$^{1}$\emph{, hard vote}} \\
3 to 10 features & 13 & 9 & 819 & 52\% & 677 & 4 & 11 & 677 & 134 & 322 \\
11 to 20 features & 8 & 9 & 504 & 17\% & 605.5 & 0 & 0 & 605.5 & 3 & 43.5 \\
21 to 60 features & 9 & 9 & 567 & 2\% & 192 & 0 & 0 & 192 & 0 & 0 \\
64 to 216 features & 3 & 9 & 189 & 1\% & 3{,}512 & 0 & 0 & 3{,}512 & 0 & 0 \\
\addlinespace
\multicolumn{11}{@{}l}{\emph{Random forests}$^{1}$\emph{, soft vote}} \\
3 to 10 features & 13 & 9 & 819 & 53\% & 1{,}301 & 5 & 13 & 1{,}301 & 294 & 615 \\
11 to 20 features & 8 & 9 & 504 & 16\% & 1{,}545.5 & 0 & 0 & 1{,}545.5 & 155 & 248 \\
21 to 60 features & 9 & 9 & 567 & 1\% & 580 & 0 & 0 & 580 & 0 & 0 \\
64 to 216 features & 3 & 9 & 189 & 0\% & 1{,}800 & 0 & 0 & 1{,}800 & 0 & 0 \\
\addlinespace
\multicolumn{11}{@{}l}{\emph{Boosted trees}$^{2}$} \\
3 to 10 features & 13 & 9 & 819 & 83\% & 83 & 16 & 26 & 83 & 63 & 70 \\
11 to 20 features & 8 & 9 & 504 & 15\% & 131 & 0 & 0 & 131 & 0 & 0 \\
21 to 60 features & 9 & 9 & 567 & 9\% & 513 & 0 & 0 & 513 & 0 & 0 \\
64 to 216 features & 3 & 9 & 189 & 0\% & 280 & 0 & 0 & 280 & 0 & 0 \\
\botrule
\end{tabular}
\tablenote{*}{Sources in Table~\ref{tab:exp-datasets}.\quad $^{1}$scikit-learn \citep{pedregosaEtAl2011}.\quad $^{2}$XGBoost \citep{chenGuestrin2016}.\newline
The child decided first: C, the commitment child; R, the renunciation child; D, a child drawn at random.}
\end{table}

\begin{table}[t]
\caption{The three orders of the search, over all the instances of Table~\ref{tab:exp-orders}: sums over the runs that are stopped, and
medians in those that end.}
\label{tab:exp-orders-runs}
\centering\footnotesize\setlength{\tabcolsep}{13pt}
\begin{tabular}{@{}lrrr@{}}
\toprule
The child decided first & Commitment & Renunciation & Drawn \\
\midrule
\multicolumn{4}{@{}l}{\emph{The 4{,}374 runs that are stopped}} \\
Runs with no certificate & 0 & 4{,}374 & 4{,}105 \\
Runs that hold no maximal reason & 0 & 2{,}707 & 2{,}404 \\
Reasons held, none inside another & 17{,}812{,}667 & 46{,}370{,}399 & 27{,}698{,}332 \\
\quad maximal & 17{,}812{,}649 & 11{,}613{,}096 & 11{,}479{,}324 \\
\quad certified & 17{,}812{,}649 & 0 & 1{,}182{,}417 \\
Questions to settle the others & 24 & 330~million & 243~million \\
\addlinespace
\multicolumn{4}{@{}l}{\emph{The 1{,}863 runs that end}} \\
First certificate, after & 1\% & 100\% & 77\% \\
Delay of a maximal reason & 0\% & 46\% & 26\% \\
\botrule
\end{tabular}
\tablenote{}{The questions are those that the program asks when a run is stopped, to tell which of the reasons with no certificate are
maximal. The last two rows are in percentages of the nodes of the run: the first is a median over the runs, the second over all their maximal reasons.}
\end{table}

\begin{figure}[t]
\centering
\includegraphics[width=0.87\textwidth,alt={Four panels, forests above and boosted trees below: the maximal reasons certified and those found against the nodes decided, for the three orders of the search. Only with the commitment child first are the maximal reasons certified as they are found.}]{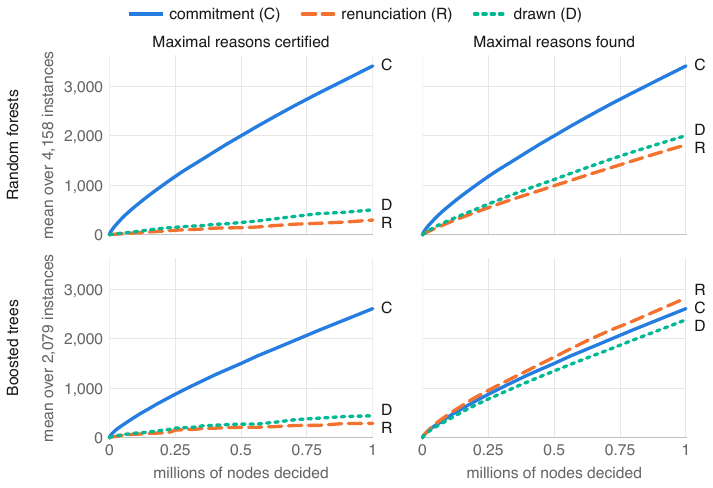}
\caption{The three orders of the search: the maximal reasons that a run has certified (left) and found (right) against the nodes
that it has decided, for each choice of the child decided first. Means over the instances of the first seven
samples; a run that has ended keeps its last counts. With the commitment child first the lines on the left and on the right
are the same.}
\label{fig:exp-orders}
\end{figure}

Tables~\ref{tab:exp-orders} and~\ref{tab:exp-orders-runs} and Figure~\ref{fig:exp-orders} have the outcome. With the renunciation
child first no run that is stopped has a certificate, for the reason just given, and with a drawn child few have one; with the
commitment child first each has some, and together they certify all the maximal reasons that they find.

The order also changes what is found. A reason met below a renunciation child may lie in a larger
one, which is still to be found below the sibling: in the two other orders most of the reasons held by the runs that are stopped are
not maximal, and the runs do not know which are, but for the certified ones. With the commitment child first all but eighteen are maximal and
already have their certificate.

The commitment child first is not always the choice that finds more. The renunciation child first finds more maximal reasons in
526 of the stopped instances, and a drawn child in 641. With boosted trees, on some samples of
\emph{sonar}, \emph{spectf} and \emph{wpbc}, the renunciation child first finds thousands more, but certifies none of them. These put its mean
above the others in the last panel of Figure~\ref{fig:exp-orders}; on the other thirty datasets its mean at the end
is 1{,}549, against 1{,}934 with the commitment child first.

\subsection{Validation}\label{sec:exp-validation}

The maximal reasons of these instances are not known in advance. Every run must show the facts that the theory
predicts: a certificate, once given, stays; when the run ends, the certified boxes are the maximal boxes of its
history (Corollary~\ref{cor:any-stable}); the first certificate comes at the first leaf closed with a reason,
within $2M$ nodes (Proposition~\ref{prop:any-first}); and no delay is above $2M - 2$
(Proposition~\ref{prop:any-delay}). The checks are the following, and none failed.

The trees of each ensemble are compared with those of the library, leaf by leaf, on all the rows of the dataset and on the
points at the thresholds and beside them. During a run the program checks that a certificate stays, that Propositions~\ref{prop:any-first}
and~\ref{prop:any-delay} hold, that every answer of the oracle is a counterexample, and that each child has less space
than its parent, and it stops at the first check that fails: none did. A script that shares no code with
the program reads the logs, and checks the bounds of
Propositions~\ref{prop:any-first} and~\ref{prop:any-delay}, that every box of the list of a run that ends has its certificate, that
the three runs of an instance end, or are stopped, after the same number of nodes, and that a run passes through the shorter runs of the same instance, with the
same boxes at the same nodes.

What the runs say of their boxes is also put to a SAT solver,
CaDiCaL~1.9.5 \citep{biereEtAl2024} through PySAT \citep{ignatievMorgadoMarquesSilva2018}, by a second
script that shares no code with the program. It decides the programs
of Section~\ref{app:oracle} with one propositional variable for each threshold and each leaf, and it
finds the class of every point that the solver returns by walking the trees. Under the hard vote
row~\eqref{eq:app-ora-win} is written as clauses. Under the soft vote and in boosted trees its integers are too
large, and the script keeps the row beside the solver, with exact integers, and gives it a clause whenever the
leaves left to the trees cannot reach the sum. For 2{,}444 classes, in 1{,}587 instances, this takes the
solver too long: their questions are decided by a bound of the script's own, in exact integers, whose
coefficients come from a linear program, and by dividing the box (Remark~\ref{rem:app-ora-divide}).

Of each run the script takes twenty of the maximal reasons that it certifies, drawn at random, and all of them if they are fewer or if
the run ends within 1{,}000{,}000 nodes: 4{,}003{,}140 boxes in all. It finds in none of them a point of another class,
and finds one in each of their 38{,}664{,}485 extensions by one cell. For each of the 4{,}056 runs that end within
1{,}000{,}000 nodes the solver is asked for a box around the sample that lies in no box of the list and that
Lemma~\ref{lem:en-critical} makes a reason: there is none, so the lists are complete.

The first 100{,}000 nodes were checked in full, on 6{,}300 instances: all the twenty samples with the forests of depth~3 under the hard vote and the
boosted trees of depth~3, and on the datasets with at most ten features also with the forests of depth~4 and~5 and with those of depth~3
under the soft vote. The script was asked about every box of the runs in the three orders. They call 7{,}136{,}879 boxes maximal reasons, counted
once for each instance: each is one, and none of their 96{,}815{,}806 extensions is a reason. The lists of the 2{,}251 instances whose runs end there are
complete. The 7{,}900{,}992 boxes that the runs hold at their stop and call not maximal are not: 591{,}399 lie in a larger reason
confirmed before, and each of the others has an extension by one cell that is a reason. Finally, the 15{,}355{,}226 points of
another class met on the way were given to the ensembles of the libraries themselves, at the two ends of their
cells. The class of the hard vote of the trees is the same at each of them, and so is the prediction of the library
under the soft vote. The prediction of XGBoost, which rounds, is another one at 22 of 14{,}708{,}030 inputs, where
the exact sums of the two classes differ by less than $10^{-6}$.

\subsection{The tests of the program}\label{sec:exp-tests}

The program is also tested on 5{,}429 small instances, in the folder \texttt{small} of the repository, most
of them drawn at random. Their maximal reasons are computed by exhaustive enumeration, by a script that
shares no code with the program, and every run ends with them. The nodes are the clock of the runs: on
5{,}376 of these instances, with the commitment child decided first, they are compared one by one with those
of a separate implementation of the calculus, in Python, which is not in the repository. They are the same
15{,}852 nodes in the same order, each with the same two boxes, closed in the same way or split with the
same counterexample. The oracle by branch and bound gives the verdict of an oracle that goes through the
cell vectors of the box, on every question of the runs on the small instances and on the 369{,}911
questions of the runs, to 100{,}000 nodes, of the ten forests of depth~3 with fewer than 300{,}000 cell
vectors; and that of a brute force on forests drawn at random with up to thirty classes and 120 trees,
also with integers of more than 64 bits in their leaves. Another test rebuilds runs from the list of their
nodes, by the definitions of Sections~\ref{sec:tableau} and~\ref{sec:anytime} alone, and must find the
same nodes for every box found and certified. The program takes some shortcuts: it does not look at every counterexample
of the memory, nor at every open leaf after every node, and after a stop it asks only about the cells that an extension adds. A
plain run, written from the definitions with none of them, gives the same output and the same nodes on 57{,}468 runs: on the
small instances, on forests drawn at random and on ensembles of every dataset.

To see that the tests would notice a mistake, 144 faults were planted in the program, one at
a time: among them wrong thresholds of a split, a certificate without its condition~(a), one without
its condition~(b), a tie of the vote read the wrong way, a wrong bound of the oracle, a sum that leaves a tree out, a box kept
as one with no solution that has some, a counterexample forgotten, an integer cut to 64~bits, a wrong child decided first. The
tests caught each of them, and also eighteen planted in the second script and fifteen in the two scripts that train the ensembles.

\subsection{A playground, and how to repeat the runs}\label{sec:exp-playground}

A small playground runs the program in the browser, with nothing installed and nothing sent:
\url{https://pietrosala.github.io/maximal-reasons/web/}. It already holds the ensembles of this section with their samples, and
draws the maximal reasons as the run certifies them. To try an ensemble of your own, open a CSV file with a row for each sample in
the page \url{https://pietrosala.github.io/maximal-reasons/train/}, say which column has the class, choose a random forest or
boosted trees and train them: the result opens in the playground. The documentation in the repository,
\url{https://github.com/PietroSala/maximal-reasons}, has the details, also for an ensemble trained elsewhere.

This public repository holds the program, in Rust, the ensembles, and the scripts, in
Python. These commands build the program, make the runs, check them and write the figures, the tables and every number of
Section~\ref{sec:exp-results}:
\begin{center}\footnotesize
\begin{tabular}{@{}l@{}}
\texttt{cargo build -{}-release} \\
\texttt{python3 scripts/run.py -{}-samples 15} \\
\texttt{python3 scripts/check.py} \\
\texttt{python3 scripts/paper.py}
\end{tabular}
\end{center}
The runs go sample by sample, and can be stopped and started again. Those of this section took about
481 hours of one processor of a laptop in all, and at most 14~GB of memory each. They were made with Rust 1.99.0 and
Python 3.13.9. The repository holds the checksums of their logs. The ensembles need not be trained again; the scripts
that trained them are there, and the repository says where the files of the datasets are. The playground
gives the same runs.
\section{Related work}\label{sec:related}

Who defined the object and bounded its complexity, who enumerates explanations, and why?
\citet{marquesSilva2023} and \citet{darwiche2023} survey logic-based explanations.

\runin{The object and its names.}
Section~\ref{sec:reasons} says what an explanation is here; the literature writes one as a
conjunction of conditions on single features. For Boolean features the weakest such conjunctions
are the prime implicants of the decision: the PI-explanations of \citet{shihEtAl2018}, the
\emph{abductive explanations} of \citet{ignatievEtAl2019}, and the \emph{sufficient reasons} of
\citet{darwicheHirth2023}, who study the \emph{complete reason}, equivalent to the
disjunction of all the sufficient ones. With more than two values per feature, the conjunctions of
\citet{choiEtAl2020} and \citet{jiDarwiche2023} have sets of values as literals, and the
\emph{general sufficient reasons} of the latter are the weakest ones over a minimal set of
features. \citet{izzaEtAl2024} widen each
feature of an abductive explanation to a maximal set of values, an \emph{inflated explanation},
with intervals between the split points for a tree ensemble \citep{izzaEtAl2025}.
\citet{cooperAmgoud2023} define, under constraints on the features, the \emph{coverage-based
prime-implicant explanation}, a sufficient term whose set of covered points is maximal, and
\citet{audemardEtAl2026} instantiate it on tree-based models with two classes, with the
constraints that order the thresholds. Propositions~\ref{prop:dic-axp}, \ref{prop:dic-inflated}
and~\ref{prop:dic-cpi} relate each of these notions to the maximal reason, a weakest sufficient
term among those that bound each feature between two thresholds. Cooper and Amgoud also state
seven properties of a function that maps a point to its explanations (success,
non-triviality, irreducibility, coherence, consistency, independence, non-equivalence), and of the
eleven functions that they compare only the one that returns the preferred coverage-based
explanations has all seven. By Proposition~\ref{prop:dic-cpi}, for the theory of the thresholds
its value at $x_0$ is what the tableau of Section~\ref{sec:tableau} enumerates, a term for each
maximal reason.

\runin{The complexity of explanations of tree ensembles.}
The bounds of Section~\ref{sec:complexity} on a single reason are the known classification of the
abductive explanations of tree ensembles, restated for boxes and attributed there. Verifying a
sufficient set is \coNP-complete for random forests \citep{audemardEtAl2022aaai}, and hard already
with two internal nodes per tree \citep{ordyniakEtAl2024}; recognising an abductive explanation of
a random forest is $\DP$-complete
\citep[Theorem~1]{izzaMarquesSilva2021}, also for weighted votes and boosted trees
\citep{izzaEtAl2026}. For arbitrary classifiers and constraints, recognising a coverage-based
explanation is $\PiTwo$-complete \citep{cooperAmgoud2023}, and \citet{audemardEtAl2026} find one
for a tree ensemble with polynomially many calls to an \NP{} oracle, by the widening of
Algorithm~\ref{alg:cx-widen}. For the theory of the thresholds we note the exact class of
recognition, $\DP$; what we add, to our knowledge, is that recognition is $\DP$-hard already with two
internal nodes per tree (Theorem~\ref{thm:cx-recognise}).

\runin{Enumeration.}
\citet{cooperAmgoud2023} close by calling the enumeration of the preferred coverage-based
explanations ``a challenging open problem''; for the theory of the thresholds, this is the
enumeration of $\mathrm{Max}$ (Section~\ref{sec:dic}). What is enumerated in print for
tree ensembles are abductive explanations, sets of features, through their minimal-hitting-set
duality with the contrastive ones \citep{ignatievEtAl2021} and in the scheme of MARCO
\citep{liffitonEtAl2016,izzaEtAl2026,tornblomEtAl2026}. For boxes, the procedures we know of
return one, maximal \citep{izzaEtAl2024,audemardEtAl2026} or of maximum size
\citep{izzaEtAl2025}. For a decision of a classifier given as a decision graph,
\citet{jiDarwiche2023} compute all the prime implicants of its general reason, over literals that
are sets of values. We found no published enumeration of the maximal reasons of a tree ensemble.

The maximal reasons and the minimal non-reasons are the two borders of a theory
\citep{mannilaToivonen1997}. For subsets, Dualize and Advance generates the positive border with
polynomially many queries in the two borders \citep{gunopulosEtAl2003}, and
\citet{khachiyanEtAl2007} generate the maximal boxes that avoid given points by dualisation over a
product of chains. Section~\ref{sec:anytime} compares the tableau with
such an enumeration; we do not claim fewer oracle calls. As a search, the tableau belongs to the
look-ahead searches for maximal frequent sets \citep{bayardo1998}, moved from subsets to boxes and
split on counterexamples. The hardness in Theorem~\ref{thm:en-another} comes from a construction of
\citet{lawlerEtAl1980}, as for abductive explanations of monotonic classifiers
\citep{marquesSilvaEtAl2021}.

\runin{Anytime algorithms.}
An anytime algorithm can be stopped at any moment, with a result whose quality grows with time
\citep{deanBoddy1988} and, as \citet{zilberstein1996} asks, is recognisable at run time and never
decreases. In formal explainability the word has meant approximations that improve with time
\citep{audemardEtAl2022aaai,yuEtAl2024}; in the verification of tree ensembles, bounds that hold
when the search is stopped \citep{chenEtAl2019,devosEtAl2021}. An enumerator in the scheme of MARCO
reports only finished outputs, and its map formula records what is unexplored. The certificate of
Section~\ref{sec:anytime} does the work of that map for a search that finds a reason before it
knows that it is maximal: at every moment the state of the run, its history and its open
corridors, shows by tests of containment alone that certain reasons found are maximal and where
every maximal reason not yet found lies. This is the form that verifiable correctness takes here:
a stopped run claims nothing beyond what its state supports, and Section~\ref{sec:anytime} says on
what that rests.

\runin{Why all of them: the measures.}
The complete list of the maximal reasons, which decides by containment whether a box is
sufficient for the decision (Section~\ref{sec:rea-reasons}), is for boxes what the complete reason
of \citet{darwicheHirth2023} is for Boolean features. It also serves many criteria at once: the
literature prefers an explanation with fewer constrained features, or features of lower cost
\citep{ignatievEtAl2019,tornblomEtAl2026}, with fewer conditions \citep{audemardEtAl2026}, or with
a larger coverage: more points, by inclusion \citep{cooperAmgoud2023}, a larger volume
\citep{izzaEtAl2025}, more of the data \citep{dandlEtAl2023}, or a larger ball around the sample,
as in robustness verification \citep{chenEtAl2019}. Widening a box makes none of these worse, so by
Proposition~\ref{prop:rea-monotone} each has an optimum that is a maximal reason. Two other
criteria can only get worse: the least margin of the class over the box
\citep{breiman2001,devosEtAl2021}, and whether a majority of the trees vote for the class on the
whole box \citep{audemardEtAl2022aaai}. Over all the reasons their optimum is the box $I_0$, so
they serve only to rank the maximal reasons. The criteria disagree on the sample $z_0$
(Section~\ref{sec:rea-why}): this is why we enumerate, and the paper proposes no measure of its
own.

\runin{Our earlier papers.}
Boxes over a finite endpoint universe $EU$, ordered by inclusion and extended by one step, are in
\citet{amadoriEtAl2026drifts}, for \emph{anti reasons}, on which the class is never that of the
sample. That paper states that verifying one is \coNP-complete for random forests by a reduction
from Max-2-Sat, omits the proof, and searches the boxes with parallel workers and a shared store.
\citet{amadoriEtAl2026sum} take the thresholds of the forest as universe, define reasons and
maximal reasons under the hard vote, state without proof what are here
Propositions~\ref{prop:rea-down} and~\ref{prop:rea-inclusion}, and announce the \coNP{} bound and a
$\DP$ bound, with the proofs left to future work. They compute one maximal reason with decision
diagrams, calling tableau a case split; \citet{amadoriEtAl2026ictcs} compile the plurality vote.
The proofs announced are given here (Section~\ref{sec:cx-one}), with the $\DP$ bound stated for the
recognition of a maximal reason. None of the three enumerates the maximal reasons or certifies one.
\section{Conclusion}\label{sec:conclusion}

The maximal reasons of a decision of a tree ensemble can be enumerated, and what an enumeration
has settled can be said exactly at every moment. That a list of maximal reasons is complete is
decided in \coNP, a list that lacks one is refuted by one box and one evaluation of the ensemble,
and an \NP{} oracle gives the list in incremental polynomial time
(Section~\ref{sec:en-enumerating}). A tableau gives it by asking an oracle only whether a box is a
reason; the oracle returns a counterexample when it is not. Every run ends with the complete list;
and a run that is stopped tells the reasons it has found from those it has certified maximal, and
says where the missing ones lie (Sections~\ref{sec:tableau} and~\ref{sec:anytime}).

Two questions remain. One is that of \citet{cooperAmgoud2023} for arbitrary classifiers under
constraints: how are their preferred coverage-based explanations enumerated, and which constraints
allow the test by one evaluation of Lemma~\ref{lem:en-critical}? The other is the delay between
two outputs: can it be polynomial with oracle questions of a size polynomial in the input?

The enumeration can be done, and a small public program does it. On random forests and boosted trees with up to 100
trees or rounds, trained on public datasets with up to 216 features, 37\% of the runs end with the complete list within
ten million nodes. The others are stopped, and have certified all the maximal reasons that they have found.
A parallel tool is in development and will be made available.

\section*{Acknowledgements}
We thank the curators of the UCI Machine Learning Repository and of the Penn Machine Learning Benchmarks (PMLB), those
who gave them the datasets, and the authors of the explainer RFxpl, from whose archive we took the files.

\runin{Use of AI tools.}
During the preparation of this work, the authors used Claude Opus~5.6
(Anthropic) to improve the fluency of the English text and the typesetting
of the article. All content, including all results, proofs, and code, was
developed and re-verified by the authors, who take full responsibility
for the content of the publication.

\bibliographystyle{plainnat}

\end{document}